%% file: main.tex
\documentclass[10pt,letterpaper]{article}

\PassOptionsToPackage{most}{tcolorbox}
\usepackage{envrethink-arxiv}
\usepackage[numbers,square,comma,sort&compress]{natbib}

\usepackage[utf8]{inputenc}
\usepackage[T1]{fontenc}
\usepackage{lmodern}
\usepackage{array}
\usepackage{booktabs}
\usepackage{tabularx}
\usepackage{colortbl}
\usepackage{multirow}
\usepackage{amsmath,amssymb,amsfonts}
\usepackage{nicefrac}
\usepackage{enumitem}
\usepackage{pifont}

\usepackage{wrapfig}
\usepackage{tikz}
\usepackage{xurl}
\usepackage{hyperref}
\usepackage{etoc}
\usepackage{placeins}

\newif\ifwykreview
\wykreviewfalse
\definecolor{wykorange}{HTML}{E87500}
\DeclareRobustCommand{\wyk}[1]{{\ifwykreview\color{wykorange}\fi#1}}
\DeclareRobustCommand{\zxhadd}[1]{#1}
\definecolor{mqsapphire}{HTML}{2D5A64}
\definecolor{mqblue}{HTML}{4A6C8B}
\definecolor{mqcyan}{HTML}{5C82A6}
\definecolor{mqteal}{HTML}{3E7D78}
\definecolor{mqslate}{HTML}{F7FAFC}
\definecolor{mqaccent}{HTML}{4A6C8B}
\definecolor{mqgold}{HTML}{A67951}

\definecolor{regimerowI}{HTML}{F7F5FA}
\definecolor{regimerowII}{HTML}{F3F7FB}
\definecolor{regimerowIIIa}{HTML}{FCF8F2}
\definecolor{regimerowIIIb}{HTML}{F2F8F5}
\definecolor{summaryrow}{HTML}{E7F0F7}

\definecolor{sclow}{HTML}{9E5151}
\definecolor{scmidlow}{HTML}{9A6D46}
\definecolor{sccliff}{HTML}{8E6544}
\definecolor{scgood}{HTML}{3E7D78}
\definecolor{schigh}{HTML}{467960}

\definecolor{dossierframe}{HTML}{BAC7D4}
\definecolor{dossierhead}{HTML}{2D6462}
\definecolor{dossierspecbg}{HTML}{F7FAFC}
\definecolor{dossierplotbg}{HTML}{FFFFFF}
\definecolor{dossieramber}{HTML}{F6ECE0}
\definecolor{dossieramberfg}{HTML}{9A6D46}
\definecolor{dossierteal}{HTML}{E3F1EE}
\definecolor{dossiertealfg}{HTML}{2D6462}
\definecolor{dossiercyan}{HTML}{E7F0F7}
\definecolor{dossiercyanfg}{HTML}{4A6C8B}
\definecolor{chipbg}{HTML}{EEF4F9}
\definecolor{chipfg}{HTML}{4A6C8B}

\newcommand{\cmark}{\textcolor{schigh}{\ding{51}}}

\hypersetup{
 colorlinks=true,linkcolor=preprintblue,citecolor=preprintblue,urlcolor=preprintblue,
 pdftitle={RealQ-Bench: Evaluating AI Agents on Core Tasks for Autonomous Quantum Laboratories},
 pdfauthor={Xuanhe Zhou, Tianjie Hu, Xusheng Xu, Xiaoxiao Hu, Yukai Wu, Ding Wang, Buke Hu, Hongxu Liu, Jianqiao Deng, Hongtao Xue, Runqing Zhang, Zhixin Cui, Mingyu Gao, Nuozhou Fang, Shixuan Zhu, Jiaxin Tian, Fan Wu, Hongbin Liu, Zhenghao Fang, Gui-Lu Long},
 pdfsubject={Quantum computing and experimental decision making},
 bookmarksopen=true,bookmarksopenlevel=1
}

\definecolor{partnerbg}{HTML}{FCF8F2}
\newtcolorbox{highlightbox}[1][]{%
  enhanced,
  arc=2.5pt,
  colback=mqcyan!4!white,
  colframe=mqteal!85!black,
  boxrule=0.45pt,
  leftrule=3.2pt,
  left=8.5pt, right=8.5pt, top=6pt, bottom=6pt,
  before skip=6pt, after skip=8pt,
  fontupper=\small,
  #1
}

\newtcolorbox{QuantumDossier}[1]{%
  enhanced,
  colback=mqslate,
  colframe=mqsapphire!75,
  boxrule=0.85pt,
  arc=3pt,
  left=7.5pt, right=7.5pt, top=6pt, bottom=6.5pt,
  toptitle=4.5pt, bottomtitle=4.5pt,
  before skip=0.2em, after skip=0.2em,
  title={#1},
  coltitle=white,
  colbacktitle=dossierhead,
  fonttitle=\bfseries\sffamily\small,
  before upper={\raggedright}
}

\newtcolorbox{DossierPanel}[2]{%
  enhanced,
  colback=#1,
  colframe=#2,
  boxrule=0.35pt,
  toprule=1.6pt,
  arc=1.8pt,
  left=6.5pt, right=6.5pt, top=4.5pt, bottom=4.5pt,
  before skip=3.5pt, after skip=3.5pt,
  before upper={\scriptsize\raggedright}
}

\newcommand{\mqlogo}{%
  \tikz[baseline=-0.30ex, scale=0.215]{%
    \fill[mqsapphire] (-0.95,-1.18) -- (0.95,-1.18) -- (1.22,-0.90) -- (1.22,0.90) -- (0.95,1.18) -- (-0.95,1.18) -- (-1.22,0.90) -- (-1.22,-0.90) -- cycle;
    \draw[line width=0.55pt, mqcyan!80!white] (-0.58,-0.52) rectangle (0.58,0.52);
    \draw[line width=0.55pt, mqteal!70!white, domain=-0.92:0.92, samples=18] plot (\x, {0.26*sin(320*\x)});
    \foreach \x/\y in {-0.58/-0.52, 0.58/-0.52, -0.58/0.52, 0.58/0.52} {
      \fill[mqgold!85!yellow] (\x,\y) circle (0.20);
    }
  }%
}
\newcommand{\icoglobe}{%
  \tikz[baseline=-0.2ex, scale=0.135]{%
    \draw[line width=0.65pt, mqsapphire] (0,0) circle (1.0);
    \draw[line width=0.5pt, mqsapphire] (-1,0) -- (1,0);
    \draw[line width=0.5pt, mqsapphire] (0,-1) -- (0,1);
    \draw[line width=0.5pt, mqteal] (0,0) ellipse (0.48 and 1.0);
  }%
}
\newcommand{\icocode}{%
  \tikz[baseline=-0.2ex, scale=0.135]{%
    \draw[line width=0.7pt, mqsapphire, rounded corners=0.6pt] (-1.05,-0.85) rectangle (1.05,0.85);
    \draw[line width=0.6pt, mqteal] (-0.55,0.28) -- (-0.82,0) -- (-0.55,-0.28);
    \draw[line width=0.6pt, mqteal] (0.55,0.28) -- (0.82,0) -- (0.55,-0.28);
    \draw[line width=0.55pt, mqsapphire] (-0.18,-0.36) -- (0.18,0.36);
  }%
}
\newcommand{\icodata}{%
  \tikz[baseline=-0.2ex, scale=0.135]{%
    \draw[line width=0.65pt, mqsapphire] (0,0.65) ellipse (0.88 and 0.32);
    \draw[line width=0.65pt, mqsapphire] (-0.88,0.65) -- (-0.88,-0.65) arc (180:360:0.88 and 0.32) -- (0.88,0.65);
    \draw[line width=0.55pt, mqteal] (-0.88,0.0) arc (180:360:0.88 and 0.32);
  }%
}

\newcommand{\halink}[3]{{\href{#3}{#1\hspace{0.32em}\textcolor{mqaccent}{\textsf{#2}}}}}
\newcommand{\halinksep}{\hspace{0.85em}\textcolor{black!25}{\rule[-0.2ex]{0.5pt}{1.55ex}}\hspace{0.85em}}
\newcommand{\resourcelinks}{%
  \makebox[\linewidth][c]{\small%
    \halink{\icoglobe}{Project Page}{https://realq-bench.mediaprogram.cn}\halinksep
    \halink{\icocode}{Code \& Dataset}{https://huggingface.co/datasets/RealQ-Bench/RealQ-Bench}\halinksep
    \hyperref[tab:package-index]{\icodata\hspace{0.32em}\textcolor{mqaccent}{\textsf{Task Index}}}%
  }%
}

\newcommand{\mqbench}{\textbf{RealQ-Bench}}
\newcommand{\mqcal}{MQCal}

\newcommand{\preprintlogos}{%
  \noindent\raisebox{5pt}[24pt][0pt]{\resizebox{!}{14pt}{%
    \begin{tikzpicture}[x=1pt,y=1pt]
      \foreach \x/\y in {5/24.94,15.01/24.94,25.02/24.94,42.01/24.94,62.94/24.94,
        76.89/25.02,90.84/25.02,104.80/24.94,15.01/14.93,35.03/14.93,48.98/14.93,
        62.94/14.93,83.87/15.01,104.79/14.93,83.87/5}
        \fill[black] (\x,\y) circle[radius=5pt];
    \end{tikzpicture}}}%
  \hspace{13pt}%
  \raisebox{7pt}{\includegraphics[height=10pt]{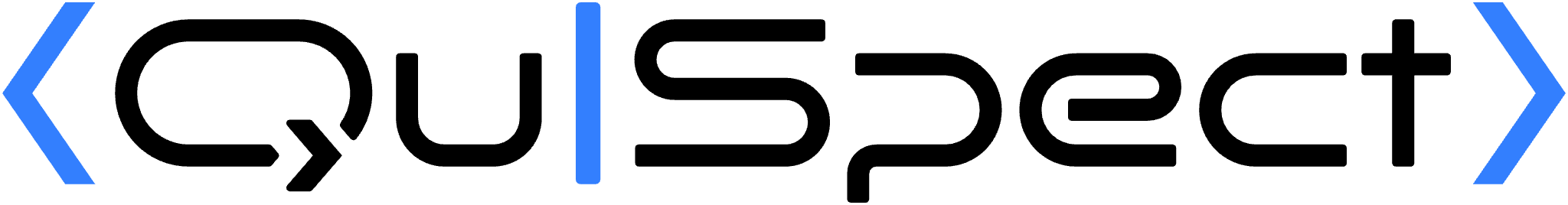}}%
  \hspace{13pt}%
  \raisebox{5.7pt}{\includegraphics[height=12.6pt]{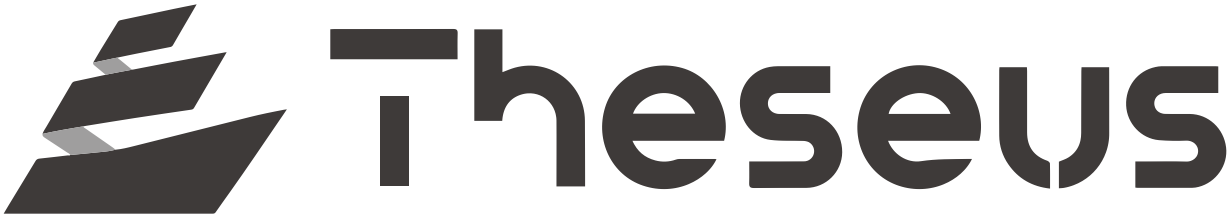}}%
  \hfill
  \raisebox{3.25pt}{\includegraphics[height=17.5pt]{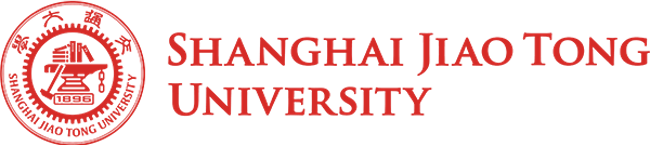}}%
  \hspace{12pt}%
  \raisebox{2.55pt}{\includegraphics[height=18.9pt]{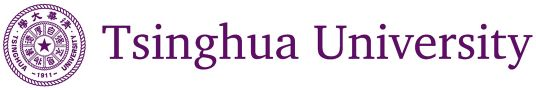}}\par
}
\title{\mqlogo\hspace{0.42em}\zxhadd{RealQ-Bench: Evaluating AI Agents on Core Tasks\\[2pt]for Autonomous Quantum Laboratories}}

\newcommand{\rqName}[2]{\mbox{#1\textsuperscript{#2}}}
\author{%
  \rqName{Xuanhe Zhou}{1,2*}, \rqName{Tianjie Hu}{3*}, \rqName{Xusheng Xu}{4*}, 
  \rqName{Xiaoxiao Hu}{4}, 
  \rqName{Yukai Wu}{1,2}, 
  \rqName{Ding Wang}{3}, \rqName{Buke Hu}{3},\\   \rqName{Hongxu Liu}{3}, \rqName{Jianqiao Deng}{3},
  \rqName{Hongtao Xue}{4}, \rqName{Runqing Zhang}{4}, 
  \rqName{Zhixin Cui}{2}, 
  \rqName{Mingyu Gao}{1,2}, \rqName{Nuozhou Fang}{2},\\ 
  \rqName{Shixuan Zhu}{5}, \rqName{Jiaxin Tian}{2},
  \rqName{Fan Wu}{1,2\textdagger}, 
  \rqName{Hongbin Liu}{3\textdagger}, \rqName{Zhenghao Fang}{3\textdagger}, 
  \rqName{Gui-Lu Long}{6\textdagger} %
}
\date{}
\newcommand{\rqAffiliations}{%
  \textsuperscript{1} Shanghai Jiao Tong University
  \textsuperscript{2} Theseus Labs
  \textsuperscript{3} TAIYI Quantum
  \textsuperscript{4} QuSpect
  \textsuperscript{5} Scientica Labs
  \textsuperscript{6} Tsinghua University
  }
\makeatletter
\renewcommand{\@maketitle}{%
  \thispagestyle{plain}%
  \begingroup
    \setlength{\parskip}{0pt}%
    \vspace*{-50pt}%
    \preprintlogos
    \vskip 6pt{\color{preprintblue}\hrule height .5pt}%
    \vskip 8pt
    \centering
    {\fontsize{16}{18.5}\selectfont\bfseries\@title\par}%
    \vskip 7pt
    {\fontsize{9.7}{12}\selectfont\@author\par}%
    \vskip 4pt
    {\small\rqAffiliations\par}%
    \vskip 2pt
    {\footnotesize\textsuperscript{*}Equal contribution\qquad
     \textsuperscript{\textdagger}Corresponding authors\par}%
  \endgroup
}
\makeatother

\definecolor{wbBlue}{HTML}{435E84}
\definecolor{wbPale}{HTML}{F0F4F8}
\definecolor{wbLine}{HTML}{C3CCD7}
\definecolor{wbSlate}{HTML}{58677A}
\definecolor{wbSage}{HTML}{4F887B}
\definecolor{wbRose}{HTML}{AB645D}
\definecolor{wbViolet}{HTML}{837395}
\definecolor{wbOchre}{HTML}{B38955}
\definecolor{wbInk}{HTML}{232833}
\definecolor{wbDust}{HTML}{F6F6F8}
\colorlet{summaryrow}{wbPale}
\colorlet{regimerowII}{wbPale}
\colorlet{chipbg}{wbPale}
\colorlet{mqaccent}{preprintblue}
\newcommand{\rqTab}{\footnotesize\setlength{\tabcolsep}{3.5pt}\renewcommand{\arraystretch}{1.16}}
\newcommand{\rqGroup}[2]{\rowcolor{wbPale}[0pt][0pt]\multicolumn{#1}{@{}l@{}}{\hspace{3pt}\strut\textbf{#2}}\\}
\newcommand{\rqNote}[1]{\par\vspace{3pt}{\raggedright\footnotesize #1\par}}
\newcommand{\rqLead}[1]{\par\noindent\phantomsection\textbf{#1.}\enspace\ignorespaces}
\newcommand{\rqFigFont}{\fontfamily{phv}\fontsize{8.2}{9.4}\selectfont}
\newcommand{\rqFigSmall}{\fontfamily{phv}\fontsize{7.4}{8.5}\selectfont}
\newcommand{\rqFigTitle}{\fontfamily{phv}\bfseries\fontsize{9.2}{10}\selectfont}
\tikzset{wplot/.style={x=1pt,y=1pt,inner sep=0pt,outer sep=0pt,line cap=round,line join=round,font=\rqFigFont,text=wbInk},
wtitle/.style={font=\rqFigTitle,anchor=west},wsmall/.style={font=\rqFigSmall},wgrid/.style={draw=wbLine!80,line width=.35pt,densely dotted},
waxis/.style={draw=wbSlate,line width=.5pt}}
\begin{document}
\etocdepthtag.toc{mtmain}

\pdfbookmark[1]{Title and abstract}{rq.front}
\maketitle

\input{sections/00_abstract}

\input{sections/01_introduction}

\input{sections/02_related_work}
\input{sections/03_design_principles}
\input{sections/04_dataset}
\input{sections/05_evaluation_protocol}
\input{sections/06_experiments}
\input{sections/07_discussion}

\clearpage
\renewcommand{\bibfont}{\small}
\renewcommand{\bibsection}{\pdfbookmark[1]{References}{rq.refs}\section*{\refname}\markboth{}{\MakeUppercase{\refname}}}
\setlength{\bibsep}{3pt plus 1pt minus 1pt}
\bibliographystyle{IEEEtran}
\bibliography{references}
\clearpage
\appendix

\input{appendix/app_datasheet}
\input{appendix/app_inventory}
\input{appendix/app_task_cards}

\FloatBarrier
\end{document}

%% file: sections/00_abstract.tex
\begin{abstract}
\looseness=-1 To run quantum experiments autonomously, AI agents must design circuits, adapt them to hardware constraints, and use noisy measurements to decide what to test next. Existing benchmarks rarely assess whether agents that excel at circuit design can also infer physical parameters from experimental data. We introduce \mqbench{}, a benchmark of 20 quantum laboratory workflows spanning eight task families. The 7 simulation and 13 hardware-oriented workflows range from mapping circuits onto a grid of qubits to estimating excitation energies from spectra. Each task specifies what the agent can observe and which resources it can use. Executable verifiers check solutions against mathematical constraints and physical tolerances. We evaluate 14 model--harness configurations across \wyk{308} scored runs. The mean overall score across configurations is \wyk{0.3109}. GPT-6.3 Astra with Codex leads overall (0.5869) and earns full credit on all four compilation tasks (yet ranks 13th on pulse calibration from archived scans). On the three inference tasks, even the best configuration averages only \wyk{0.2393}.
\par\vspace{5pt}\noindent\resourcelinks
\end{abstract}

%% file: sections/01_introduction.tex
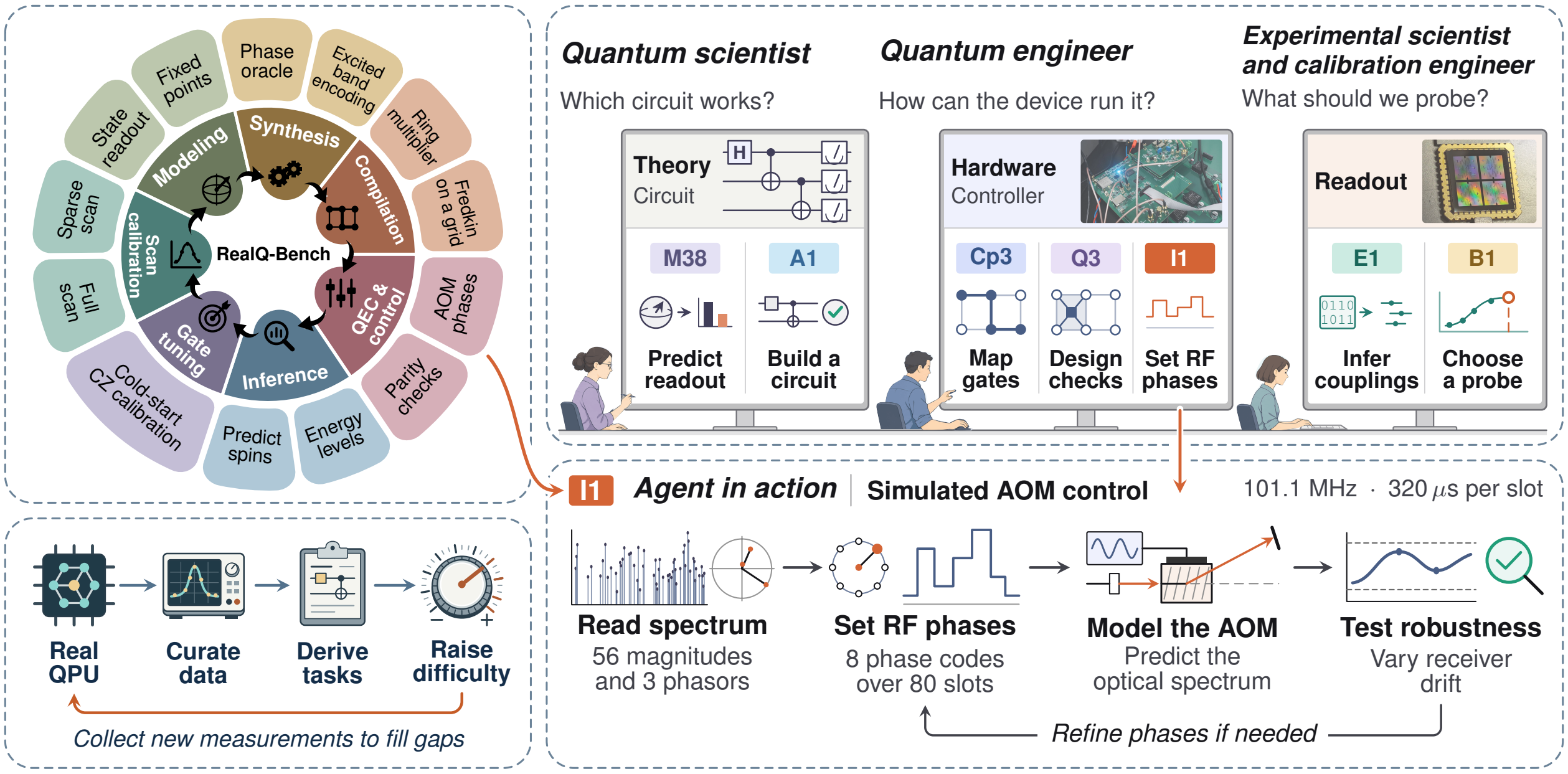
\begin{figure}[!ht]
\centering
\input{figures/fig_daily_decisions}
\caption{\textbf{From quantum laboratory work to agent tasks in RealQ-Bench.}
\mbox{\textit{(1) Upper right.}} Each screen pairs a typical laboratory role with example tasks an agent could perform.
\mbox{\textit{(2) Upper left.}} The inner ring shows the seven domains of RealQ-Bench, and the outer ring links to selected tasks in each domain (Table~\ref{tab:package-index}).
\mbox{\textit{(3) Lower right.}} In I1, the agent tunes radio-frequency (RF) phases for a simulated acousto-optic modulator (AOM) to match a target spectrum despite receiver drift.
\mbox{\textit{(4) Lower left.}} Our automated pipeline turns curated measurements from real quantum processors into progressively harder tasks. We collect new measurements to fill gaps in task coverage.}
\label{fig:everyday-work}
\end{figure}

\section{Introduction}
\label{sec:intro}

AI agents now contribute to a wide range of scientific endeavors, from experimentally validated protein design to crystal property prediction and electronic circuit design~\citep{uehara2026gpt6protein,wang2026hyff,anthropic2026electronics}. Quantum laboratories offer a particularly promising yet demanding setting for these agents. As quantum computing advances toward the MEGAQUOP era, in which quantum computers could reliably execute one million operations in a single computation~\citep{preskill2025beyond}, the ability to simultaneously control more qubits expands both the range of scientific questions researchers can investigate and the variety of experiments they can design to address them.

This growing experimental freedom poses a fundamental challenge. As the space of possible experiments rapidly expands, researchers must determine which experiments are most informative under practical hardware and measurement constraints. As illustrated in Figure~\ref{fig:everyday-work}, this requires closely coordinated decisions across multiple roles, from quantum scientists designing circuits and quantum engineers mapping them onto physical devices to experimental scientists interpreting measurements and selecting subsequent probes. This raises a natural question: \emph{Can AI agents autonomously navigate this expanding experimental space and refine their decisions based on experimental feedback?}

\rqLead{From a specification to an experiment}
Consider three other decisions an agent might make. In \emph{compilation}, a six-qubit circuit must run on a $2\times3$ grid. Only neighbors can interact directly. A better placement can save gates, provided the transformed circuit preserves the target operation. In \emph{instrument control}, the engineer fixes pulse timing and amplitude. The agent chooses phases that concentrate power in the desired frequency bands of an acousto-optic modulator while suppressing unwanted peaks. In \emph{error correction}, the agent must find one pattern of parity checks that identifies single-qubit errors at several code sizes. Its weakest encoding rate across sizes determines the quality of the design. Each decision calls for a different test of success.

\rqLead{What existing evaluations measure}
Recent studies illustrate the range of evidence available for such tests. Claude improved quantum circuits using feedback on resource costs~\citep{gu2026quantumcircuits}, and Gemini produced quantum programs with machine-checked proofs of correctness and resource bounds~\citep{shirobokov2026verified}. AlphaQubit inferred logical errors from experimental surface-code measurements~\citep{bausch2024decoding}. Other agents have restored a laser lock in a neutral-atom experiment and refined calibrations on a six-qubit superconducting chip~\citep{anthropic2026mhs,yankelevich2026agentic}. These studies establish what individual systems can do in specific experiments. Comparing systems across experiments also requires specifying the evidence available at decision time and the precision the measurements justify.

QCalEval tests the interpretation of calibration plots~\citep{cao2026qcaleval}. StabilizerBench verifies circuits for quantum error correction~\citep{paz2026stabilizerbench}. QIQCBench evaluates agents on tasks that include calibration, control, and compilation in a virtual laboratory~\citep{guo2026qiqcbench}. One question remains open. Do agents that design efficient circuits also recover hidden physical parameters from measurements on a processor, or choose useful probes when they can query a device model?

\rqLead{Our approach}
To address this evaluation gap, we introduce \textbf{\mqbench{}}, a benchmark designed to systematically evaluate AI agents across quantum laboratory workflows. \textbf{\mqbench{}} is built around three core design principles. (1) \textbf{\mqbench{}} incorporates large-scale experimental data collected from quantum processors, including 286,700 measurement shots across 150 circuits and 420 calibration cases comprising spectroscopy, Rabi, and Ramsey scans, enabling agents to reason over noisy measurements under realistic experimental conditions. (2) \textbf{\mqbench{}} provides 22 executable task packages covering 20 scientific workflows across eight task families. Its automated execution framework provisions isolated environments, loads task-specific data and tools, and supports adaptive experimentation through a six-qubit digital twin with explicit time and measurement budgets. (3) \textbf{\mqbench{}} employs a trajectory-driven task refinement and verification framework that jointly optimizes task specifications, reference solutions, and executable verifiers. Each workflow is evaluated against task-specific mathematical constraints, physical tolerances, and resource costs, enabling automated assessment without relying on LLM judges.

\rqLead{Benchmark Impact}
With \textbf{\mqbench{}}, we can test whether agents that excel at compiling circuits can also calibrate qubits from noisy measurements. GPT-6.3 Astra with Codex ranks first overall and earns full credit on all four compilation tasks, yet ranks 13th of 14 on calibration from archived scans. With all 113 sample points available, it estimates both frequency and amplitude corrections within tolerance in just 23 of 418 eligible cases. With 39 points, it succeeds in 26 cases on the uniform grid and 10 on the nonuniform grid. Even if these successes are disjoint, at least 359 cases remain unsolved on all three grids.%

Our contributions are summarized below.
\begin{itemize}[leftmargin=1.25em,beginpenalty=10000,itemsep=2pt,topsep=3pt,parsep=0pt]
  \item We introduce \textbf{\mqbench{}}, a benchmark of quantum laboratory workflows spanning eight task families. We pair processor measurements with circuit descriptions and session records to test generalization within an experiment. %
  \item We develop an automated evaluation framework that combines isolated execution, budgeted interaction with a digital twin, and independent verification. %
  \item  We adopt the self-evolving data engine (\emph{data-R1}) to analyze execution trajectories of frontier models to uncover capability gaps and guide the joint evolution of scientific tasks and their verification mechanisms.  
  \item We evaluate 14 model--harness configurations on \textbf{\mqbench{}} over \wyk{308 scored runs}. We find that (1) nine of the 20 workflows remain below half credit for every configuration, (2) the best mean scores for measurement inference and calibration are only \wyk{0.2393} and 0.2828, respectively, and (3) the automatic ranking correlates strongly with the ranking derived from \wyk{130 expert assessments of 94 trajectories} (Spearman's $\rho=\wyk{0.898}$).
\end{itemize}

%% file: figures/fig_daily_decisions.tex
\begingroup%
\definecolor{qlInk}{HTML}{16161A}%
\definecolor{qlQuiet}{HTML}{41424A}%
\definecolor{qlV}{HTML}{403E59}%
\definecolor{qlB}{HTML}{485D85}%
\definecolor{qlG}{HTML}{247C71}%
\definecolor{qlFrame}{HTML}{B9B9BB}%
\definecolor{qlGold}{HTML}{CC602E}%
\definecolor{qlWarm}{HTML}{FAF0E9}%
\definecolor{qlCool}{HTML}{EFF1FD}%
\definecolor{qlStone}{HTML}{F3F3EF}%
\definecolor{qlAccent}{HTML}{D46435}%
\definecolor{qlGreen}{HTML}{219D78}%
\definecolor{rqM}{HTML}{58547C}%
\definecolor{rqMbg}{HTML}{DDD9F1}%
\definecolor{rqA}{HTML}{366998}%
\definecolor{rqAbg}{HTML}{C8E5F5}%
\definecolor{rqCp}{HTML}{355386}%
\definecolor{rqCpbg}{HTML}{D1DBFA}%
\definecolor{rqQ}{HTML}{64528A}%
\definecolor{rqQbg}{HTML}{E5DBF4}%
\definecolor{rqI}{HTML}{BB4921}%
\definecolor{rqIbg}{HTML}{F9D9C3}%
\definecolor{rqE}{HTML}{196559}%
\definecolor{rqEbg}{HTML}{C6E9DF}%
\definecolor{rqB}{HTML}{85601D}%
\definecolor{rqBbg}{HTML}{F7E4B8}%
\definecolor{rqK}{HTML}{845345}%
\definecolor{rqKbg}{HTML}{F4D6CB}%
\def\qfont#1{\fontfamily{phv}\fontsize{#1}{#1}\selectfont}%
\resizebox{\linewidth}{!}{%
\begin{tikzpicture}[x=1mm,y=-1mm,inner sep=0pt,outer sep=0pt,text=qlInk,
  line cap=round,line join=round,arr/.style={->,>=stealth,line width=.8pt,draw=qlG},
  arm/.style={line width=.7pt,draw=qlG}]

  \path[use as bounding box] (-1.6,-1.75) rectangle (185.7,90.15);
  \definecolor{rqOutline}{HTML}{6C8499}
  \tikzset{rqModule/.style={draw=rqOutline,line width=.65pt,
    dash pattern=on 2.60pt off 2.15pt,rounded corners=3.25mm,
    line cap=round,line join=round}}
  \draw[rqModule] (-1.35,-1.5) rectangle (61.69,58.10);
  \draw[rqModule] (-1.35,59.97) rectangle (61.69,89.90);
  \draw[rqModule] (63.59,-1.5) rectangle (185.45,51.15);
  \draw[rqModule] (63.59,53.02) rectangle (185.45,89.90);
  \fill[white] (138.27,50.50) rectangle (140.81,53.60);
  \definecolor{rqSteel}{HTML}{53728D}
  \definecolor{rqNavy}{HTML}{132D49}
  \definecolor{rqAmber}{HTML}{FFBB4F}
  \definecolor{rqWave}{HTML}{41E9CD}
  \definecolor{ringI}{HTML}{C65C27}
  \definecolor{ringA}{HTML}{2088B7}
  \definecolor{ringCp}{HTML}{237F81}
  \definecolor{dModel}{HTML}{6C795D}
  \definecolor{dSynth}{HTML}{8F7140}
  \definecolor{dCompile}{HTML}{A3664C}
  \definecolor{dControl}{HTML}{9F656E}
  \definecolor{dInfer}{HTML}{59798F}
  \definecolor{dGate}{HTML}{79718E}
  \definecolor{dScan}{HTML}{4C7E78}
  \definecolor{dLeaf}{HTML}{BCC7AD}
  \definecolor{dSun}{HTML}{DEC89A}
  \definecolor{dOrange}{HTML}{DFB69E}
  \definecolor{dRust}{HTML}{D6AFB8}
  \definecolor{dSky}{HTML}{AFC8D7}
  \definecolor{dSlate}{HTML}{C4BED6}
  \definecolor{dMint}{HTML}{A7C9C0}
  \begin{scope}[shift={(30.17,28.30)},scale=.814,transform shape]
    \begin{scope}[y=1mm]
      \fill[white] (0,0) circle (13.2mm);
      \def\rqDomain#1#2#3#4#5#6#7{%
        \path[fill=#3,draw=white,line width=1.06pt]
           (#1:21.84) arc[start angle=#1,end angle=#2,radius=21.84]
           -- (#2:12.07) arc[start angle=#2,end angle=#1,radius=12.07] -- cycle;
        \fill[#3] (#4:12.16) circle (3.87mm);
        \node[text=white,align=center,rotate=#5,font=\qfont{#6}\bfseries] at (#4:18.25) {#7};}
      \def\rqExample#1#2#3#4#5#6#7#8{%
        \path[fill=#3]
          ({#1-5.94}:34.81)
          arc[start angle={#1-5.94},end angle={#2+5.94},radius=34.81]
          .. controls ({#2+3.12}:34.85) and ({#2+.78}:33.59) ..
             ({#2+.825}:32.05)
          -- ({#2+1.08}:24.46)
          .. controls ({#2+1.13}:23.44) and ({#2+3.17}:22.75) ..
             ({#2+5.82}:22.73)
          arc[start angle={#2+5.82},end angle={#1-5.82},radius=22.73]
          .. controls ({#1-3.17}:22.75) and ({#1-1.13}:23.44) ..
             ({#1-1.08}:24.46)
          -- ({#1-.825}:32.05)
          .. controls ({#1-.78}:33.59) and ({#1-3.12}:34.85) ..
             ({#1-5.94}:34.81) -- cycle;
        \node[rotate=#5,align=center,text=black,font=\qfont{#6}] at (#4:28.53) {#7};
        \node at (#4:28.53) {\hyperref[hbr:#8]{\phantom{\rule{7.3mm}{6.9mm}}}};}
      \rqDomain{154}{103}{dModel}{128.5}{38.5}{8.26}{Modeling}
      \rqExample{154}{128.5}{dLeaf}{141.25}{51.25}{8.05}{State\\readout}{H24}
      \rqExample{128.5}{103}{dLeaf}{115.75}{25.75}{8.05}{Fixed\\points}{H23}
      \rqDomain{103}{52}{dSynth}{77.5}{-12.5}{8.20}{Synthesis}
      \rqExample{103}{77.5}{dSun}{90.25}{.25}{8.05}{Phase\\oracle}{H04}
      \rqExample{77.5}{52}{dSun}{64.75}{-25.25}{7.05}{Excited\\band\\encoding}{H07}
      \rqDomain{52}{0}{dCompile}{26}{-64}{7.05}{Compilation}
      \rqExample{52}{26}{dOrange}{39}{-51}{7.3}{Ring\\multiplier}{H08}
      \rqExample{26}{0}{dOrange}{13}{-77}{7.45}{Fredkin\\on a grid}{H10}
      \rqDomain{0}{-56}{dControl}{-28}{62}{7.65}{QEC \&\\control}
      \rqExample{0}{-28}{dRust}{-14}{76}{7.99}{AOM\\phases}{H15}
      \rqExample{-28}{-56}{dRust}{-42}{48}{7.99}{Parity\\checks}{H12}
      \rqDomain{-56}{-108}{dInfer}{-82}{8}{8.15}{Inference}
      \rqExample{-56}{-82}{dSky}{-69}{21}{7.99}{Energy\\levels}{H17}
      \rqExample{-82}{-108}{dSky}{-95}{-5}{7.99}{Predict\\spins}{H18}
      \rqDomain{-108}{-153}{dGate}{-130.5}{-40.5}{7.73}{Gate\\tuning}
      \rqExample{-108}{-153}{dSlate}{-130.5}{-40.5}{7.99}{Cold-start\\CZ calibration}{H22}
      \rqDomain{-153}{-206}{dScan}{-179.5}{-89.5}{7.15}{Scan\\calibration}
      \rqExample{-153}{-179.5}{dMint}{-166.25}{-76.25}{7.94}{Full\\scan}{H19}
      \rqExample{-179.5}{-206}{dMint}{-192.75}{77.25}{7.94}{Sparse\\scan}{H20}
      \node[text=black,font=\qfont{7.66}\bfseries] at (.84,0) {RealQ-Bench};

      \tikzset{rqGlyph/.style={draw=black,line width=.63pt,line cap=round,line join=round}}
      \begin{scope}[shift={(128.5:12.16)},rqGlyph]
        \draw (0,0) circle (2.02mm);
        \draw[line width=.46pt] (0,0) ellipse (2.02mm and .70mm);
        \draw[line width=.45pt] (0,-2.26)--(0,2.3);
        \draw[line width=.92pt] (0,0)--(1.72,1.74);
        \fill[black] (1.95,1.99)--(.87,1.69)--(1.64,.86)--cycle;
        \fill[black] (0,0) circle (.32mm);
      \end{scope}
      \def\rqCog#1#2#3{%
        \begin{scope}[shift={(#1,#2)},scale=#3]
          \foreach \a in {0,45,...,315}{\fill[black,rotate=\a] (-.37,.80) rectangle (.37,1.50);}
          \fill[black] (0,0) circle (1.19mm);
          \fill[dSynth] (0,0) circle (.47mm);
        \end{scope}}
      \begin{scope}[shift={(77.5:12.16)}]
        \rqCog{-1.06}{-.45}{.99}\rqCog{1.17}{.69}{.79}
      \end{scope}
      \begin{scope}[shift={(26:12.16)},rqGlyph]
        \draw[line width=.5pt] (-1.88,1.31)--(1.88,1.31)--(1.88,-1.31)--(-1.88,-1.31)--cycle;
        \draw[line width=1.08pt] (-1.88,1.31)--(0,1.31)--(0,-1.31)--(1.88,-1.31);
        \foreach \xx in {-1.88,0,1.88}{\foreach \yy in {-1.31,1.31}{
          \fill[black] (\xx,\yy) circle (.51mm);}}
      \end{scope}
      \begin{scope}[shift={(-28:12.16)},rqGlyph]
        \foreach \xx/\yy in {-1.55/.86,0/-.68,1.55/.35}{
          \draw[line width=.86pt] (\xx,-1.96)--(\xx,1.96);
          \fill[black,rounded corners=.38pt] ({\xx-.65},{\yy-.47}) rectangle ({\xx+.65},{\yy+.47});}
      \end{scope}
      \begin{scope}[shift={(-82:12.16)},rqGlyph]
        \draw[line width=.91pt] (-.46,.45) circle (1.60mm);
        \draw[line width=1.55pt] (.70,-.73)--(1.91,-1.94);
        \foreach \xx/\yy in {-1.17/.58,-.45/1.18,.23/.83}{\draw[line width=.74pt] (\xx,-.11)--(\xx,\yy);}
      \end{scope}
      \begin{scope}[shift={(-130.5:12.16)},rqGlyph]
        \draw[line width=.77pt] (-.28,-.2) circle (1.90mm) (-.28,-.2) circle (1.04mm);
        \fill[black] (-.28,-.2) circle (.40mm);
        \draw[line width=.88pt] (-.28,-.2)--(1.60,1.68);
        \fill[black] (1.03,1.14)--(1.14,1.94)--(2.01,2.52)--(1.94,1.91)--(2.47,1.93)--(1.83,1.11)--cycle;
      \end{scope}
      \begin{scope}[shift={(-179.5:12.16)},rqGlyph]
        \draw[line width=.8pt] (-2.05,1.98)--(-2.05,-1.81)--(2.22,-1.81);
        \draw[line width=.71pt] (-1.6,-1.12) .. controls (-.45,-1.1) and (-.68,1.64) .. (.31,1.64)
             .. controls (1.16,1.64) and (1.05,-.76) .. (2.06,-.89);
        \foreach \xx/\yy in {-1.35/-.98,-.52/.44,.30/1.64,1.21/.13,1.94/-.9}{
          \fill[black] (\xx,\yy) circle (.29mm);}
      \end{scope}
      \def\rqTurn#1#2#3{%
        \begin{scope}[shift={(#1:11.78)},rotate=#2,xscale={.865*#3}]
          \fill[black] (-2.64,-.38)
            .. controls (-1.72,.97) and (-.42,1.07) .. (.9,.56)
            -- (1.10,1.40)--(2.78,-.63)--(.14,-.86)--(.56,-.13)
            .. controls (-.37,.38) and (-1.74,.33) .. (-2.64,-.38)--cycle;
        \end{scope}}
      \rqTurn{103.7}{13.7}{.91}
      \rqTurn{52.55}{-37.45}{.92}
      \rqTurn{-1.3}{-91.3}{1.04}
      \rqTurn{-55}{-145}{1.04}
      \rqTurn{-106.25}{-196.25}{.87}
      \rqTurn{-155}{-245}{.88}
      \rqTurn{154.5}{64.5}{1}
    \end{scope}
  \end{scope}
  \tikzset{rqFlow/.style={->,>=stealth,line width=.95pt,draw=rqSteel},
    rqAction/.style={align=center,font=\qfont{8.05}\bfseries,text=rqNavy}}
  \begin{scope}
  \definecolor{labEdge}{HTML}{293D4A}
  \definecolor{labMetal}{HTML}{8C9CA5}
  \definecolor{labAlloy}{HTML}{CFD8DA}
  \definecolor{labIvory}{HTML}{F5F5F0}
  \definecolor{labFace}{HTML}{203A47}
  \definecolor{labSignal}{HTML}{8BD5CF}
  \definecolor{labGold}{HTML}{F0D092}
  \definecolor{labCopper}{HTML}{AE5B32}
  \tikzset{labCase/.style={draw=labEdge,line width=.53pt,line join=round},
           labHair/.style={draw=labEdge,line width=.33pt,line cap=round}}
  \begin{scope}[shift={(6.92,68.00)},scale=.965,labCase]
    \foreach \p in {-2.28,0,2.28}{
      \draw[labEdge!85!labMetal,line width=1.03pt]
        (\p,-4.92)--(\p,-3.58) (\p,3.58)--(\p,4.92)
        (-4.92,\p)--(-3.58,\p) (3.58,\p)--(4.92,\p);}
    \draw[fill=labFace,rounded corners=.72mm] (-3.86,-3.86) rectangle (3.86,3.86);
    \draw[labAlloy,line width=.69pt] (-2.54,0)--(-1.27,-2.20)--(1.27,-2.20)--(2.54,0)
      --(1.27,2.20)--(-1.27,2.20)--cycle
      (-2.54,0)--(0,0)--(1.27,-2.20) (0,0)--(1.27,2.20);
    \foreach \xx/\yy in {-2.54/0,-1.27/-2.20,1.27/-2.20,2.54/0,1.27/2.20,-1.27/2.20}
      \fill[labSignal] (\xx,\yy) circle (.60mm);
    \fill[labGold] (0,0) circle (.68mm);
  \end{scope}
  \begin{scope}[shift={(22.42,68.00)},scale=.965,labCase]
    \foreach \x in {-3.44,3.44}{\fill[labEdge] ({\x-.81},3.39) rectangle ({\x+.81},4.18);}
    \draw[fill=labMetal,rounded corners=.54mm] (-4.98,-3.68) rectangle (5.04,3.72);
    \draw[fill=labIvory,rounded corners=.47mm] (-4.98,-3.95) rectangle (5.04,3.22);
    \draw[fill=labFace,line width=.49pt,rounded corners=.24mm] (-4.37,-3.17) rectangle (2.16,2.48);
    \foreach \x in {-2.80,-1.11,.58}{\draw[labMetal!53!labFace,line width=.26pt] (\x,-2.88)--(\x,2.17);}
    \foreach \y in {-1.63,-.34,.95}{\draw[labMetal!53!labFace,line width=.26pt] (-4.10,\y)--(1.88,\y);}
    \draw[labSignal,line width=.78pt] (-4.02,1.38) .. controls (-2.74,1.30) and (-2.19,1.08) .. (-1.74,-.94)
      .. controls (-1.33,-2.94) and (-.75,-2.75) .. (-.37,-.96)
      .. controls (.06,1.11) and (.65,1.34) .. (1.84,1.38);
    \foreach \xx/\yy in {-3.55/1.23,-2.23/.60,-1.65/-.94,-1.09/-2.31,-.26/-.71,.64/1.14,1.52/1.24}
      \fill[labGold] (\xx,\yy) circle (.25mm);
    \draw[labHair,fill=labMetal] (3.58,-1.91) circle (.85mm);
    \draw[labHair,fill=labIvory] (3.51,-2.06) circle (.71mm);
    \draw[labEdge,line width=.42pt] (3.51,-2.06)--(3.85,-2.50);
    \foreach \y in {-.56,.47}{\foreach \x in {2.88,3.82}{\fill[labMetal] (\x,\y) rectangle ({\x+.60},{\y+.54});}}
    \fill[labEdge] (3.19,2.04) circle (.37mm);
    \fill[labCopper] (4.19,2.04) circle (.37mm);
  \end{scope}
  \begin{scope}[shift={(37.92,68.00)},scale=.965,labCase]
    \draw[fill=labMetal,rounded corners=.52mm] (-3.99,-4.52) rectangle (3.99,4.95);
    \draw[labHair,fill=labIvory] (-3.46,-3.98) rectangle (3.46,4.14);
    \draw[labHair,fill=labAlloy,rounded corners=.17mm]
      (-1.86,-3.36)--(-1.86,-4.63)--(-.85,-4.63)
      .. controls (-.78,-5.69) and (.78,-5.69) .. (.85,-4.63)
      --(1.86,-4.63)--(1.86,-3.36)--cycle;
    \fill[labEdge] (0,-4.64) circle (.27mm);
    \draw[labEdge,line width=.62pt] (-2.64,-2.32)--(-.14,-2.32);
    \draw[labMetal,line width=.44pt] (.89,-2.32)--(2.64,-2.32);
    \draw[labEdge,line width=.50pt] (-2.72,-.88)--(2.72,-.88)
      (-2.72,1.03)--(2.72,1.03) (1.05,-.88)--(1.05,1.03);
    \draw[fill=labGold,line width=.44pt] (-2.11,-1.49) rectangle (-.82,-.25);
    \fill[labEdge] (1.05,-.88) circle (.41mm);
    \draw[fill=white,line width=.48pt] (1.05,1.03) circle (.67mm);
    \draw[line width=.44pt] (.38,1.03)--(1.72,1.03) (1.05,.36)--(1.05,1.70);
    \draw[labMetal,line width=.44pt] (-2.64,2.52)--(2.64,2.52) (-2.64,3.30)--(.25,3.30);
  \end{scope}
  \begin{scope}[shift={(53.42,68.00)},scale=.965,labCase]
    \foreach \a in {140,150,...,400}{
      \draw[labMetal,line width=.39pt]
       ({4.48*cos(\a)},{4.48*sin(\a)})--({4.98*cos(\a)},{4.98*sin(\a)});}
    \foreach \a in {140,170,...,350}{
      \draw[labEdge,line width=.69pt]
       ({4.15*cos(\a)},{4.15*sin(\a)})--({5.08*cos(\a)},{5.08*sin(\a)});}
    \foreach \a in {320,350,380,400}{
      \draw[labCopper,line width=.77pt]
       ({4.13*cos(\a)},{4.13*sin(\a)})--({5.12*cos(\a)},{5.12*sin(\a)});}
    \draw[draw=labEdge,fill=labEdge] (0,.36) circle (3.69mm);
    \draw[fill=labMetal,line width=.45pt] (0,.07) circle (3.68mm);
    \foreach \a in {0,15,...,345}{
      \draw[labEdge,line width=.35pt]
        ({3.08*cos(\a)},{.07+3.08*sin(\a)})--({3.58*cos(\a)},{.07+3.58*sin(\a)});}
    \draw[fill=labAlloy,line width=.48pt] (0,-.12) circle (3.05mm);
    \draw[fill=labIvory,draw=white,line width=.49pt] (0,-.12) circle (2.64mm);
    \draw[labCopper,line width=1.34pt] (.42,-.45)--(2.52,-2.12);
    \fill[labCopper] (0,-.12) circle (.47mm);
    \draw[labEdge,line width=.60pt] (-3.79,4.29)--(-2.43,4.29)
      (2.43,4.29)--(3.79,4.29) (3.11,3.61)--(3.11,4.97);
  \end{scope}
  \end{scope}

  \foreach \fromX/\toX in {12.48/16.84,28.72/32.79,43.04/47.9}
    \draw[rqFlow] (\fromX,68.00)--(\toX,68.00);
  \node[rqAction] at (6.92,77.31) {Real\\QPU};
  \node[rqAction] at (22.42,77.31) {Curate\\data};
  \node[rqAction] at (37.92,77.31) {Derive\\tasks};
  \node[rqAction] at (53.42,77.31) {Raise\\difficulty};
  \draw[rqFlow,rounded corners=1.35mm,draw=ringI] (53.42,80.97)--(53.42,83.28)--(6.92,83.28)--(6.92,80.97);
  \node[font=\qfont{7.95}\itshape,text=rqNavy] at (30.17,86.65) {Collect new measurements to fill gaps};
  \begin{scope}[shift={(-.06,0)}]
  \def\qlDetail#1#2#3#4#5#6{%
    \begin{scope}
      \clip[rounded corners=1.1pt] (#1) rectangle (#2);
      \node[opacity=#6] at (#3) {#5};
    \end{scope}}
  \tikzset{thinwire/.style={line width=.54pt},softwire/.style={line width=.39pt},
    smallarrow/.style={->,>=stealth,line width=.65pt},taskname/.style={anchor=north,align=center,font=\qfont{7.55}\bfseries}}

  \tikzset{roleHead/.style={font=\qfont{9.75}\bfseries\itshape,anchor=west},
    roleAsk/.style={font=\qfont{8.05},anchor=west,text=qlQuiet}}
  \node[roleHead] at (65.23,4.20) {Quantum scientist};
  \node[roleHead] at (103.44,4.20) {Quantum engineer};
  \node[roleHead,font=\qfont{8.6}\bfseries\itshape] at (146.98,2.30) {Experimental scientist};
  \node[roleHead,font=\qfont{8.6}\bfseries\itshape] at (146.98,5.85) {and calibration engineer};
  \node[roleAsk] at (65.23,9.85) {Which circuit works?};
  \node[roleAsk] at (103.44,9.85) {How can the device run it?};
  \node[roleAsk] at (146.98,9.85) {What should we probe?};
  \def\qMonitor#1#2#3{%
    \filldraw[draw=qlQuiet!75,fill=qlFrame!65,line width=.45pt]
      ({(#1+#2)/2-1.04},46.30) rectangle ({(#1+#2)/2+1.04},49.00);
    \filldraw[draw=qlQuiet!70,fill=qlFrame!60,line width=.45pt,rounded corners=.45pt]
      ({(#1+#2)/2-3.8},48.98) rectangle ({(#1+#2)/2+3.8},49.45);
    \filldraw[draw=qlQuiet!76,fill=qlFrame!92,line width=.58pt,rounded corners=1.7pt]
      (#1,13.35) rectangle (#2,46.95);
    \fill[white,rounded corners=1.1pt] ({#1+.55},13.95) rectangle ({#2-.55},46.20);
    \fill[#3] ({#1+.55},13.95) rectangle ({#2-.55},25.15);
    \draw[qlFrame!80,softwire] ({#1+.55},25.15)--({#2-.55},25.15);}
  \qMonitor{72.64}{102.24}{qlStone}
  \qMonitor{110.79}{145.89}{qlCool}
  \qMonitor{154.39}{183.55}{qlWarm}
  \def\qlTagPair#1#2#3{%
    \node[anchor=west,font=\qfont{7.95}\bfseries] at (#1,17.86) {#2};
    \node[anchor=west,font=\qfont{7.35},text=qlQuiet] at (#1,21.24) {#3};}
  \qlTagPair{74.06}{Theory}{Circuit}
  \qlTagPair{112.16}{Hardware}{Controller}
  \node[anchor=west,font=\qfont{7.95}\bfseries] at (155.7,19.55) {Readout};
  \qlDetail{127.69,14.55}{144.65,24.55}{136.46,19.75}{18.75}{\includegraphics[width=18.75mm]{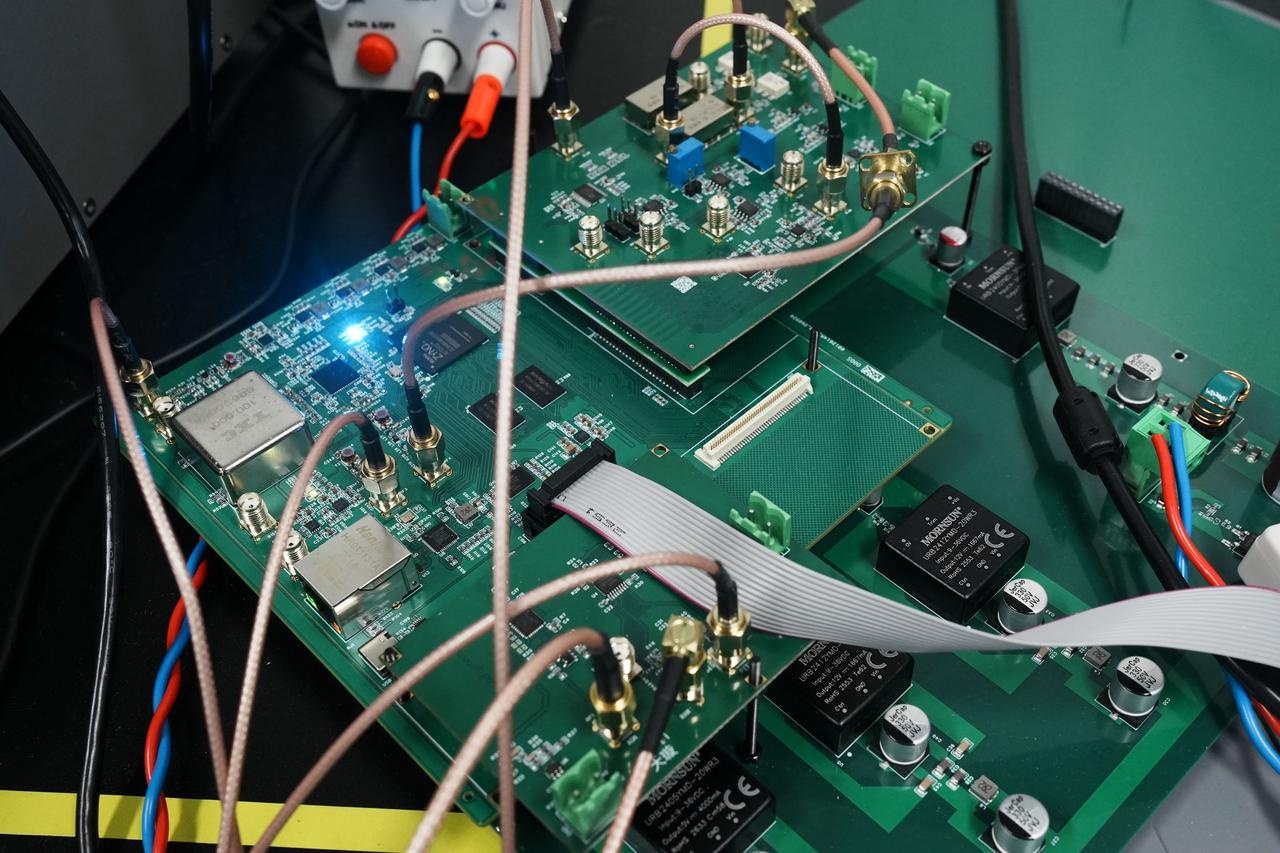}}{.70}
  \qlDetail{168.65,14.55}{182.35,24.55}{175.62,19.48}{18.65}{\includegraphics[width=18.65mm]{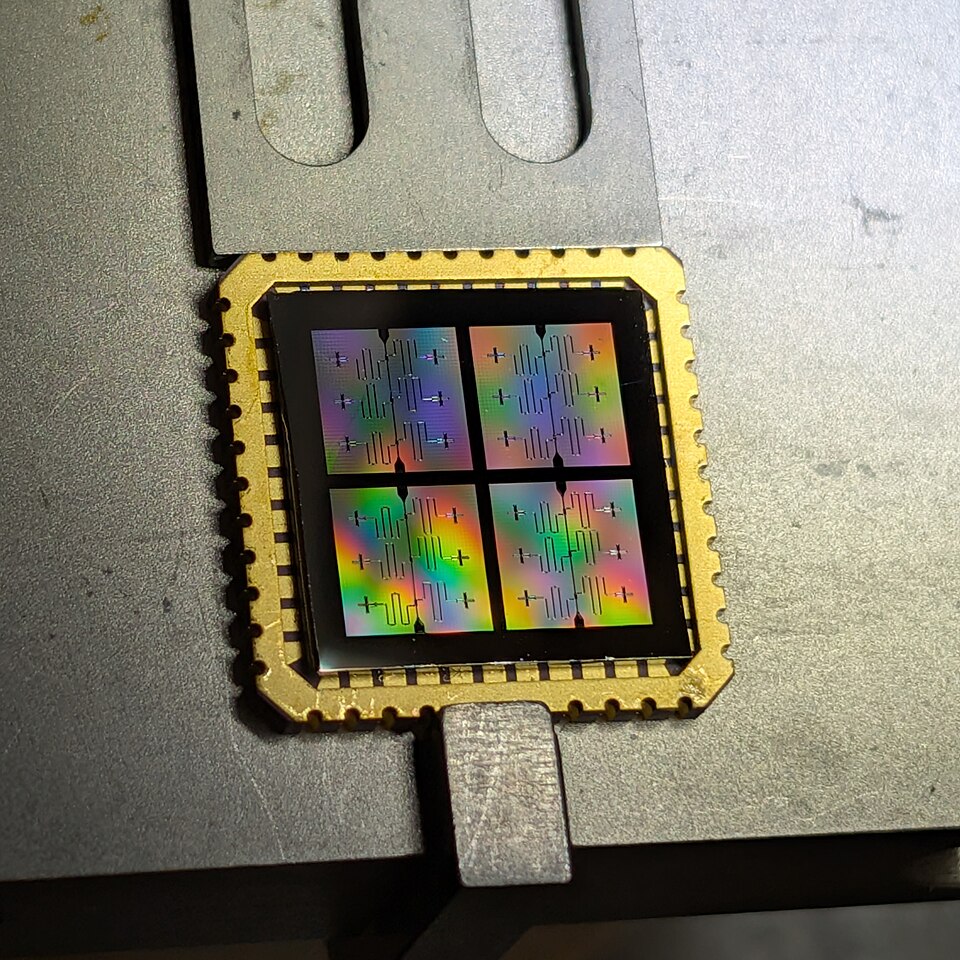}}{.73}
  \foreach \xx in {87.47,122.67,133.96,168.94}
    \draw[qlFrame!68,softwire] (\xx,26.92)--(\xx,44.95);
  \fill[qlFrame!38] (65.12,49.40) rectangle (183.55,49.95);
  \draw[qlQuiet!79,thinwire] (65.12,49.40)--(183.55,49.40);
  \begin{scope}[shift={(84.85,19.55)},scale=.848,draw=qlV,text=qlV]
    \foreach \y in {-4.1,0,4.1}{\draw[thinwire] (0,\y)--(18.0,\y);}
    \draw[thinwire] (6.7,-4.1)--(6.7,0) (11,0)--(11,4.1);
    \fill[qlV] (6.7,-4.1) circle (.59mm) (11,0) circle (.59mm);
    \foreach \x/\y in {6.7/0,11/4.1}{
      \draw[thinwire,fill=white] (\x,\y) circle (1.25mm);
      \draw[thinwire] ({\x-1.25},\y)--({\x+1.25},\y) (\x,{\y-1.25})--(\x,{\y+1.25});}
    \node[draw=qlV,fill=qlCool,thinwire,minimum size=2.78mm,font=\qfont{6.1}\bfseries] at (2.3,-4.1) {H};
    \foreach \y in {-4.1,0,4.1}{
      \draw[thinwire,fill=white] (13.9,{\y-1.55}) rectangle (17.45,{\y+1.55});
      \draw[softwire] (14.48,{\y+.51}) arc[start angle=180,end angle=360,radius=1.19mm];
      \draw[thinwire] (15.66,{\y+.81})--(16.38,{\y-.98});}
  \end{scope}
  \begin{scope}[shift={(64.99,19.008)},scale=.58]
    \clip   (0.650,47.540)--(0.542,47.000)--(0.812,46.676)--(1.352,46.460)--(2.918,46.460)--(3.674,44.300)--(4.646,42.626)--
  (5.294,41.708)--(5.618,41.168)--(6.050,41.276)--(6.212,40.412)--(5.240,40.142)--(4.646,40.034)--(4.160,40.034)--
  (3.404,39.764)--(2.972,39.008)--(3.026,38.090)--(3.404,37.280)--(3.890,37.064)--(4.160,36.578)--(4.808,36.254)--
  (5.510,36.254)--(5.888,36.524)--(6.590,35.552)--(7.670,35.120)--(8.534,35.066)--(9.506,35.282)--(10.748,35.930)--
  (11.126,36.308)--(11.396,36.902)--(11.180,37.874)--(11.126,38.576)--(11.396,38.792)--(11.234,39.224)--(11.504,39.980)--
  (11.072,40.304)--(10.910,40.628)--(10.694,40.844)--(10.532,41.438)--(10.262,41.816)--(9.560,41.870)--(8.642,41.546)--
  (8.048,42.410)--(8.534,43.058)--(8.588,44.246)--(9.344,46.082)--(9.776,47.270)--(9.506,48.728)--(9.776,48.998)--
  (10.748,48.620)--(11.018,48.242)--(13.016,47.108)--(13.232,45.812)--(13.664,45.326)--(12.962,45.110)--(13.070,44.840)--
  (14.366,45.056)--(14.852,44.786)--(15.338,44.948)--(15.446,45.218)--(16.094,45.380)--(16.148,45.650)--(15.446,45.650)--
  (15.500,45.974)--(15.176,46.298)--(15.392,46.568)--(15.122,47.054)--(14.798,47.270)--(14.582,47.648)--(13.826,48.080)--
  (11.504,50.402)--(11.288,50.834)--(12.260,51.050)--(12.800,50.888)--(13.502,51.266)--(14.366,51.914)--(14.474,52.184)--
  (13.934,52.292)--(12.746,52.400)--(9.452,52.454)--(8.480,52.454)--(7.076,52.400)--(5.024,52.400)--(1.676,52.400)--cycle;
    \node[anchor=north west] at (-0.268,23.078) {\includegraphics[width=56.376mm]{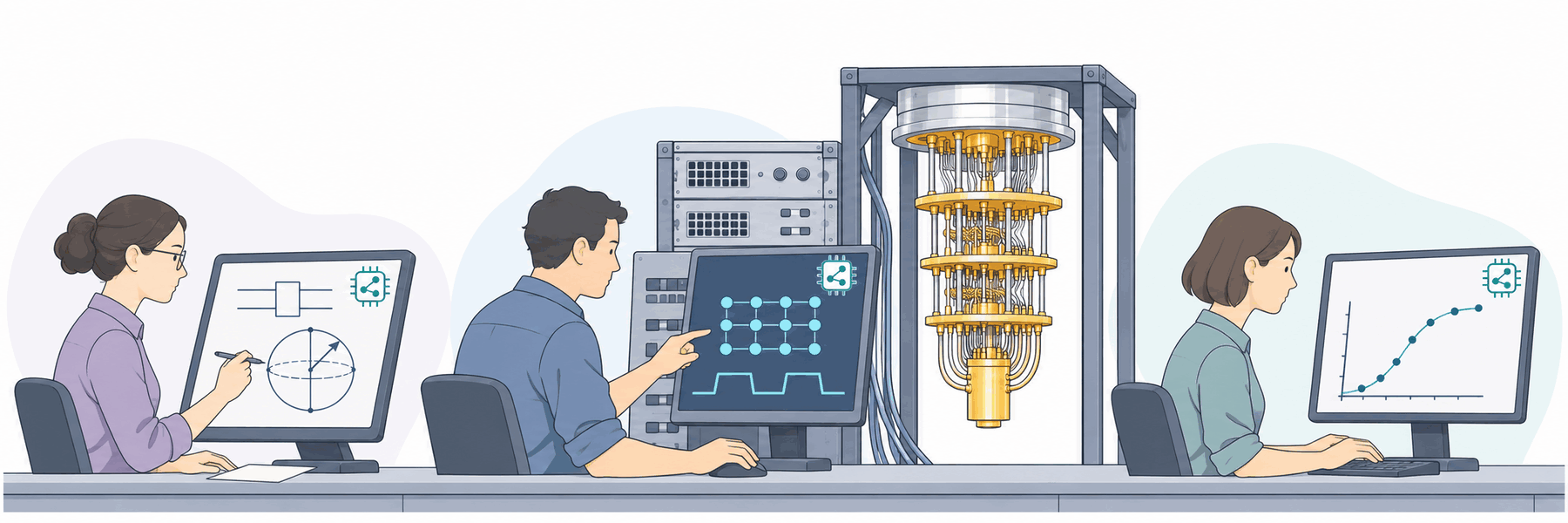}};
  \end{scope}
  \begin{scope}[shift={(71.35,19.008)},scale=.58]
    \clip   (55.831,52.155)--(55.145,48.970)--(54.900,47.647)--(54.949,47.059)--(55.243,46.765)--(55.635,46.618)--(56.762,46.569)--
  (57.056,45.050)--(57.595,43.776)--(58.281,42.894)--(60.143,41.816)--(60.633,41.032)--(61.074,41.032)--(61.368,40.444)--
  (60.976,39.856)--(60.976,39.415)--(60.731,39.268)--(60.731,38.778)--(60.535,38.435)--(60.829,37.945)--(60.878,37.210)--
  (61.221,36.769)--(61.662,36.573)--(61.858,36.230)--(62.348,36.034)--(62.348,36.230)--(62.985,35.985)--(63.524,35.936)--
  (64.161,36.034)--(64.602,36.230)--(65.337,36.230)--(65.974,36.524)--(65.925,36.720)--(66.317,36.818)--(66.513,37.161)--
  (66.660,37.308)--(66.562,37.749)--(66.317,37.994)--(66.072,38.043)--(66.121,38.435)--(65.974,39.121)--(66.023,39.562)--
  (66.268,40.493)--(65.974,40.738)--(65.680,40.836)--(65.680,41.326)--(65.386,41.865)--(65.239,42.306)--(64.847,42.404)--
  (64.014,42.110)--(63.720,42.502)--(64.210,43.041)--(64.210,43.482)--(65.043,44.511)--(65.337,45.687)--(65.533,46.912)--
  (67.444,45.981)--(68.375,45.148)--(69.012,44.511)--(69.502,44.266)--(70.825,44.021)--(71.217,43.972)--(71.413,44.168)--
  (71.315,44.364)--(69.992,45.001)--(69.845,45.393)--(70.188,45.197)--(70.580,45.246)--(70.678,45.540)--(70.482,45.785)--
  (70.237,45.932)--(69.992,46.177)--(69.551,46.226)--(69.257,46.520)--(68.571,46.618)--(67.689,47.402)--(66.366,48.774)--
  (66.072,49.166)--(66.464,49.754)--(66.562,50.146)--(68.424,50.538)--(69.992,50.881)--(70.727,50.489)--(71.511,50.146)--
  (72.050,50.048)--(72.932,50.146)--(73.422,50.489)--(73.912,51.273)--(74.108,51.665)--(73.863,51.959)--(74.892,52.155)--
  (74.549,52.449)--(71.168,52.449)--(70.384,52.253)--(67.052,52.351)--(64.651,52.351)--(64.210,52.155)--cycle;
    \node[anchor=north west] at (31.282,25.548) {\includegraphics[width=51.156mm]{figures/quantum_lab_bench.png}};
  \end{scope}
  \begin{scope}[shift={(76.86,19.008)},scale=.58]
  \filldraw[draw=qlQuiet!65,fill=qlFrame!26,line width=.38pt]
    (133.4,51.35)--(141.4,51.35)--(142.7,52.2)--(133.0,52.2)--cycle;
  \foreach \x in {134.5,135.8,137.1,138.4,139.7,141.0}{\draw[qlQuiet!55,line width=.22pt] (\x,51.56)--({\x+.2},51.94);}
  \draw[qlQuiet!50,line width=.32pt] (135.3,51.92)--(139.7,51.92);

    \clip   (120.950,52.350)--(119.950,48.550)--(119.800,47.650)--(120.000,47.250)--(120.350,47.050)--(120.850,46.950)--(122.800,46.950)--
  (123.000,46.000)--(123.400,45.000)--(123.900,44.150)--(124.550,43.450)--(124.750,42.950)--(125.150,42.750)--(125.450,42.800)--
  (125.700,42.350)--(124.750,42.150)--(124.000,41.700)--(123.750,41.200)--(123.850,40.300)--(124.300,39.250)--(124.850,38.150)--
  (125.550,37.400)--(126.350,36.950)--(127.400,36.800)--(128.350,36.800)--(129.400,37.100)--(130.300,37.750)--(130.850,38.500)--
  (130.900,39.300)--(130.600,39.850)--(130.350,40.400)--(130.350,40.850)--(130.600,41.400)--(130.450,41.550)--(130.150,41.650)--
  (130.000,42.100)--(129.600,42.700)--(129.400,43.050)--(128.900,43.100)--(128.200,42.850)--(127.750,43.500)--(127.450,43.950)--
  (127.750,44.450)--(127.900,45.350)--(128.600,47.200)--(128.750,48.500)--(128.750,49.650)--(128.550,50.250)--(129.250,50.500)--
  (130.950,50.500)--(131.950,50.050)--(132.450,49.900)--(133.550,50.050)--(134.300,50.150)--(134.650,50.250)--(135.100,50.650)--
  (135.450,51.150)--(135.600,51.500)--(135.450,51.650)--(134.900,51.300)--(134.500,51.300)--(133.400,51.600)--(132.800,51.850)--
  (131.800,52.050)--(129.250,52.400)--(127.200,52.400)--(126.050,52.350)--cycle;
    \node[anchor=north west] at (56.100,25.050) {\includegraphics[width=52.200mm]{figures/quantum_lab_bench.png}};
  \end{scope}
  \begin{scope}[shift={(80.27,35.26)},scale=0.533,draw=qlV]
    \filldraw[fill=qlV!8,thinwire] (-6.6,0) circle (3.55mm);
    \draw[softwire] (-10.15,0) arc[start angle=180,end angle=360,x radius=3.55mm,y radius=1.05mm];
    \draw[softwire,densely dashed] (-10.15,0) arc[start angle=180,end angle=0,x radius=3.55mm,y radius=1.05mm];
    \draw[smallarrow] (-6.6,0)--(-4.9,-2.55);
    \draw[smallarrow] (-1.6,0)--(1.4,0);
    \draw[softwire] (3.0,-3.2)--(3.0,3.2)--(10.5,3.2);
    \fill[qlV] (4.1,-2.3) rectangle (6.15,3.2);
    \fill[qlAccent!75] (7.45,.35) rectangle (9.50,3.2);
  \end{scope}
  \begin{scope}[shift={(94.5,35.26)},scale=0.538,draw=qlV]
    \draw[thinwire] (-10,-2.0)--(3.0,-2.0) (-10,2.0)--(3.0,2.0);
    \filldraw[fill=qlV!10,thinwire] (-8.65,-3.45) rectangle (-5.8,-.55);
    \draw[thinwire] (-2.4,-2)--(-2.4,2);
    \fill[qlV] (-2.4,-2) circle (.68mm);
    \draw[thinwire,fill=white] (-2.4,2) circle (1.22mm);
    \draw[thinwire] (-3.62,2)--(-1.18,2) (-2.4,.78)--(-2.4,3.22);
    \draw[thinwire,fill=qlV!7] (7.0,0) circle (2.8mm);
    \draw[qlGreen,line width=1.05pt] (5.7,.0)--(6.6,.9)--(8.4,-1.15);
  \end{scope}
  \begin{scope}[shift={(116.95,35.26)},scale=0.707,draw=qlB]
    \draw[qlB!43,thinwire] (-5,-2.9)--(0,-2.9)--(5,-2.9)--(5,2.9)--(0,2.9)--(-5,2.9)--cycle (0,-2.9)--(0,2.9);
    \draw[line width=.93pt] (-5,-2.9)--(0,-2.9)--(0,2.9)--(5,2.9);
    \foreach \x/\y in {-5/-2.9,0/-2.9,0/2.9,5/2.9}{\fill[qlB] (\x,\y) circle (.92mm);}
    \foreach \x/\y in {5/-2.9,-5/2.9}{\draw[thinwire,fill=white] (\x,\y) circle (.83mm);}
  \end{scope}
  \begin{scope}[shift={(128.32,35.26)},scale=0.703,draw=qlB]
    \fill[qlB!14] (-5,-3) rectangle (0,3);
    \draw[qlB!46,thinwire] (-5,-3)--(5,-3)--(5,3)--(-5,3)--cycle (0,-3)--(0,3);
    \foreach \x in {-5,0}{\foreach \y in {-3,3}{\draw[thinwire] (\x,\y)--(-2.5,0);}}
    \foreach \x in {-5,0,5}{\foreach \y in {-3,3}{\draw[thinwire,fill=white] (\x,\y) circle (.8mm);}}
    \fill[qlB] (-3.4,-.9) rectangle (-1.6,.9);
  \end{scope}
  \begin{scope}[shift={(139.6,35.26)},scale=0.580,draw=qlB]
    \draw[qlB!45,softwire] (-6.9,3.2)--(6.9,3.2);
    \draw[qlAccent,thinwire] (-6.9,.9)--(-5.6,.9)--(-5.6,-2.45)--(-2.8,-2.45)--(-2.8,.8)--(-.5,.8)--(-.5,-1.0)--(2.3,-1.0)--(2.3,-3.2)--(4.65,-3.2)--(4.65,.9)--(6.9,.9);
  \end{scope}
  \begin{scope}[shift={(162.02,35.26)},scale=0.496,draw=qlG]
    \draw[thinwire,fill=qlG!6,rounded corners=.8pt] (-11.35,-3.9) rectangle (-2.9,3.9);
    \node[text=qlG,align=center,font=\fontfamily{pcr}\fontsize{4.9}{4.95}\selectfont] at (-7.1,0) {0110\\1011};
    \draw[smallarrow] (-1.65,0)--(1.45,0);
    \foreach \y/\x/\lo/\hi in {-2.25/5.9/3.5/8.4,.25/8.3/5.6/10.7,2.75/6.9/4.65/9.3}{
      \draw[thinwire] (\lo,\y)--(\hi,\y);
      \fill[qlG] (\x,\y) circle (.63mm);}
  \end{scope}
  \begin{scope}[shift={(175.92,35.26)},scale=0.617,draw=qlG]
    \draw[qlG!62,thinwire] (-8.4,-3.9)--(-8.4,3.75)--(8.7,3.75);
    \draw[thinwire] (-7.3,2.6) .. controls (-2.2,2.5) and (-2.0,-2.8) .. (3.85,-2.8);
    \foreach \x/\y in {-6.5/2.45,-3.9/1.6,-1.7/-.25,1.6/-2.2}{\fill[qlG] (\x,\y) circle (.58mm);}
    \draw[qlGold,thinwire,densely dashed] (5.0,3.75)--(5.0,-2.95);
    \draw[qlGold,line width=.9pt,fill=white] (5.0,-2.9) circle (1.0mm);
  \end{scope}

  \def\qTask#1#2#3#4#5#6{%
    \node[fill=#3,rounded corners=1.25pt,minimum width=8.4mm,minimum height=3.7mm,
          text=#2,font=\qfont{7.68}\bfseries] at (#1,28.77) {#4};
    \node[anchor=north,align=center,font=\qfont{7.55}\bfseries] at (#1,39.75) {#5};
    \node at (#1,36.00) {\hyperref[hbr:#6]{\phantom{\rule{10.3mm}{19.2mm}}}};}
  \qTask{80.27}{rqM}{rqMbg!80}{M38}{Predict\\readout}{H24}
  \qTask{94.5}{rqA}{rqAbg!90}{A1}{Build a\\circuit}{H04}
  \qTask{116.95}{rqCp}{rqCpbg!88}{Cp3}{Map\\gates}{H10}
  \qTask{128.32}{rqQ}{rqQbg!85}{Q3}{Design\\checks}{H14}
  \qTask{139.6}{white}{qlAccent}{I1}{Set RF\\phases}{H15}
  \qTask{162.02}{rqE}{rqEbg!90}{E1}{Infer\\couplings}{H16}
  \qTask{175.92}{rqB}{rqBbg!90}{B1}{Choose\\a probe}{H22}
  \draw[draw=qlAccent,line width=1.14pt,->,>=stealth,rounded corners=1.6mm,
    preaction={draw=white,line width=5.15pt,-}]
    (56.62,40.52) .. controls (60.95,45.58) and (59.98,56.62) .. (65.71,56.62);
  \draw[white,line width=2.25pt] (139.6,46.85)--(139.6,56.83);
  \draw[draw=qlAccent,line width=1.02pt,->,>=stealth] (139.6,47.03)--(139.6,56.94);
  \begin{scope}[shift={(-5.73,-2.05)},scale=1.09]
  \node[fill=qlAccent,text=white,rounded corners=1.3pt,inner xsep=1.3mm,inner ysep=.65mm,font=\qfont{9.4}\bfseries,anchor=west] at (66.1,53.83) {I1};
  \node[font=\qfont{9.6}\bfseries\itshape,anchor=west] (qLeadX) at (73.1,53.83) {Agent in action};
  \draw[qlFrame,thinwire] (97.12,52.09)--(97.12,55.51);
  \node[font=\qfont{8.75}\bfseries,anchor=west] at (98.93,53.83) {Simulated AOM control};
  \node[font=\qfont{8.1},anchor=east,text=qlQuiet] at (173.3,53.83) {101.1 MHz\enspace$\cdot$\enspace 320\,$\mu$s per slot};
  \begin{scope}[draw=qlInk,text=qlInk]
    \tikzset{iLine/.style={line width=.62pt},iFine/.style={line width=.43pt},iArrow/.style={->,>=stealth,line width=.74pt,draw=qlQuiet}}
    \begin{scope}[shift={(66.75,66.4)},xscale=.634,yscale=.935]
      \foreach \k/\m in {1/5.818051,2/7.730145,3/9.613381,16/4.466443,20/6.104007,31/4.598155,34/7.034418,
      37/9.643822,40/4.375956,44/5.893082,50/5.027518,51/2.089669,55/6.753472,56/6.238534,
      58/7.276538,60/9.101567,66/8.073407,68/8.259953,72/6.279529,76/3.875715,77/9.160351,
      79/2.388908,83/6.175125,84/8.659296,96/4.70055,98/7.1434,99/3.30582,100/2.505002,
      102/5.660694,103/7.242312,107/4.395331,113/4.652668,114/3.849408,115/4.828231,117/4.358718,
      119/5.297186,120/6.795277,121/7.237752,122/5.618569,123/3.336605,128/5.781691,132/8.413494,
      133/9.515654,134/6.241167,137/11.511296,138/10.18353,140/5.378439,144/7.381525,145/6.920362,
      146/3.855344,147/5.752758,151/4.645001,154/6.091022,155/4.622835,156/2.956279,157/5.021269}{
        \draw[qlB!80,line width=.28pt] ({.143*\k},0)--({.143*\k},{-.735*\m});
        \fill[qlV] ({.143*\k},{-.735*\m}) circle (.208mm);}
      \draw[iFine] (-.55,-8.8)--(-.55,0)--(23.0,0);
      \begin{scope}[shift={(29.0,-4.25)},xscale=1.24,yscale=.841]
        \draw[iFine,black!42] (0,0) circle (4.15mm) (-4.5,0)--(4.5,0) (0,-4.5)--(0,4.5);
        \foreach \re/\im in {3.394965/7.820603,9.651289/-6.450683,0.178518/1.726823}{
          \draw[iLine] (0,0)--({.35*\re},{-.35*\im});
          \fill[qlAccent] ({.35*\re},{-.35*\im}) circle (.36mm);}
      \end{scope}
    \end{scope}
    \begin{scope}[shift={(105.78,62.3)},scale=.78]
      \draw[qlB!80,iFine] (-10,0) circle (3.7mm);
      \foreach \a in {0,45,...,315}
        \draw[iFine,fill=white] ({-10+3.7*cos(\a)},{3.7*sin(\a)}) circle (.43mm);
      \draw[iLine] (-10,0)--(-7.384,-2.616);
      \fill[qlAccent] (-10,0) circle (.48mm) (-7.384,-2.616) circle (.74mm);
    \end{scope}
    \begin{scope}[shift={(104.86,62.3)},xscale=.69,yscale=.94]
      \draw[black!40,iFine] (-2.8,4.3)--(15.6,4.3);
      \draw[qlB,line width=.81pt] (-2.8,3.3)--(-.6,3.3)--(-.6,-2.2)--(2.1,-2.2)--(2.1,2.2)--(5.1,2.2)--(5.1,-1.1)--(8.1,-1.1)--(8.1,-4.4)--(11.1,-4.4)--(11.1,1.1)--(13.4,1.1)--(13.4,3.3)--(15.6,3.3);
    \end{scope}
    \begin{scope}[shift={(134.05,62.3)},xscale=.694,yscale=.89]
      \draw[iFine,fill=qlCool,rounded corners=.5pt] (-15.8,-4.4) rectangle (-7.0,-.35);
      \draw[iLine,qlB] plot[domain=0:720,samples=45] ({-15.0+\x/100},{-2.34-1.18*sin(\x)});
      \draw[iLine] (-7,-2.35)--(0,-2.35)--(0,-1.0);
      \fill[black!80] (-3.2,-1.35) rectangle (3.2,-.45);
      \draw[iLine,fill=qlWarm] (-4,-.45) rectangle (4,4.35);
      \foreach \x in {-3,-1.5,0,1.5,3}
        \draw[black!43,iFine] ({\x-.55},3.9)--({\x+.55},-.03);
      \draw[iLine] (-15.8,2)--(-12.2,2);
      \draw[iFine] (-12.2,.75) rectangle (-10.7,3.25);
      \draw[iArrow,draw=qlAccent] (-10.7,2)--(-4.35,2);
      \draw[black!48,iFine,densely dashed] (-4,2)--(14.6,2);
      \draw[iLine] (-4,2)--(0,2);
      \draw[iArrow,draw=qlAccent] (0,2)--(13.8,-3.7);
      \draw[line width=1.12pt] (13.55,-4.95)--(14.65,-2.35);
    \end{scope}
    \begin{scope}[shift={(162.1,62.3)},xscale=.714,yscale=.87]
      \draw[iFine] (-14.6,-4.4)--(-14.6,4.3)--(5.3,4.3);
      \draw[black!60,iFine,dash pattern=on 1.65pt off 1.25pt] (-14.6,-3.1)--(5.3,-3.1) (-14.6,2.8)--(5.3,2.8);
      \draw[qlB,line width=1.05pt] (-13.7,1.95) .. controls (-10.5,1.6) and (-9.7,-2.0) .. (-6.55,-2.0)
        .. controls (-3.85,-2.0) and (-2.9,.4) .. (-.8,.4) .. controls (1.2,.4) and (2.1,-.9) .. (4.5,-1.65);
      \fill[qlB] (-6.55,-2.0) circle (.47mm) (-.8,.4) circle (.47mm);
    \end{scope}
    \begin{scope}[shift={(161.62,62.20)},scale=.76]
      \draw[qlGreen,fill=qlGreen!9,line width=1.05pt] (10.4,-.9) circle (3.18mm);
      \draw[line width=1.05pt] (12.7,1.4)--(15.2,3.9);
      \draw[qlGreen,line width=.95pt] (8.7,-.9)--(9.9,.25)--(12.1,-2.05);
    \end{scope}

    \foreach \a/\b in {89.75/94.0,116.85/121.22,145.95/150.1}
      \draw[iArrow,line width=.93pt] (\a,62.3)--(\b,62.3);
    \def\qStep#1#2#3{%
      \node[font=\qfont{9.02}\bfseries,align=center] at (#1,68.90) {#2};
      \node[font=\qfont{8.35},text=qlQuiet,align=center] at (#1,73.67) {#3};}
    \qStep{77.5}{Read spectrum}{56 magnitudes\\and 3 phasors}
    \qStep{105.3}{Set RF phases}{8 phase codes\\over 80 slots}
    \qStep{133.6}{Model the AOM}{Predict the\\optical spectrum}
    \qStep{162.05}{Test robustness}{Vary receiver\\drift}
    \draw[iArrow,rounded corners=.96mm] (162.05,77.44)--(162.05,80.77)--(105.30,80.77)--(105.30,77.44);
    \node[fill=white,inner xsep=1.5mm,font=\qfont{8.4}\itshape] at (133.65,80.77) {Refine phases if needed};
  \end{scope}
  \end{scope}
  \end{scope}
\end{tikzpicture}%
}%
\endgroup%

%% file: sections/02_related_work.tex
\input{tables/tab_positioning}

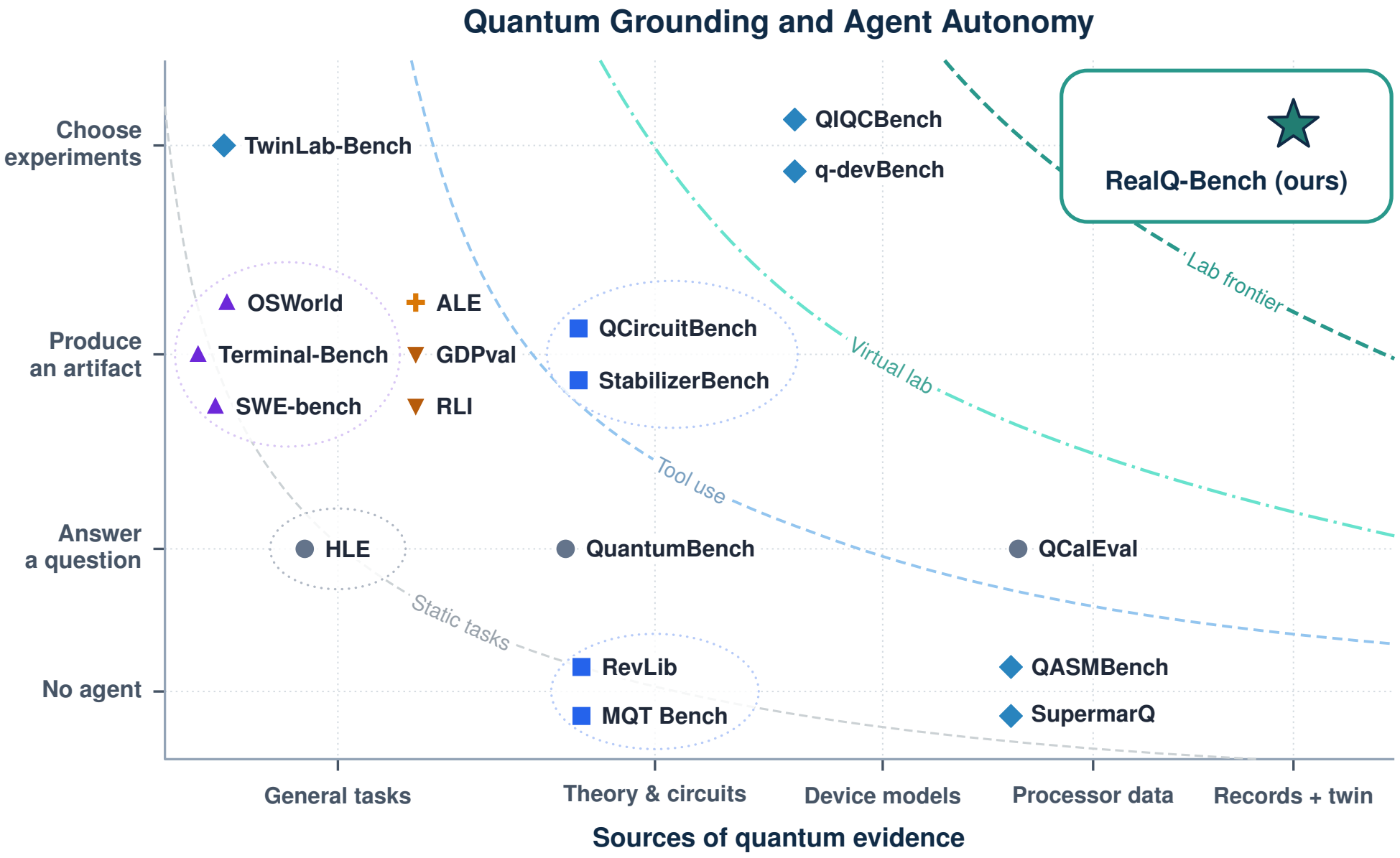
\begin{figure}[h]
\centering
\resizebox{0.8\linewidth}{!}{\input{figures/fig_benchmark_map.tex}}%
\caption{\textbf{Sources of evidence and scope of agent decisions.} Columns distinguish the evidence available to an agent. Rows indicate the most autonomous action in the selected tasks. The bottom row contains resources used to evaluate circuits or processors. In \mqbench{}, agents analyze archived processor records and can choose new experiments on a digital twin. Note (1) positions are illustrative and indicate the types of evidence and decisions covered by each benchmark and (2) a benchmark may support different capabilities across distinct tasks.}
\label{fig:benchmark-map}
\end{figure}

\section{Related Work}
\label{sec:related}
Two agents may both calibrate a qubit but face different scientific questions. Given a completed scan, the agent must infer a correction from the available measurements. Given access to a device, it must also decide whether another measurement would change that correction enough to justify its cost. We compare benchmarks along two dimensions, \emph{what evidence the agent receives} and \emph{which decisions it controls} (Figure~\ref{fig:benchmark-map}). Table~\ref{tab:positioning} summarizes how each benchmark evaluates the resulting work.

\FloatBarrier\Needspace{10\baselineskip}
\subsection{Benchmarks for Quantum Computing}
\label{sec:related-quantum}

\rqLead{Circuits and processors}
A circuit can serve as a workload for comparing devices or as a design problem for an agent. RevLib pairs reversible functions with implementations~\citep{wille2008revlib}, and MQT Bench follows algorithms through successive compilation stages~\citep{quetschlich2023mqtbench}. QASMBench and SupermarQ use processor outputs to study execution fidelity and application performance~\citep{li2023qasmbench,tomesh2022supermarq}. These resources make it possible to compare implementations of the same computation across devices.

\rqLead{Quantum reasoning and program synthesis}
QuantumBench tests conceptual knowledge~\citep{minami2025quantumbench}. Qiskit HumanEval and QCircuitBench extend evaluation to programs and circuits generated by language models~\citep{vishwakarma2024qiskit,yang2025qcircuitbench}. StabilizerBench examines state preparation, circuit optimization, and fault-tolerant synthesis across 192 stabilizer codes~\citep{paz2026stabilizerbench}. An audit of quantum coding benchmarks found that assumptions about unspecified outputs could change a program's score~\citep{seefried2026qbe}. This distinction matters in compilation, where different qubit layouts can implement the same logical operation. In \mqbench{}, the agent can exploit this freedom to reduce circuit depth or the number of two-qubit gates under device constraints.

\rqLead{Measurement interpretation and adaptive control}
QCalEval asks models to interpret plots, assess fits, and extract calibration parameters from 57 hardware and 186 simulated examples~\citep{cao2026qcaleval}. In q-devBench, agents adjust virtual instruments that interpolate recorded measurements in most of its 37 tasks~\citep{cai2026qdevbench}. QIQCBench covers 49 tasks across calibration, control, error correction, compilation, sensing, and many-body inference. Its reported experiments use simulations and device-independent tasks, while Quantum-Harbor also supports replay and live hardware~\citep{guo2026qiqcbench}.

These benchmarks primarily evaluate circuits, compilers, and processors. RealQ-Bench extends evaluation to a diverse range of scientific and engineering decisions that agents make when working with these resources.

\subsection{Benchmarks for General AI Agents}
\label{sec:related-general-agents}

\rqLead{From answers to actions}
Humanity's Last Exam tests answers to expert-written questions~\citep{phan2026hle}. Interactive benchmarks can also examine what an agent changes. SWE-bench tests a proposed patch, Terminal-Bench checks the resulting system state, and OSWorld and OSWorld~2.0 evaluate tasks on a desktop~\citep{jimenez2024swebench,merrill2026terminalbench,xie2024osworld,yuan2026osworldtwo}. Gaia2 introduces events that occur independently of the agent~\citep{froger2026gaia}. In a quantum laboratory, even repeated execution of the same circuit can produce different observations. An agent must decide whether a discrepancy warrants a new experiment or is consistent with sampling variation.

\rqLead{Professional and scientific workflows}
GDPval and the Remote Labor Index use expert review to assess professional deliverables~\citep{patwardhan2025gdpval,mazeika2025rli}. Agents' Last Exam combines executable checks with rubrics~\citep{sun2026ale}, while Workspace-Bench tests whether agents can reconstruct dependencies across files~\citep{tang2026workspacebench}. In scientific work, these dependencies often determine whether an experimental comparison is valid. For example, a measurement record becomes interpretable only when the agent can associate it with the preparation circuit, measurement basis, and experimental session.

FrontierPhysics combines executable checks with physicists' judgments~\citep{you2026frontierphysics}. TwinLab-Bench compares reports from simulated experiments with withheld laboratory results~\citep{wan2026twinlab}, and AI4Sci-Bench reruns analyses on a research group's data or simulator~\citep{luo2026ai4sci}. We study a related question within a single processor session. Given measurements from some circuits, can an agent predict how the same device will respond to a different sequence of operations? The XXZ quench task makes this question testable by providing all circuit descriptions while withholding outcomes for selected circuits.
\FloatBarrier

%% file: tables/tab_positioning.tex
\begin{table}[!t]
\centering
\caption{\textbf{Experimental evidence and agent interaction in selected benchmarks.} \emph{Shots} refers to processor bitstrings or counts, \emph{Control} to probes chosen by the agent, and \emph{Scans} to archived calibration plots or traces.}
\label{tab:positioning}
\rqTab
\setlength{\tabcolsep}{3pt}
\renewcommand{\arraystretch}{1.12}
\begin{tabularx}{\linewidth}{@{}>{\raggedright\arraybackslash}p{.235\linewidth}>{\raggedright\arraybackslash}p{.21\linewidth}ccc>{\raggedright\arraybackslash}X@{}}
\toprule
\textbf{Benchmark} & \textbf{Task or environment} & \textbf{Shots} & \textbf{Control} & \textbf{Scans} & \textbf{Basis for evaluation}\\
\midrule
\rqGroup{6}{Circuits, processors, and programs}
RevLib~\citep{wille2008revlib}, MQT Bench~\citep{quetschlich2023mqtbench} & Synthesis and mapping & -- & -- & -- & Logical and mapped circuit costs \\
QASMBench~\citep{li2023qasmbench}, SupermarQ~\citep{tomesh2022supermarq} & Processor workloads & Exec. & -- & -- & Execution fidelity and application metrics \\
QCircuitBench~\citep{yang2025qcircuitbench}, StabilizerBench~\citep{paz2026stabilizerbench} & Algorithm and code synthesis & -- & -- & -- & Functional correctness and fault tolerance \\
\rqGroup{6}{Measurements and experimental control}
QCalEval~\citep{cao2026qcaleval} & Calibration plots & -- & -- & \cmark & Expert reference answers \\
q-devBench~\citep{cai2026qdevbench} & Virtual instruments & -- & \cmark & -- & Measurement and analysis rubrics \\
QIQCBench~\citep{guo2026qiqcbench} & Simulated devices and abstract tasks & -- & \cmark & -- & Experiment logs and hidden parameters \\
\rqGroup{6}{General agents and professional work}
SWE-bench~\citep{jimenez2024swebench}, Terminal-Bench~\citep{merrill2026terminalbench} & Repository or shell & -- & -- & -- & Tests and final system state \\
GDPval~\citep{patwardhan2025gdpval}, RLI~\citep{mazeika2025rli} & Professional projects & \multicolumn{3}{c}{Task-dependent} & Expert review of deliverables \\
Agents' Last Exam~\citep{sun2026ale} & Professional software & \multicolumn{3}{c}{Task-dependent} & Executable checks and rubrics \\
\midrule
\rowcolor{wbPale}[0pt][0pt]\mqbench{} & Circuits, records, device models & \cmark & \cmark & \cmark & Circuit behavior, physical estimates, and resource use \\
\bottomrule
\end{tabularx}
\rqNote{\cmark\ indicates access in an evaluated agent task. A dash indicates no such access. \emph{Exec.} denotes measurements used to evaluate a processor. In \mqbench{}, adaptive control takes place on the digital twin.}
\end{table}

%% file: figures/fig_benchmark_map.tex
\begingroup%
\definecolor{rqMapInk}{HTML}{202939}%
\definecolor{rqMapNavy}{HTML}{102B46}%
\definecolor{rqMapTick}{HTML}{465465}%
\definecolor{rqMapAxis}{HTML}{93A3B6}%
\definecolor{rqMapGrid}{HTML}{D4DBE1}%
\definecolor{rqMapGrey}{HTML}{CBD1D4}%
\definecolor{rqMapSky}{HTML}{93C5EF}%
\definecolor{rqMapMint}{HTML}{67E2CD}%
\definecolor{rqMapTeal}{HTML}{29988B}%
\definecolor{rqMapSlate}{HTML}{64748B}%
\definecolor{rqMapPurple}{HTML}{6D28D9}%
\definecolor{rqMapOrange}{HTML}{B65B0B}%
\definecolor{rqMapGold}{HTML}{D97706}%
\definecolor{rqMapBlue}{HTML}{2563EB}%
\definecolor{rqMapOcean}{HTML}{2984BE}%
\def\rqMapType#1{\fontencoding{T1}\fontfamily{phv}\fontseries{b}\fontsize{#1}{\dimexpr#1pt+1.3pt\relax}\selectfont}%
\begin{tikzpicture}[
  x=.5pt,y=-.5pt,inner sep=0pt,outer sep=0pt,line join=round,
  every node/.style={font=\rqMapType{7.9},text=rqMapInk},
  mapgrid/.style={draw=rqMapGrid,line width=.49pt,dash pattern=on .6pt off 1.28pt},
  maptick/.style={draw=rqMapTick,line width=.84pt},
  mapy/.style={anchor=east,align=right,text=rqMapTick,font=\rqMapType{8.1}},
  mapx/.style={align=center,text=rqMapTick,font=\rqMapType{7.8}},
  mapguide/.style={sloped,fill=white,inner xsep=1.65pt,inner ysep=0.6pt,
     font=\fontencoding{T1}\fontfamily{phv}\fontseries{m}\fontsize{7.25}{8.0}\selectfont},
  mapgroup/.style={fill=white,fill opacity=.83,line width=.84pt,line cap=round,dash pattern=on .1pt off 2.3pt}]
\path[use as bounding box] (0,0) rectangle (1000,600);
\node[text=rqMapNavy,font=\rqMapType{10.9}] at (558,19) {Quantum Grounding and Agent Autonomy};

\foreach \x in {252,472,630,776,915}{
  \draw[mapgrid] (\x,44)--(\x,529);
  \draw[maptick] (\x,529)--(\x,537);}
\foreach \y in {103,248,383,482}{
  \draw[mapgrid] (132,\y)--(985,\y);
  \draw[maptick] (124,\y)--(132,\y);}
\draw[draw=rqMapAxis,line width=.82pt] (132,44)--(132,529)--(985,529);
\node[mapy] at (116,103) {Choose\\experiments};
\node[mapy] at (116,248) {Produce\\an artifact};
\node[mapy] at (116,383) {Answer\\a question};
\node[mapy] at (116,482) {No agent};
\node[mapx] at (252,554) {General tasks};
\node[mapx] at (472,554) {Theory \& circuits};
\node[mapx] at (630,554) {Device models};
\node[mapx] at (776,554) {Processor data};
\node[mapx] at (915,554) {Records + twin};
\node[text=rqMapNavy,font=\rqMapType{9.1}] at (558,585) {Sources of quantum evidence};

\draw[draw=rqMapGrey,line width=.76pt,dash pattern=on 3pt off 1.6pt]
  (132,76) .. controls (149,245) and (182,352) .. (318,424)
  .. controls (436,487) and (638,516) .. (891,529);
\path (318,424) .. controls (436,487) and (638,516) .. (891,529)
  node[mapguide,pos=.054,text=rqMapGrey!62!rqMapTick] {Static tasks};
\draw[draw=rqMapSky,line width=.96pt,dash pattern=on 3.5pt off 2pt]
  (303,44) .. controls (344,224) and (400,307) .. (580,371)
  .. controls (703,418) and (848,437) .. (985,449);
\path (303,44) .. controls (344,224) and (400,307) .. (580,371)
  node[mapguide,pos=.827,text=rqMapSky!66!rqMapTick] {Tool use};
\draw[draw=rqMapMint,line width=1.09pt,dash pattern=on 7pt off 2pt on 1.1pt off 2pt]
  (434,44) .. controls (502,164) and (575,230) .. (682,279)
  .. controls (766,319) and (877,350) .. (985,374);
\path (434,44) .. controls (502,164) and (575,230) .. (682,279)
  node[mapguide,pos=.85,text=rqMapMint!56!rqMapTeal!85!black] {Virtual lab};
\draw[draw=rqMapTeal,line width=1.31pt,dash pattern=on 4.65pt off 2.05pt]
  (673,44) .. controls (744,128) and (850,192) .. (985,251)
  node[mapguide,pos=.71,text=rqMapTeal] {Lab frontier};

\draw[mapgroup,draw=rqMapPurple!26!white] (217,248) ellipse [x radius=39pt,y radius=32pt];
\draw[mapgroup,draw=rqMapBlue!34!white] (484,248) ellipse [x radius=43.5pt,y radius=25.5pt];
\draw[mapgroup,draw=rqMapSlate!51!white] (252,383) ellipse [x radius=23.5pt,y radius=14.0pt];
\draw[mapgroup,draw=rqMapBlue!34!white] (472,482) ellipse [x radius=36pt,y radius=20pt];

\def\rqMapMark#1#2#3#4{%
  \begin{scope}[shift={(#1,#2)}]
  #3
  \node[anchor=west,fill=white,inner xsep=1.1pt,inner ysep=1pt] at (12,0) {#4};
  \end{scope}}
\def\rqMapDot{\filldraw[fill=rqMapSlate,draw=white,line width=.6pt] (0,0) circle[radius=3.5pt];}
\def\rqMapTri{\filldraw[fill=rqMapPurple,draw=white,line width=.6pt] (0,-7.8)--(6.9,5.8)--(-6.9,5.8)--cycle;}
\def\rqMapInv{\filldraw[fill=rqMapOrange,draw=white,line width=.6pt] (0,7.8)--(6.9,-5.8)--(-6.9,-5.8)--cycle;}
\def\rqMapPlus{\draw[draw=rqMapGold,line width=1.8pt] (-6.4,0)--(6.4,0) (0,-6.4)--(0,6.4);}
\def\rqMapBox{\filldraw[fill=rqMapBlue,draw=white,line width=.6pt] (-6.85,-6.85) rectangle (6.85,6.85);}
\def\rqMapDia{\filldraw[fill=rqMapOcean,draw=white,line width=.6pt] (0,-9.3)--(9.3,0)--(0,9.3)--(-9.3,0)--cycle;}
\rqMapMark{173}{103}{\rqMapDia}{TwinLab-Bench}
\rqMapMark{569}{85}{\rqMapDia}{QIQCBench}
\rqMapMark{569}{121}{\rqMapDia}{q-devBench}
\rqMapMark{175}{212}{\rqMapTri}{OSWorld}
\rqMapMark{155}{248}{\rqMapTri}{Terminal-Bench}
\rqMapMark{167}{284}{\rqMapTri}{SWE-bench}
\rqMapMark{306}{212}{\rqMapPlus}{ALE}
\rqMapMark{306}{248}{\rqMapInv}{GDPval}
\rqMapMark{306}{284}{\rqMapInv}{RLI}
\rqMapMark{419}{230}{\rqMapBox}{QCircuitBench}
\rqMapMark{419}{266}{\rqMapBox}{StabilizerBench}
\rqMapMark{229}{383}{\rqMapDot}{HLE}
\rqMapMark{410}{383}{\rqMapDot}{QuantumBench}
\rqMapMark{724}{383}{\rqMapDot}{QCalEval}
\rqMapMark{421}{465}{\rqMapBox}{RevLib}
\rqMapMark{421}{499}{\rqMapBox}{MQT Bench}
\rqMapMark{719}{465}{\rqMapDia}{QASMBench}
\rqMapMark{719}{499}{\rqMapDia}{SupermarQ}

\draw[draw=rqMapTeal,line width=1.31pt,rounded corners=9pt,fill=white]
  (754,51) rectangle (983,156);
\begin{scope}[shift={(915,89)}]
\filldraw[draw=rqMapNavy,fill=rqMapTeal!82!black,line width=.96pt]
 (0,-18)--(4.3,-5.8)--(17.2,-5.6)--(6.8,2.3)--(10.6,14.6)
 --(0,7.2)--(-10.6,14.6)--(-6.8,2.3)--(-17.2,-5.6)--(-4.3,-5.8)--cycle;
\end{scope}
\node[text=rqMapNavy,font=\rqMapType{9.0}] at (868.5,129) {RealQ-Bench (ours)};
\end{tikzpicture}%
\endgroup%

%% file: sections/03_design_principles.tex
\section{Collection and Curation of \mqbench{}}
\label{sec:principles}
A laboratory record captures the measurements a scientist chose to make. It rarely records all the alternatives the scientist considered. Thus, a central challenge in constructing scientific benchmarks is reconstructing the decision-making process from incomplete experimental records. These records typically document the experiments scientists performed, while leaving their alternative hypotheses, discarded strategies, and intermediate decisions largely unobserved.

\begin{figure}[!ht]
  \centering
  \resizebox{\linewidth}{!}{\input{figures/fig_curation_pipeline}}%
  \caption{\textbf{Collection and curation of \mqbench{}.} Left, we pair each experiment with the evidence available at decision time. In the XXZ quench example, the agent sees outcomes for 24 of 33 circuits. Right, we use agent trajectories and expert review to refine the tasks. In the controlled-Z (CZ) repetition example, repeating the pulse reveals errors that may be difficult to detect in a single application.}
  \label{fig:qlb-curation-pipeline}
  \vspace{-1em}
\end{figure}
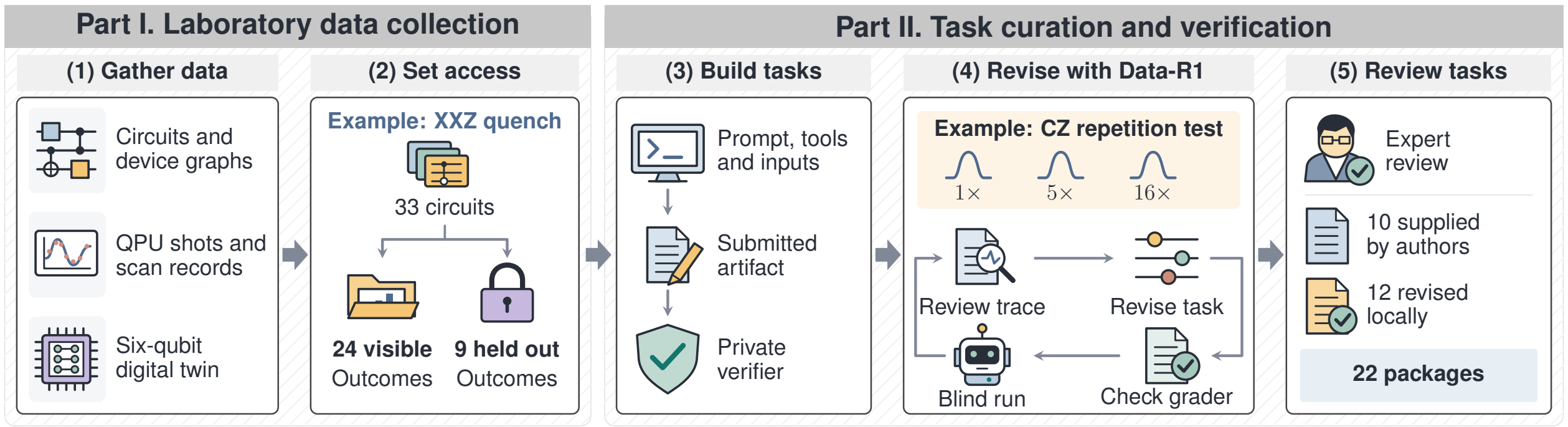

To turn such records into agent tasks, we first identify the decision that remains open at a particular stage of the experiment. We then reconstruct the evidence available at that stage and determine how to assess the resulting prediction, circuit, or control setting. Figure~\ref{fig:qlb-curation-pipeline} illustrates this process for measurement inference and gate calibration.

\subsection{Design Principles}
\label{sec:five-principles}

\rqLead{Preserve the information available at decision time}
We first specify which observations an agent can connect across a task. For a completed experiment, we retain the relationship between a circuit, its measurement basis, and its outcomes. For an ongoing calibration, we also preserve the cost of gathering evidence. An agent that spends most of its shots refining one candidate pulse has fewer opportunities to test alternatives.

\rqLead{Verify scientific outcomes while allowing alternative solutions.}
Many laboratory problems admit several valid answers. Two compilers can route the same computation through different qubits. Two instrument programs can use different phase sequences to concentrate power in the same frequency bands. We therefore evaluate what the submitted artifact does under the stated physical constraints. All 20 workflows use executable checks independent of a language model's judgment. For circuits tested on sampled inputs, agreement provides empirical evidence of equivalence.

\rqLead{Separate variation in the observations from variation in the objective}
For the scan calibration task (K1), we keep the qubit records and the requested corrections fixed while varying which scan points are visible. Two sparse grids contain the same number of points at different locations. Comparing them tests sensitivity to point placement, whereas comparing either grid with the full scan also changes the number of observations. All three conditions belong to one workflow.

\subsection{Dataset Construction}
\label{sec:dataset-construction}

\rqLead{Collecting laboratory evidence}
We collect three kinds of inputs. (1)~\textbf{Design specifications} pair a target operation with constraints such as a coupling graph, a native gate set, or the timing of an instrument program~\citep{bourdeauducq2016artiq}. (2)~\textbf{Experimental records} associate measurements with the circuits and sessions that produced them. The inference tasks draw on 286,700 processor shots and 74,000 simulated shots. (3)~\textbf{Interactive experiments} let agents choose pulses and observe the response of a six-qubit transmon model under time and shot budgets. The digital twin allows different agents to pursue different measurement sequences from a common starting point.

\rqLead{Constructing complementary inference tasks}
There are two ways to pose a prediction problem using a set of circuits and measurements. In the cluster--Ising task (E1), we give the agent observations for all 27 states but disclose the preparation parameters and phase labels for only 12. The agent must infer both the phases and the couplings of the remaining 15 states from aggregate counts. In the XXZ quench task (E3), we reverse what is missing. The agent sees all 33 circuit descriptions and outcomes for 24 of them. It must predict 207 site polarizations and nearest-neighbor correlations for the other nine circuits in the same session. The first task asks which physical state could explain an observation. The second asks what a specified preparation will produce.

\subsection{Task Curation}
\label{sec:task-curation}

\rqLead{Tracing information leakage}
We inspect trial trajectories to determine whether an agent can recover an answer without making the intended scientific decision. In a pilot calibration task, a status field disclosed the target. Removing that field still left 280 of 320 decisions recoverable from later histories. We divided the task into eight stages so that the agent commits to 40 decisions before seeing the next set of observations. This example illustrates why checking each record in isolation can miss dependencies across time.

\rqLead{Trajectory-driven task and verifier refinement.} We employ Data-R1, our self-evolving data engine, to analyze execution trajectories of frontier AI agents and identify capability gaps, unintended shortcuts, and weaknesses in existing evaluation criteria. Based on these findings, we jointly refine task specifications, reference solutions, and executable verifiers. Each revision is validated through reference solutions, negative controls, and independent trial runs, followed by expert review to ensure that the original scientific objective is preserved.

\rqLead{Selecting the evaluation set}
We considered 20 initial tasks and 60 variants, conducting blind trials on 59 variants and reviewing the remaining design separately. A more difficult variant could also introduce an unintended change. For instance, a revision of the two-signal processing task changed the interference pattern without accounting for the resulting change in precision, so experts retained the preceding version. The final set contains 10 author-supplied and 12 revised task packages. Three packages represent the sampling conditions of K1, leaving 20 distinct workflows. Appendix~\ref{app:pilot} distinguishes the pilot collection from this evaluation set.

%% file: figures/fig_curation_pipeline.tex
\begingroup%
\definecolor{cpInk}{HTML}{282E38}%
\definecolor{cpBlue}{HTML}{4F6A8F}%
\definecolor{cpMint}{HTML}{A5CABD}%
\definecolor{cpSea}{HTML}{13756C}%
\definecolor{cpIce}{HTML}{B8CDDE}%
\definecolor{cpGold}{HTML}{F5C775}%
\definecolor{cpCoral}{HTML}{CF8D79}%
\definecolor{cpGray}{HTML}{F0F0F0}%
\definecolor{cpLilac}{HTML}{C6B8DF}%
\definecolor{cpArrow}{HTML}{808796}%
\begin{tikzpicture}[x=1pt,y=-1pt,line join=round,line cap=round,
  every node/.style={font=\fontfamily{phv}\fontsize{13}{14}\selectfont,
    align=center,inner sep=0pt,outer sep=0pt,text=cpInk},
  head/.style={font=\fontfamily{phv}\bfseries\fontsize{16.7}{18}\selectfont},
  sub/.style={font=\fontfamily{phv}\bfseries\fontsize{13.4}{14}\selectfont},
  bold/.style={font=\fontfamily{phv}\bfseries\fontsize{13}{14}\selectfont},
  icon/.style={draw=cpInk,line width=1.32pt},
  thinicon/.style={draw=cpInk,line width=1.05pt},
  panel/.style={draw=black!72,fill=white,line width=.92pt,rounded corners=4pt},
  line/.style={draw=cpArrow,line width=1.6pt,->,>=stealth}]
\foreach \leftedge/\rightedge/\heading in {0/343/{Part I. Laboratory data collection},351/912/{Part II. Task curation and verification}}{
  \path[fill=white,draw=black!17,rounded corners=6pt] (\leftedge,1) rectangle (\rightedge,246);
  \begin{scope}
    \clip (\leftedge,24) rectangle (\rightedge,245);
    \foreach \stripe in {-220,-211,...,570}
      \draw[black!5,line width=.75pt] ({\leftedge+\stripe},245)--++(221,-221);
  \end{scope}
  \fill[black!22] (\leftedge,0) rectangle (\rightedge,25);
  \node[head] at ({(\leftedge+\rightedge)/2},12.5) {\heading};}
\newcommand{\cpStage}[3]{%
  \fill[cpGray] (#1,29) rectangle (#2,50);
  \node[sub] at ({(#1+#2)/2},39.5) {#3};
  \path[panel] (#1,54) rectangle (#2,239);}
\cpStage{7}{160}{(1) Gather data}
\cpStage{179}{336}{(2) Set access}
\cpStage{358}{507}{(3) Build tasks}
\cpStage{526}{731}{(4) Revise with Data-R1}
\cpStage{750}{905}{(5) Review tasks}
\foreach \cx in {169.5,347,516.5,740.5}
  \fill[cpArrow] (\cx-7,142)--(\cx,142)--(\cx,137)--(\cx+8,146)--(\cx,155)--(\cx,150)--(\cx-7,150)--cycle;
\newcommand{\cpCurve}[2]{%
  \begin{scope}[shift={(#1,#2)}]
    \draw[icon,fill=white,rounded corners=2pt] (-18,-14) rectangle (18,12);
    \draw[thinicon] (-13,-10)--(-13,8)--(14,8);
    \draw[cpBlue,line width=1.5pt] (-12,2)..controls (-8,2) and (-9,-9)..(-5,-9)
      ..controls (-1,-9) and (0,6)..(4,6)..controls (9,6) and (8,-5)..(14,-5);
    \foreach \u/\v in {-10/-2,-6/-7,-3/-6,0/1,4/4,8/2,12/-5}
      \fill[cpCoral] (\u,\v) circle (1.35pt);
  \end{scope}}
\newcommand{\cpRobot}[2]{%
  \begin{scope}[shift={(#1,#2)}]
    \draw[icon] (0,-9)--(0,-15);
    \draw[icon,fill=cpGold] (0,-16) circle (2.4pt);
    \draw[icon,fill=cpIce] (-16,-4) rectangle (16,6);
    \draw[icon,fill=cpIce,rounded corners=3pt] (-10,9) rectangle (10,17);
    \draw[icon,fill=white,rounded corners=5pt] (-13,-10) rectangle (13,11);
    \path[fill=cpInk,rounded corners=3pt] (-10,-6) rectangle (10,5);
    \foreach \u in {-5,5} \fill[cpMint] (\u,-1) circle (1.85pt);
    \draw[thinicon] (-3,7.5)--(3,7.5);
    \fill[cpSea] (4,14) circle (1.35pt);
  \end{scope}}
\newcommand{\cpSheet}[3]{%
  \begin{scope}[shift={(#1,#2)}]
    \draw[icon,fill=#3] (-12,-16)--(5,-16)--(12,-9)--(12,16)--(-12,16)--cycle;
    \draw[thinicon,fill=white] (5,-16)--(5,-9)--(12,-9)--cycle;
    \foreach \v in {-5,0,5,10} \draw[thinicon] (-7,\v)--(6,\v);
  \end{scope}}
\newcommand{\cpCheck}[2]{%
  \draw[icon,fill=cpMint] (#1,#2) circle (8pt);
  \draw[cpInk,line width=2pt] (#1-4,#2)--(#1-1,#2+3)--(#1+4,#2-3);}
\foreach \cy in {85,146,207}
  \fill[cpBlue!6,rounded corners=4pt] (14,\cy-25) rectangle (59,\cy+25);
\begin{scope}[shift={(36,85)}]
  \foreach \v in {-11,0,11} \draw[icon] (-17,\v)--(17,\v);
  \draw[icon,fill=cpIce] (-14,-16) rectangle (-4,-6);
  \draw[icon,fill=cpGold] (3,6) rectangle (13,16);
  \draw[icon] (-9,0)--(-9,11);
  \fill[cpInk] (-9,0) circle (2.35pt);
  \draw[icon,fill=white] (-9,11) circle (4pt);
  \draw[thinicon] (-9,7)--(-9,15) (-13,11)--(-5,11);
  \draw[icon] (8,-11)--(8,0);
  \foreach \v in {-11,0} \fill[cpInk] (8,\v) circle (2.5pt);
\end{scope}
\cpCurve{36}{146}
\begin{scope}[shift={(36,207)}]
  \foreach \u in {-10,-5,0,5,10}
    \draw[icon] (\u,-18)--(\u,18) (-18,\u)--(18,\u);
  \draw[icon,fill=cpLilac,rounded corners=2pt] (-14,-14) rectangle (14,14);
  \draw[thinicon,fill=white] (-10,-10) rectangle (10,10);
  \foreach \v in {-6,0,6}{
    \draw[thinicon] (-5,\v)--(5,\v);
    \foreach \u in {-5,5} \draw[thinicon,fill=cpMint] (\u,\v) circle (2pt);}
\end{scope}
\node[anchor=west,align=left] at (65,85) {Circuits and\\device graphs};
\node[anchor=west,align=left] at (65,146) {QPU shots and\\scan records};
\node[anchor=west,align=left] at (65,207) {Six-qubit\\digital twin};
\node[bold,text=cpBlue] at (257.5,69) {Example: XXZ quench};
\foreach \u/\v/\colorname in {246/87/cpIce,251/91/cpMint,256/95/cpGold}{
  \path[icon,fill=\colorname,rounded corners=1.5pt] (\u-10,\v-7) rectangle (\u+15,\v+11);}
\foreach \v in {93,98,103} \draw[thinicon] (250,\v)--(267,\v);
\draw[thinicon] (257,93)--(257,103);
\fill[cpInk] (257,93) circle (1.7pt);
\draw[thinicon,fill=white] (257,103) circle (2pt);
\node at (257.5,118) {33 circuits};
\draw[cpArrow,line width=1.35pt] (257.5,129)--(257.5,137);
\foreach \u in {221,294} \draw[line] (257.5,137)-|(\u,148);
\begin{scope}[shift={(221,171)}]
  \draw[icon,fill=cpGold!80] (-20,10)--(-20,-13)--(-6,-13)--(-2,-9)--(19,-9)--(19,11)--cycle;
  \draw[icon,fill=white] (-14,-5) rectangle (13,10);
  \foreach \u/\v in {-10/4,-4/7,2/11,8/6}
    \fill[cpBlue] (\u,9) rectangle (\u+4,9-\v);
  \draw[icon,fill=cpGold] (-20,12)--(-16,3)--(21,3)--(17,12)--cycle;
\end{scope}
\begin{scope}[shift={(294,170)}]
  \draw[cpInk,line width=3pt] (-9,-2)--(-9,-9)..controls (-9,-21) and (9,-21)..(9,-9)--(9,-2);
  \draw[icon,fill=cpLilac,rounded corners=2pt] (-15,-4) rectangle (15,15);
  \fill[cpInk] (0,3) circle (2.5pt);
  \draw[cpInk,line width=2pt] (0,4)--(0,9);
\end{scope}
\node[bold] at (221,201) {24 visible};
\node[bold] at (294,201) {9 held out};
\node at (221,218) {Outcomes};
\node at (294,218) {Outcomes};
\begin{scope}[shift={(388,86)}]
  \draw[icon,fill=cpIce!60,rounded corners=2pt] (-21,-16) rectangle (21,12);
  \draw[icon,fill=white] (-17,-12) rectangle (17,8);
  \draw[cpBlue,line width=2pt] (-11,-7)--(-6,-2)--(-11,3) (-2,3)--(8,3);
  \draw[icon,fill=cpIce] (-5,12)--(-7,17)--(7,17)--(5,12)--cycle;
  \draw[icon] (-11,17)--(11,17);
\end{scope}
\node[anchor=west,align=left] at (417,86) {Prompt, tools\\and inputs};
\draw[line] (388,108)--(388,123);
\cpSheet{388}{146}{cpIce!55}
\begin{scope}[shift={(398,150)},rotate=-3]
  \draw[icon,fill=cpGold] (-7,8)--(5,-11)--(10,-8)--(-2,11)--(-9,14)--cycle;
  \draw[thinicon] (-7,8)--(-2,11);
\end{scope}
\node[anchor=west,align=left] at (417,146) {Submitted\\artifact};
\draw[line] (388,167)--(388,182);
\begin{scope}[shift={(388,207)}]
  \draw[icon,fill=cpMint!70] (-18,-14)--(0,-20)--(18,-14)--(17,0)
      ..controls (16,10) and (6,16)..(0,20)..controls (-6,16) and (-16,10)..(-17,0)--cycle;
  \draw[cpSea,line width=3pt] (-9,-1)--(-3,5)--(9,-8);
\end{scope}
\node[anchor=west,align=left] at (417,207) {Private\\verifier};
\fill[cpGold!19,rounded corners=3pt] (534,62) rectangle (723,119);
\node[bold] at (628.5,73) {Example: CZ repetition test};
\begin{scope}[shift={(551,100)}]
  \foreach \u in {0,54,108}{
    \draw[cpBlue,line width=1.6pt] (\u,1)--(\u+4,1)
      .. controls (\u+8,1) and (\u+7,-14).. (\u+13,-14)
      .. controls (\u+19,-14) and (\u+18,1)..(\u+22,1)--(\u+26,1);}
  \node at (13,10) {$1\times$};
  \node at (67,10) {$5\times$};
  \node at (121,10) {$16\times$};
\end{scope}
\cpSheet{569}{147}{cpIce!45}
\draw[icon,fill=white] (577,148) circle (8pt);
\draw[cpInk,line width=3pt] (583,154)--(590,161);
\draw[cpBlue,line width=1.4pt] (572,148)--(575,148)--(577,144)--(579,151)--(582,148);
\node at (572,176) {Review trace};
\draw[line] (603,148)--(649,148);
\begin{scope}[shift={(680,148)}]
  \foreach \v/\u/\col in {-11/-7/cpGold,0/9/cpMint,11/1/cpCoral}{
    \draw[icon] (-18,\v)--(18,\v);
    \draw[icon,fill=\col] (\u,\v) circle (4pt);}
\end{scope}
\node at (680,176) {Revise task};
\draw[line] (706,148)--(724,148)--(724,205)--(706,205);
\cpSheet{680}{205}{cpMint!30}
\cpCheck{691}{211}
\node at (680,230) {Check grader};
\draw[line] (652,205)--(602,205);
\cpRobot{572}{205}
\node at (572,230) {Blind run};
\draw[line] (550,205)--(533,205)--(533,148)--(549,148);
\begin{scope}[shift={(779,85)}]
  \draw[icon,fill=cpBlue!70] (-18,18)--(-17,9) ..controls (-15,-2) and (15,-2)..(17,9)--(18,18)--cycle;
  \draw[icon,fill=white] (-7,3)--(0,17)--(7,3);
  \draw[icon,fill=cpGold!55] (-10,-11)..controls (-10,-23) and (10,-23)..(10,-10)
     --(10,-5)..controls (10,7) and (-10,7)..(-10,-5)--cycle;
  \path[fill=cpInk] (-10,-6)--(-11,-13)..controls (-9,-26) and (12,-22)..(11,-11)
    --(10,-6)--(6,-14)--(0,-11)--(-7,-12)--cycle;
  \draw[thinicon] (-8,-8) rectangle (-2,-4) (2,-8) rectangle (8,-4) (-2,-6)--(2,-6);
  \cpCheck{14}{12}
\end{scope}
\node[anchor=west,align=left] at (808,85) {Expert\\review};
\draw[cpInk!20] (761,111)--(894,111);
\cpSheet{774}{135}{cpIce!70}
\node[anchor=west,align=left] at (797,135) {10 supplied\\by authors};
\cpSheet{774}{176}{cpGold!70}
\cpCheck{783}{184}
\node[anchor=west,align=left] at (797,176) {12 revised\\locally};
\fill[cpIce!34,rounded corners=2pt] (758,201) rectangle (897,232);
\node[bold,text=cpInk] at (827.5,216.5) {22 packages};
\pgfresetboundingbox
\path[use as bounding box] (-1,-1) rectangle (913,247);
\end{tikzpicture}%
\endgroup%

%% file: sections/04_dataset.tex
\clearpage
\FloatBarrier
\section{Benchmark Analysis}
\label{sec:dataset}

\subsection{Workflow Coverage and Difficulty}
\label{sec:curated-20}

We group the 20 workflows in \mqbench{} according to the scientific decisions they require. Seven workflows focus on quantum modeling and algorithm synthesis (Sim.). The remaining 13 involve hardware-constrained design, analysis of experimental records, or adaptive experimentation with a digital twin (HW.). Table~\ref{tab:dataset-overview} defines the two groups used in the leaderboard.

\begin{table}[!ht]
\centering
\caption{\textbf{Workflows and attempts per pass.} Sim.\ and HW correspond to the groups in Table~\ref{tab:frontier}. The share of workflows determines each group's contribution to the Overall score. K1 has three sampling conditions.}
\label{tab:dataset-overview}
\small
\setlength{\tabcolsep}{3pt}
\renewcommand{\arraystretch}{1.12}
\begin{tabular*}{\linewidth}{@{\extracolsep{\fill}}llrrr@{}}
\toprule
\textbf{Group} & \textbf{Workflow IDs} & \textbf{Workflows} & \textbf{Attempts} & \textbf{Share}\\
\midrule
Sim. & M2, M3, M36, M38, A1, A2, A4 & 7 & 7 & 35\%\\
HW & Cp1--Cp4, E1--E3, Q1--Q3, I1, B1, K1 & 13 & 15 & 65\%\\
\midrule
\textbf{Overall} & \textbf{Eight families} & \textbf{20} & \textbf{22} & \textbf{100\%}\\
\bottomrule
\end{tabular*}
\end{table}

\rqLead{Workflows and observation conditions}
One pass comprises 22 attempts. Nineteen workflows each require one attempt. In \mqcal{} (K1), the agent estimates the same two corrections from three different views of the same 420 calibration cases. We treat Base, Uniform13, and Design13 as conditions of a single workflow. This design lets us study changes in sampling density and placement while giving calibration the same weight per workflow as any other task.

\begin{figure}[!htb]
\centering
\resizebox{\linewidth}{!}{%
\begin{tikzpicture}[x=1pt,y=1pt,inner sep=0pt,outer sep=0pt,
  font=\fontfamily{phv}\fontsize{8.2}{9.1}\selectfont,text=black,
  ftitle/.style={font=\fontfamily{phv}\bfseries\fontsize{9.65}{10.7}\selectfont},
  fvalue/.style={font=\fontfamily{phv}\bfseries\fontsize{8.55}{9.6}\selectfont,text=white},
  ftick/.style={font=\fontfamily{phv}\fontsize{7.7}{8.6}\selectfont},
  faxis/.style={draw=black!86,line width=.51pt},
  fgrid/.style={draw=black!14,line width=.32pt}]
\definecolor{qbBlue}{HTML}{174FA6}
\definecolor{qbRed}{HTML}{BF2F49}
\definecolor{qbGreen}{HTML}{007859}
\definecolor{qbPurple}{HTML}{6841A0}
\definecolor{qbOrange}{HTML}{CD5A0B}
\definecolor{qbTeal}{HTML}{007E98}
\definecolor{qbSteel}{HTML}{243751}
\definecolor{qbBrown}{HTML}{A47912}
\definecolor{qbNavy}{HTML}{142D58}
\definecolor{qbMid}{HTML}{245BC1}
\definecolor{qbCyan}{HTML}{008B9A}
\draw[black!32,line width=.42pt,dash pattern=on 2.4pt off 2.4pt] (172,2)--(172,225);
\node[ftitle] at (83,221) {(a) Task Families};
\node[ftitle] at (270,221) {(b) Mean Workflow Score};
\node[ftitle] at (464,221) {(c) Circuit Observations};
\begin{scope}[shift={(48,162)}]
\foreach \start/\stop/\col/\num in {90/18/qbBlue/4,18/-36/qbRed/3,-36/-108/qbGreen/4,-108/-162/qbPurple/3,-162/-180/qbOrange/1,-180/-234/qbTeal/3,-234/-252/qbBrown/1,-252/-270/qbSteel/1}{
 \path[draw=white,line width=.68pt,fill=\col!93!black] (\start:37.2) arc (\start:\stop:37.2)--(\stop:19) arc (\stop:\start:19)--cycle;
 \path[draw=white,line width=.65pt,fill=\col!88!white] (\start:46.5) arc (\start:\stop:46.5)--(\stop:37.6) arc (\stop:\start:37.6)--cycle;
 \node[fvalue] at ({(\start+\stop)/2}:28.6) {\num};}
\foreach \a in {0,18,...,342}\draw[white,line width=.58pt] (\a:37.5)--(\a:46.6);
\end{scope}
\foreach \y/\col/\lab in {202/qbBlue/Modeling,190.6/qbRed/Synthesis,179.2/qbGreen/Compilation,167.8/qbPurple/Error correction,156.4/qbOrange/Instruments,145/qbTeal/Inference,133.6/qbBrown/CZ calibration,122.2/qbSteel/Scan calibration}{
 \fill[\col] (100,\y-2.7) rectangle ++(8.3,5.4);
 \node[anchor=west,ftick] at (112,\y) {\lab};}
\begin{scope}[shift={(234,162)}]
\foreach \start/\stop/\col/\num in {90/-90/qbNavy/50,-90/-198/qbMid/30,-198/-270/qbCyan/20}{
 \path[fill=\col,draw=white,line width=.78pt,line join=round] (0,0)--(\start:45) arc (\start:\stop:45)--cycle;
 \node[fvalue] at ({(\start+\stop)/2}:28.2) {\num\%};}
\foreach \y/\col/\lab in {16/qbNavy/{$\bar s<0.25$},0/qbMid/{$0.25\leq\bar s<0.50$},-16/qbCyan/{$\bar s\geq0.50$}}{
 \fill[\col] (53,\y-3) rectangle ++(9,6);
 \node[anchor=west] at (66,\y) {\lab};}
\end{scope}
\begin{scope}[shift={(429,162)}]
\foreach \start/\stop/\col/\num/\rad in {90/-183.21429/qbBlue/170/26,-183.21429/-255.53571/qbRed/45/29,-255.53571/-270/qbOrange/9/34.7}{
 \path[fill=\col,draw=white,line width=.78pt,line join=round] (0,0)--(\start:45) arc (\start:\stop:45)--cycle;
 \node[fvalue] at ({(\start+\stop)/2}:\rad) {\num};}
\foreach \y/\col/\lab in {16/qbBlue/Bitstrings,0/qbRed/Counts only,-16/qbOrange/Withheld}{
 \fill[\col] (53,\y-3) rectangle ++(9,6);
 \node[anchor=west] at (66,\y) {\lab};}
\end{scope}
\node[ftitle] at (83,101) {(d) Input Formats};
\node[ftitle] at (238,101) {(e) Points per Scan};
\node[ftitle] at (367,101) {(f) Reasoning Events};
\node[ftitle] at (495,101) {(g) Score Coverage};
\begin{scope}[shift={(22,22)}]
\foreach \v in {0,5,10,15,20}{
 \draw[fgrid] (0,3.05*\v)--++(141,0);
 \node[anchor=east,ftick] at (-3.5,3.05*\v) {\v};}
\foreach \x/\n/\lab in {10/20/JSON,30/20/MD,50/12/PY,70/4/QASM,90/3/TXT,110/2/CSV,130/1/PNG}{
 \fill[qbNavy] (\x-5.8,0) rectangle ++(11.6,3.05*\n);
 \node[ftick] at (\x,3.05*\n+4.5) {\n};
 \node[anchor=east,rotate=36,ftick] at (\x+2,-4) {\lab};}
\draw[faxis] (0,70)--(0,0)--(141,0);
\node[rotate=90] at (-18,35) {Tasks};
\end{scope}
\begin{scope}[shift={(200,22)}]
\foreach \v in {0,20,40,60}{
 \draw[fgrid] (0,.96*\v)--++(101,0);
 \node[anchor=east,ftick] at (-3.3,.96*\v) {\v};}
\foreach \x/\n/\lab in {15/21/Spec.,48/41/Rabi,83/51/Ramsey}{
 \fill[qbBlue] (\x-10,0) rectangle ++(9.4,.96*\n);
 \fill[qbOrange] (\x+.6,0) rectangle ++(9.4,12.48);
 \node[ftick] at (\x-5.3,.96*\n+4.5) {\n};
 \node[ftick] at (\x+5.3,17) {13};
 \node at (\x,-7) {\lab};}
\draw[faxis] (0,59)--(0,0)--(101,0);
\node[rotate=90] at (-18,30) {Points};
\fill[qbBlue] (4,64) rectangle ++(8,5.2);
\node[anchor=west,ftick] at (16,66.6) {Base};
\fill[qbOrange] (42,64) rectangle ++(8,5.2);
\node[anchor=west,ftick] at (54,66.6) {Sparse grids};
\node at (50.5,-17.5) {Scan stage};
\end{scope}
\begin{scope}[shift={(327,22)}]
\foreach \v in {0,1,2,3}{
 \draw[fgrid] (0,21*\v)--++(96,0);
 \node[anchor=east,ftick] at (-3.3,21*\v) {\v};}
\foreach \i/\n in {0/1,1/2,2/1,3/3,4/3,5/1,6/1,7/2,8/3,9/2,10/0,11/1}
 \fill[qbGreen] (8*\i+1.28,0) rectangle ++(5.44,21*\n);
\foreach \v in {0,50,100,150,200,250,300}{
 \draw[faxis] (.32*\v,0)--++(0,-1.8);
 \node[ftick] at (.32*\v,-7) {\v};}
\draw[faxis] (0,70)--(0,0)--(96,0);
\node[rotate=90] at (-14,35) {Tasks};
\node at (48,-17.5) {Events per workflow};
\end{scope}
\begin{scope}[shift={(454,22)}]
\foreach \v in {0,2,4,6,8,10}{
 \draw[fgrid] (0,6.3*\v)--++(96,0);
 \node[anchor=east,ftick] at (-3.3,6.3*\v) {\v};}
\foreach \i/\n in {0/9,1/1,3/2,4/2,5/2,6/1,7/1,12/1,14/1}
 \fill[qbRed] (6*\i+1,0) rectangle ++(4,6.3*\n);
\foreach \v in {0,3,6,9,12,14}{
 \draw[faxis] (6*\v+3,0)--++(0,-1.8);
 \node[ftick] at (6*\v+3,-7) {\v};}
\draw[faxis] (0,70)--(0,0)--(96,0);
\node[rotate=90] at (-18,35) {Tasks};
\node at (48,-17.5) {Configurations scoring $\geq 0.5$};
\end{scope}
\end{tikzpicture}%
}
\caption{\textbf{Workflow coverage, evidence, and performance in \mqbench{}.} (a) Each outer segment represents one workflow. (b) Shares of workflows by mean score $\bar s$ across 14 configurations. (c) Outcomes available for 224 inference circuits. (d) Input formats can overlap within a workflow. (e) Samples per scan in K1. (f) Reasoning events per workflow for Qwen4 Max with Qwen Code. (g) Each bar counts workflows on which exactly $k$ configurations scored at least 0.5 (see detailed experimental results in Section~\ref{sec:experiments}).}
\label{fig:release-distributions}
\end{figure}
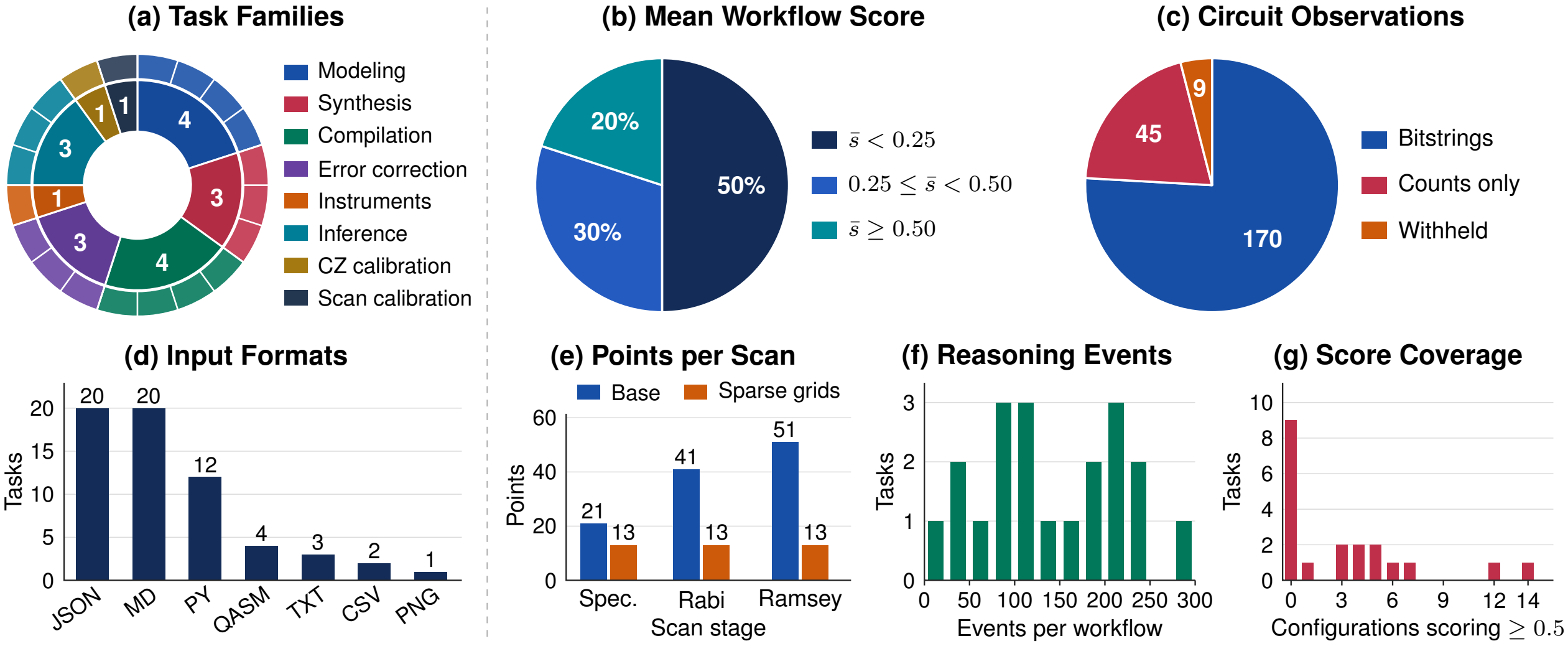

\rqLead{Evidence across task families}
The eight families in Figure~\ref{fig:release-distributions}a differ in what agents can learn from their inputs. A compilation task supplies a circuit and its allowed connections. An inference task can supply individual measurement outcomes, a summary of those outcomes, or just the circuit for which the agent must predict them. In K1, reducing the number of observations changes which parts of an oscillation the agent sees. Panels~(c)--(e) summarize these differences.

\rqLead{Variation within a family}
The four modeling workflows span both extremes. All 14 configurations score at least 0.5 on conditioned fixed points (M36), whereas none reaches 0.5 on singular limits (M2) or changes in dimension (M3). The number of recorded reasoning events also varies widely, from 23 to 280 per workflow for Qwen4 Max with Qwen Code (panel~f). These counts describe one configuration's activity. Table~\ref{tab:release-features} reports the scores and event counts for each workflow.

\begin{table}[!htb]
\centering
\caption{\textbf{Scientific decisions across eight task families.} Workflow IDs link to the task descriptions in Appendix~\ref{app:harbor-cards}.} %
\label{tab:metric-families}
\rqTab
\begin{tabularx}{\linewidth}{@{}l>{\raggedright\arraybackslash}p{.305\linewidth}>{\raggedright\arraybackslash}X@{}}
\toprule
\textbf{Family} & \textbf{Workflows} & \textbf{What the agent must decide}\\
\midrule
\rqGroup{3}{Design from a mathematical specification}
Modeling & \hyperref[hbr:H02]{M2} singular limits, \hyperref[hbr:H03]{M3} dimension changes, \hyperref[hbr:H23]{M36} fixed points, \hyperref[hbr:H24]{M38} state distinction & Determine which states satisfy the model and which measurement outcomes follow from them.\\
Synthesis & \hyperref[hbr:H04]{A1} oracle, \hyperref[hbr:H05]{A2} signal processing, \hyperref[hbr:H07]{A4} encoder & Choose a circuit or pulse sequence that realizes a prescribed phase, interference pattern, or energy band.\\
\rqGroup{3}{Engineering under hardware constraints}
Compilation & \hyperref[hbr:H08]{Cp1} multiplier, \hyperref[hbr:H09]{Cp2} counter, \hyperref[hbr:H10]{Cp3} Fredkin, \hyperref[hbr:H11]{Cp4} phase estimation & Map logical qubits and route interactions to reduce depth or the number of controlled-$Z$ (CZ) gates.\\
Error correction & \hyperref[hbr:H12]{Q1} postselection, \hyperref[hbr:H13]{Q2} Pauli products, \hyperref[hbr:H14]{Q3} cyclic codes & Select parity checks, logical preparations, or code structures that work across operating conditions.\\
Instrument control & \hyperref[hbr:H15]{I1} modulator programming & Set drive phases to reproduce a spectrum under timing and amplitude constraints.\\
\rqGroup{3}{Measurement and calibration}
Inference & \hyperref[hbr:H16]{E1} phases, \hyperref[hbr:H17]{E2} energies, \hyperref[hbr:H18]{E3} quench & Infer couplings and energy levels or predict the response of a processor on unseen circuits.\\
CZ calibration & \hyperref[hbr:H22]{B1} digital twin & Allocate measurements across three qubit pairs and tune a repeatable gate for each pair.\\
Scan calibration & \hyperref[hbr:H19]{K1} \hyperref[hbr:H19]{Base}, \hyperref[hbr:H20]{Uniform13}, \hyperref[hbr:H21]{Design13} & Infer frequency and amplitude corrections from archived scans at different sampling densities.\\
\bottomrule
\end{tabularx}
\end{table}

\subsection{Generalization Across Inputs and Devices}
\label{sec:regime1-theory-alg}

The design workflows in Table~\ref{tab:metric-families} require two kinds of generalization. In modeling, the agent develops a procedure that applies to new inputs. In synthesis and control, the agent often has to commit to one design that works under several conditions.

\rqLead{D1. Fixed points and postselection}
In Deutsch's model of closed timelike curves~\citep{deutsch1991quantum}, a state must remain unchanged under a quantum channel. Several states can meet that requirement. M3 asks when the dimension of the set of fixed points changes, M36 asks which fixed point maximizes entropy subject to additional observations, and M38 asks how a preparation label affects the readout. M2 poses a related ambiguity in postselection~\citep{lloyd2011closed,lloyd2011quantum}. As the probability of the selected outcome vanishes, does the conditional state approach the same limit along different paths?

\rqLead{D2. Algorithm synthesis}
\label{sec:field-synthesis}
In A1, the agent must reproduce relative phases across 4,096 basis inputs using a prescribed set of parity operations. A2 couples two branches of a circuit through the same 57 phase settings, which the branches read in different orders. Changing a single setting affects both branches and can alter many of the 3,249 complex Fourier coefficients of their interference pattern. In A4, the agent must choose one pulse sequence before learning which of two crystal orientations it will encounter.

\rqLead{D3. Hardware-aware compilation}
\label{sec:regime2-compile-qec}
The four compilation workflows cover seven circuit--device pairs. Cp1 and Cp2 target circuit depth, which depends on the operations that can run in parallel. Cp3 and Cp4 target the number of CZ gates. These objectives can favor different routes through a device. For example, a spare site in the counter circuit (Cp2) gives the compiler more routing options, but the circuit must return that site to its initial state.

Figure~\ref{fig:compile-spectrum} illustrates how similar gate counts can conceal different routes. Each of the four phase-estimation circuits uses nine couplers on a 19-site device. In the first circuit, 54 of 211 CZ gates act on sites 3 and 15. In the second, this link remains available but carries no gates. The calibrated circuit and the available connections both vary across these examples.

\begin{figure}[!htb]
\centering
\resizebox{.99\linewidth}{!}{%
\begin{tikzpicture}[x=1pt,y=1pt,inner sep=0pt,outer sep=0pt,
 font=\fontfamily{phv}\fontsize{8.6}{9.5}\selectfont,text=black,
 cpHead/.style={font=\fontfamily{phv}\bfseries\fontsize{9.9}{11}\selectfont},
 cpLabel/.style={font=\fontfamily{phv}\fontsize{8.1}{9.1}\selectfont},
 cpCount/.style={font=\fontfamily{phv}\fontsize{8.0}{8.8}\selectfont,text=cpBlue},
 cpSite/.style={circle,minimum size=15.4pt,cpLabel,line width=.65pt}]
\definecolor{cpBlue}{HTML}{174FA6}
\definecolor{cpNavy}{HTML}{142D58}
\definecolor{cpTeal}{HTML}{007E98}
\definecolor{cpRed}{HTML}{BF2F49}
\definecolor{cpLight}{HTML}{ECF1F6}
\definecolor{cpMid}{HTML}{83BBD2}
\node[cpHead] at (90,137) {(a) CZ routing on 19 sites};
\node[cpHead] at (355,137) {(b) CZ gates by coupler};
\draw[black!32,line width=.42pt,dash pattern=on 2.4pt off 2.4pt] (195,2)--(195,124);
\foreach \i/\x/\y in {0/0/4,13/1/4,1/2/4,14/3/4,2/4/4,9/0/3,10/3/3,3/0/2,15/1/2,4/2/2,16/3/2,5/4/2,11/1/1,12/4/1,6/0/0,17/1/0,7/2/0,18/3/0,8/4/0}{
 \coordinate (site\i) at (10+40*\x,10+27*\y);}
\foreach \i/\j in {0/9,0/13,1/13,1/14,2/14,5/12,7/17,7/18,8/12,8/18}
 \draw[black!35,line width=.86pt] (site\i)--(site\j);
\foreach \i/\j/\w in {3/9/2.68,3/15/4.92,4/15/3.40,4/16/1.80,6/17/1.00,10/14/1.16,10/16/1.56,11/15/4.04,11/17/1.72}
 \draw[cpBlue,line width=\w pt] (site\i)--(site\j);
\foreach \x/\y/\n in {30/72.5/54,70/72.5/35,110/72.5/15,140/77.5/12,39.5/50.5/43}
 \node[cpCount] at (\x,\y) {\n};
\def\cpOff#1#2{\draw[cpRed,line width=1.02pt] (#1-2.55,#2-2.55)--(#1+2.55,#2+2.55) (#1-2.55,#2+2.55)--(#1+2.55,#2-2.55);}
\draw[cpRed,line width=.8pt,dash pattern=on 2.8pt off 1.8pt] (138,64)--(146,64) (162,64)--(154,64);
\cpOff{150}{64}
\foreach \i in {0,1,2,5,7,8,12,13,18}
 \node[cpSite,draw=black!48,fill=black!4] at (site\i) {\i};
\foreach \i in {3,4,6,9,10,11,14,17}
 \node[cpSite,draw=cpBlue,fill=cpBlue!11,text=cpNavy] at (site\i) {\i};
\foreach \i/\tone in {15/cpNavy,16/cpTeal}
 \node[cpSite,fill=\tone,draw=\tone,text=white,font=\fontfamily{phv}\bfseries\fontsize{8.3}{9.1}\selectfont] at (site\i) {\i};
\foreach \x/\i/\tone in {328/15/cpNavy,446/16/cpTeal}{
 \node[font=\fontfamily{phv}\bfseries\fontsize{8.65}{9.5}\selectfont,text=\tone] at (\x,118) {Site \i};
 \draw[\tone,line width=.85pt] (\x-56.5,110.5)--(\x+56.5,110.5);}
\foreach \x/\lab in {290/3--15,328/4--15,366/11--15,408/4--16,446/5--16,484/10--16}
 \node[cpLabel] at (\x,102) {\lab};
\foreach \y/\lab in {83/Link 5--16 off,60/Outer cut,37/Inner cut,14/Outer leaf cut}
 \node[anchor=east] at (263,\y) {\lab};
\foreach \x/\y/\n in {
290/83/54,328/83/35,366/83/43,408/83/15,446/83/-1,484/83/12,
290/60/0,328/60/26,366/60/-1,408/60/55,446/60/36,484/60/42,
290/37/53,328/37/45,366/37/32,408/37/21,446/37/18,484/37/-1,
290/14/18,328/14/21,366/14/-1,408/14/42,446/14/32,484/14/49}{
 \ifnum\n<0
  \fill[black!4] (\x-18.5,\y-11) rectangle (\x+18.5,\y+11);
  \cpOff{\x}{\y}
 \else
  \ifnum\n<22
   \pgfmathsetmacro{\cpTone}{100*\n/22}
   \colorlet{cpFill}{cpMid!\cpTone!cpLight}
  \else
   \ifnum\n<40
    \pgfmathsetmacro{\cpTone}{100*(\n-22)/18}
    \colorlet{cpFill}{cpBlue!\cpTone!cpMid}
   \else
    \pgfmathsetmacro{\cpTone}{100*(\n-40)/15}
    \colorlet{cpFill}{cpNavy!\cpTone!cpBlue}
   \fi
  \fi
  \fill[cpFill] (\x-18.5,\y-11) rectangle (\x+18.5,\y+11);
  \ifnum\n<31 \def\cpInk{black}\else\def\cpInk{white}\fi
  \node[text=\cpInk,font=\fontfamily{phv}\fontsize{9.35}{10}\selectfont] at (\x,\y) {\n};
 \fi}
\end{tikzpicture}}
\caption{\textbf{Routing in the four reference circuits for phase estimation (Cp4).} (a) Thicker blue edges carry more CZ gates in the first circuit. Gray edges are unused. (b) The six couplers incident on sites 15 and 16 carry different numbers of CZ gates across circuits. A cross denotes an unavailable link and zero denotes an available but unused link.}
\label{fig:compile-spectrum}
\end{figure}

\Needspace{5\baselineskip}
\rqLead{D4. Error correction and instrument control}
\label{sec:field-qec}
In Q1, each station on a 192-qubit device can measure just one adjacent pair. The agent must choose a parity-check layout that remains useful as error patterns change. Q2 requires shared logical preparations across many readout experiments, and Q3 requires the same cyclic checks to work at three ring sizes.
\phantomsection\label{sec:field-instrument}Instrument control (I1) presents a similar constraint in the time domain. An 80-slot phase sequence must reproduce the measured spectrum of an acousto-optic modulator under receiver drift.

\FloatBarrier
\subsection{Inference and Calibration from Measurements}
\label{sec:regime3-qpu-shots}

The inference workflows contain 360,700 measurement shots across 224 circuits. Of these, 286,700 come from quantum processors and 74,000 from simulation. Agents see individual bitstrings for 170 circuits, aggregate counts for 45, and no outcomes for nine (Figure~\ref{fig:release-distributions}c). The missing information differs across tasks. Agents may know the measured outcomes but have to infer the underlying parameters, or know the circuit but have to predict its outcomes.

\begin{figure}[!htb]
\centering
\includegraphics[width=\linewidth]{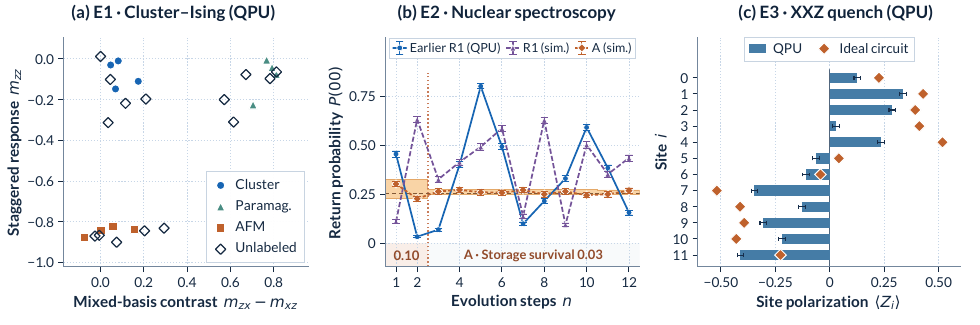}
\caption{\textbf{Measurement evidence in the three inference workflows.} (a) Staggered responses of 12 labeled and 15 unlabeled states on a quantum processing unit (QPU). (b) Return probability to $00$ on pair $(0,1)$, with 1,000 shots per point. The QPU and simulation use the same nominal gates for R1. The shaded band shows the range of expected returns for case A given storage and readout errors. (c) Site polarizations after an XXZ quench ($t=2$, two steps, 81 CZ gates). Diamonds mark ideal values. Error bars in (b) and (c) show one standard error.}
\label{fig:real-qpu-shots}
\end{figure}

\rqLead{D5. Inference from fixed observations}
Figure~\ref{fig:real-qpu-shots} illustrates three sources of uncertainty. In the cluster--Ising experiment (E1), the agent receives just three aggregate counts for each of 15 unknown states. Twelve labeled states provide a reference. All four antiferromagnetic references have a staggered response below $-0.82$, giving a clue to the phase. The agent must also infer two continuous coupling parameters for each state.

In nuclear spectroscopy (E2), the agent observes all 89 records, including 15 processor checks and 74 simulated sequences. The oscillations in the return probability encode energy differences, but shifts in the controls change the oscillations and storage noise reduces their amplitude. The agent must separate these effects to estimate three excitation energies for each of four interactions.

In the XXZ quench experiment (E3), the agent knows all 33 circuits but sees measurements for only 24. Ideal evolution conserves six excitations. In the example in panel~(c), only 1,224 of 4,000 measured bitstrings (30.6\%) contain six ones. Predicting the processor's response therefore requires accounting for deviations from ideal dynamics. The nine remaining circuits each require 12 site polarizations and 11 nearest-neighbor correlations, for 207 predictions in total.

\rqLead{D6. Adaptive gate calibration}
\label{sec:regime3-transmon}
In B1, the agent can choose its next experiment on a six-qubit transmon digital twin. It must divide one million shots and 1.25 simulated hours among three qubit pairs. Repeating a pulse can expose errors that are difficult to resolve in a single application. For example, reducing the $q_1$ drive to 98.8\% of its reference amplitude yields an infidelity of 0.018\% after one gate and 1.31\% after 16 gates. The agent must decide when to stop probing one pair and turn to another. %

\begin{figure}[!htb]
\centering
\resizebox{\linewidth}{!}{%
\begin{tikzpicture}[wplot]
\definecolor{kfit}{HTML}{BC5218}
\definecolor{kbase}{HTML}{1B439D}
\definecolor{ksparse}{HTML}{08786C}
\definecolor{kuniform}{HTML}{4C79AE}
\node[font=\rqFigFont\bfseries] at (87,145) {(a) QPU spectroscopy};
\node[font=\rqFigFont\bfseries] at (247,145) {(b) QPU Rabi oscillation};
\node[font=\rqFigFont\bfseries] at (406,145) {(c) QPU Ramsey fringes};
\begin{scope}[shift={(27,0)}]
\foreach \xx/\lab in {3/-2,31.5/-1,60/0,88.5/1,117/2}{
  \draw[wgrid] (\xx,27)--(\xx,108);
  \node[wsmall] at (\xx,20) {$\lab$};}
\foreach \yy/\lab in {31.7/0,45.84/10,59.98/20,74.12/30,88.26/40,102.4/50}{
  \draw[wgrid] (0,\yy)--(120,\yy);
  \node[anchor=east,wsmall] at (-4,\yy) {\lab};}
\draw[waxis] (0,27) rectangle (120,135);
\fill[kbase] (15,128.5) circle (1.6pt);
\node[wsmall,anchor=west] at (20,128.5) {Base data};
\node[wsmall,rotate=90] at (-21,81) {Contrast};
\node[wsmall] at (60,8) {Frequency offset (MHz)};
\draw[kuniform,line width=.32pt] (3,120)--(117,120);
\draw[ksparse,line width=.32pt] (3,113.3)--(117,113.3);
\foreach \i in {0,2,3,5,7,8,10,12,13,15,17,18,20} \draw[kuniform,line width=1pt] (3+5.7*\i,118)--(3+5.7*\i,122);
\foreach \i in {1,5,6,7,8,9,10,11,12,13,14,15,19} \draw[ksparse,line width=1pt] (3+5.7*\i,111.3)--(3+5.7*\i,115.3);
\draw[kbase!75,line width=.5pt] (3.00,58.64)--(8.70,42.08)--(14.40,39.12)--(20.10,64.53)--(25.80,75.39)--(31.50,56.72)--(37.20,35.57)--(42.90,31.70)--(48.60,52.22)--(54.30,65.21)--(60.00,59.07)--(65.70,101.26)--(71.40,48.89)--(77.10,45.96)--(82.80,40.29)--(88.50,42.59)--(94.20,52.45)--(99.90,48.12)--(105.60,54.25)--(111.30,43.44)--(117.00,40.50);
\foreach \xx/\yy in {3.00/58.64,8.70/42.08,14.40/39.12,20.10/64.53,25.80/75.39,31.50/56.72,37.20/35.57,42.90/31.70,48.60/52.22,54.30/65.21,60.00/59.07,65.70/101.26,71.40/48.89,77.10/45.96,82.80/40.29,88.50/42.59,94.20/52.45,99.90/48.12,105.60/54.25,111.30/43.44,117.00/40.50} \filldraw[fill=kbase,draw=white,line width=.29pt] (\xx,\yy) circle (1.58pt);
\node[wsmall,text=ksparse,anchor=west] at (70,99) {$+0.2$ MHz};
\end{scope}
\foreach \origin in {187,346}{
 \begin{scope}[shift={(\origin,0)}]
 \foreach \yy/\val in {31.7/0.0,45.8/0.2,60/0.4,74.1/0.6,88.3/0.8,102.4/1.0}{
  \draw[wgrid] (0,\yy)--(120,\yy);
  \node[anchor=east,wsmall] at (-4,\yy) {\val};}
 \draw[waxis] (0,27) rectangle (120,135);
 \fill[kbase] (22,128.5) circle (1.6pt);
 \node[wsmall,anchor=west] at (27,128.5) {Base data};
 \draw[kfit,line width=1pt] (65,128.5)--(74,128.5);
 \node[wsmall,anchor=west] at (77,128.5) {Cosine fit};
 \draw[kuniform,line width=.32pt] (3.5,120)--(116.5,120);
 \draw[ksparse,line width=.32pt] (3.5,113.3)--(116.5,113.3);
 \end{scope}}
\begin{scope}[shift={(187,0)}]
\node[wsmall,rotate=90] at (-21,81) {Normalized IQ projection};
\node[wsmall] at (60,8) {Drive amplitude scale};
\foreach \xx/\val in {3.6/0,41.2/1,78.8/2,116.4/3}{
 \draw[wgrid] (\xx,27)--(\xx,108);
 \node[wsmall] at (\xx,20) {\val};}
\draw[ksparse,dashed,line width=.7pt] (69.4,28)--(69.4,107);
\node[wsmall,text=ksparse] at (91,46) {$s=1.749$};
\foreach \xx in {3.57,12.04,23.32,31.79,40.25,51.54,60.00,68.46,79.75,88.21,96.68,107.96,116.43} \draw[kuniform,line width=1pt] (\xx,118)--(\xx,122);
\foreach \xx in {3.57,6.39,17.68,20.50,31.79,48.71,65.64,76.93,91.03,96.68,102.32,113.61,116.43} \draw[ksparse,line width=1pt] (\xx,111.3)--(\xx,115.3);
\draw[kfit,line width=1.05pt] (3.57,33.28)
 .. controls (7.34,33.27) and (11.10,34.98) .. (14.86,38.18)
 .. controls (18.62,41.36) and (22.38,46.01) .. (26.14,51.49)
 .. controls (29.91,56.96) and (33.67,63.23) .. (37.43,69.44)
 .. controls (41.19,75.64) and (44.95,81.76) .. (48.71,86.94)
 .. controls (52.48,92.13) and (56.24,96.36) .. (60.00,99.04)
 .. controls (63.76,101.73) and (67.52,102.87) .. (71.29,102.30)
 .. controls (75.05,101.74) and (78.81,99.47) .. (82.57,95.81)
 .. controls (86.33,92.15) and (90.09,87.11) .. (93.86,81.39)
 .. controls (97.62,75.68) and (101.38,69.30) .. (105.14,63.15)
 .. controls (108.90,56.99) and (112.66,51.08) .. (116.43,46.24);
\foreach \xx/\yy in {3.57/31.67,6.39/31.70,9.22/32.96,12.04/34.97,14.86/37.58,17.68/39.05,20.50/43.44,23.32/47.52,26.14/50.87,28.97/56.67,31.79/60.71,34.61/66.48,37.43/69.52,40.25/75.71,43.07/79.97,45.89/83.27,48.71/88.03,51.54/92.52,54.36/95.93,57.18/98.21,60.00/99.89,62.82/102.17,65.64/99.00,68.46/102.44,71.29/101.56,74.11/99.13,76.93/99.06,79.75/96.73,82.57/96.60,85.39/91.84,88.21/86.92,91.03/87.69,93.86/80.67,96.68/76.80,99.50/70.23,102.32/67.82,105.14/64.82,107.96/60.29,110.78/54.06,113.61/52.77,116.43/49.18}
 \filldraw[fill=kbase,draw=white,line width=.29pt] (\xx,\yy) circle (1.58pt);
\end{scope}
\begin{scope}[shift={(346,0)}]
\node[wsmall,rotate=90] at (-21,81) {Excited-state probability};
\node[wsmall] at (60,8) {Delay ($\mu$s)};
\foreach \xx/\val in {2.86/0,31.43/0.05,60/0.10,88.57/0.15,117.14/0.20}{
 \draw[wgrid] (\xx,27)--(\xx,108);
 \node[wsmall] at (\xx,20) {\val};}
\draw[ksparse,line width=.6pt,|<->|] (29.5,107)--(58,107);
\node[anchor=west,wsmall,text=ksparse] at (63,107) {50 ns};
\foreach \xx in {2.86,12.00,21.14,30.29,41.71,50.86,60.00,69.14,78.29,89.71,98.86,108.00,117.14} \draw[kuniform,line width=1pt] (\xx,118)--(\xx,122);
\foreach \xx in {2.86,5.14,12.00,23.43,37.14,50.86,64.57,73.71,87.43,96.57,108.00,112.57,117.14} \draw[ksparse,line width=1pt] (\xx,111.3)--(\xx,115.3);
\draw[kfit,line width=1.05pt] (2.86,99.42)
 .. controls (3.62,97.07) and (4.38,93.36) .. (5.14,88.76)
 .. controls (5.90,84.16) and (6.67,78.69) .. (7.43,72.99)
 .. controls (8.19,67.30) and (8.95,61.41) .. (9.71,56.03)
 .. controls (10.48,50.66) and (11.24,45.81) .. (12.00,42.10)
 .. controls (12.76,38.37) and (13.52,35.78) .. (14.29,34.64)
 .. controls (15.05,33.48) and (15.81,33.79) .. (16.57,35.51)
 .. controls (17.33,37.22) and (18.10,40.34) .. (18.86,44.49)
 .. controls (19.62,48.64) and (20.38,53.81) .. (21.14,59.36)
 .. controls (21.90,64.92) and (22.67,70.85) .. (23.43,76.43)
 .. controls (24.19,82.01) and (24.95,87.23) .. (25.71,91.45)
 .. controls (26.48,95.67) and (27.24,98.89) .. (28.00,100.69)
 .. controls (28.76,102.51) and (29.52,102.93) .. (30.29,101.88)
 .. controls (31.05,100.84) and (31.81,98.34) .. (32.57,94.70)
 .. controls (33.33,91.06) and (34.10,86.28) .. (34.86,80.94)
 .. controls (35.62,75.61) and (36.38,69.73) .. (37.14,64.02)
 .. controls (37.90,58.31) and (38.67,52.79) .. (39.43,48.14)
 .. controls (40.19,43.47) and (40.95,39.68) .. (41.71,37.23)
 .. controls (42.48,34.77) and (43.24,33.65) .. (44.00,34.01)
 .. controls (44.76,34.36) and (45.52,36.19) .. (46.29,39.28)
 .. controls (47.05,42.36) and (47.81,46.68) .. (48.57,51.73)
 .. controls (49.33,56.76) and (50.10,62.51) .. (50.86,68.26)
 .. controls (51.62,74.01) and (52.38,79.75) .. (53.14,84.78)
 .. controls (53.90,89.81) and (54.67,94.12) .. (55.43,97.18)
 .. controls (56.19,100.25) and (56.95,102.06) .. (57.71,102.39)
 .. controls (58.48,102.73) and (59.24,101.59) .. (60.00,99.11)
 .. controls (60.76,96.64) and (61.52,92.83) .. (62.29,88.15)
 .. controls (63.05,83.49) and (63.81,77.96) .. (64.57,72.25)
 .. controls (65.33,66.54) and (66.10,60.66) .. (66.86,55.34)
 .. controls (67.62,50.01) and (68.38,45.24) .. (69.14,41.62)
 .. controls (69.90,37.99) and (70.67,35.51) .. (71.43,34.49)
 .. controls (72.19,33.47) and (72.95,33.90) .. (73.71,35.74)
 .. controls (74.48,37.57) and (75.24,40.80) .. (76.00,45.04)
 .. controls (76.76,49.27) and (77.52,54.50) .. (78.29,60.09)
 .. controls (79.05,65.67) and (79.81,71.60) .. (80.57,77.15)
 .. controls (81.33,82.70) and (82.10,87.86) .. (82.86,91.99)
 .. controls (83.62,96.13) and (84.38,99.23) .. (85.14,100.92)
 .. controls (85.90,102.62) and (86.67,102.90) .. (87.43,101.73)
 .. controls (88.19,100.57) and (88.95,97.96) .. (89.71,94.22)
 .. controls (90.48,90.48) and (91.24,85.63) .. (92.00,80.24)
 .. controls (92.76,74.86) and (93.52,68.97) .. (94.29,63.28)
 .. controls (95.05,57.59) and (95.81,52.12) .. (96.57,47.53)
 .. controls (97.33,42.95) and (98.10,39.26) .. (98.86,36.92)
 .. controls (99.62,34.57) and (100.38,33.58) .. (101.14,34.07)
 .. controls (101.90,34.54) and (102.67,36.50) .. (103.43,39.69)
 .. controls (104.19,42.87) and (104.95,47.28) .. (105.71,52.39)
 .. controls (106.48,57.48) and (107.24,63.26) .. (108.00,69.01)
 .. controls (108.76,74.76) and (109.52,80.46) .. (110.29,85.43)
 .. controls (111.05,90.40) and (111.81,94.62) .. (112.57,97.57)
 .. controls (113.33,100.53) and (114.10,102.22) .. (114.86,102.42)
 .. controls (115.62,102.64) and (116.38,101.37) .. (117.14,98.78);
\foreach \xx/\yy in {2.86/102.44,5.14/94.13,7.43/74.56,9.71/57.50,12.00/38.64,14.29/33.19,16.57/34.26,18.86/44.18,21.14/61.25,23.43/81.18,25.71/95.12,28.00/102.44,30.29/102.44,32.57/99.05,34.86/81.80,37.14/65.72,39.43/45.16,41.71/36.76,44.00/32.21,46.29/39.80,48.57/51.60,50.86/71.44,53.14/89.31,55.43/100.39,57.71/102.44,60.00/102.44,62.29/91.45,64.57/74.03,66.86/58.03,69.14/41.32,71.43/32.74,73.71/35.96,76.00/44.63,78.29/59.73,80.57/76.71,82.86/94.49,85.14/102.44,87.43/102.44,89.71/97.26,92.00/83.86,94.29/64.91,96.57/45.43,98.86/34.62,101.14/33.01,103.43/38.19,105.71/52.76,108.00/69.20,110.29/87.70,112.57/101.28,114.86/102.44,117.14/102.44}
 \filldraw[fill=kbase,draw=white,line width=.29pt] (\xx,\yy) circle (1.58pt);
\end{scope}
\end{tikzpicture}}
\caption{\textbf{Three scans from the same archived calibration case.} Dots show the Base measurements for (a) spectroscopy, (b) Rabi oscillations, and (c) Ramsey fringes. Upper and lower strips mark the positions retained by Uniform13 and Design13, respectively. The line in (a) connects samples. The cosine fits in (b) and (c) illustrate the Rabi half-period and Ramsey period. Appendix~\ref{app:observables} describes the measurements and fits.}
\label{fig:mqcal-telemetry}
\end{figure}
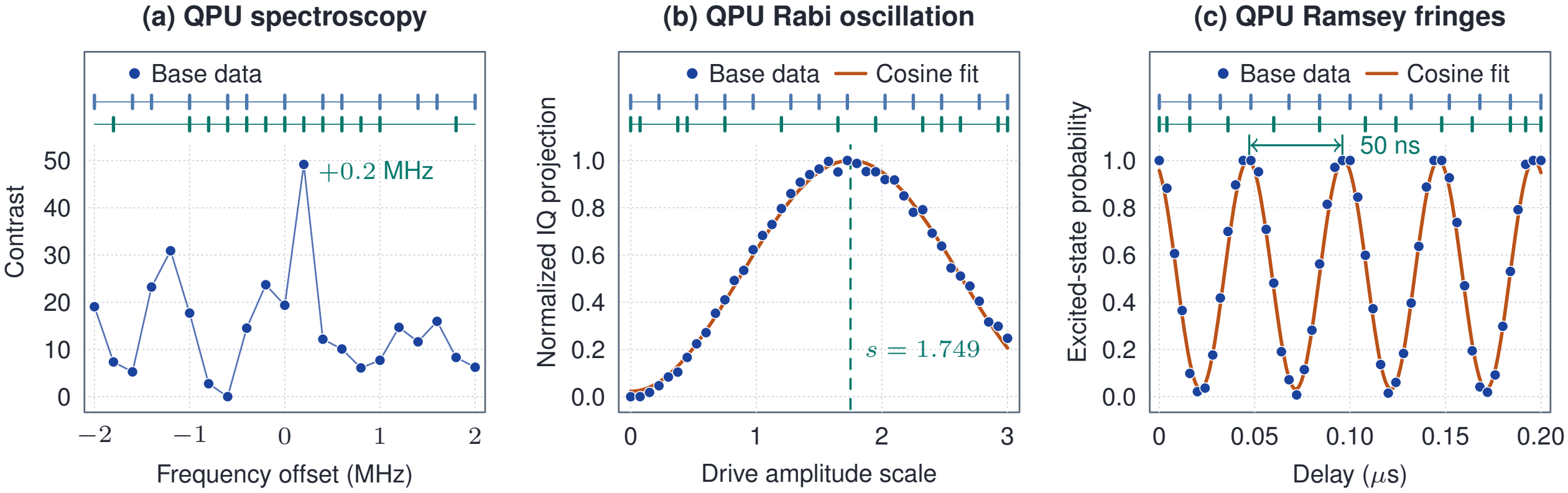

\rqLead{D7. Calibration from archived scans}
\label{sec:regime3-mqcal}
In K1, the agent must infer drive frequency and amplitude corrections from a fixed record. Spectroscopy locates the resonance, Rabi oscillations indicate how the drive amplitude affects the rotation, and Ramsey fringes reveal residual detuning. Figure~\ref{fig:mqcal-telemetry} shows all three stages for one qubit. Its strongest measured spectral contrast occurs at an offset of $+0.2$~MHz. Uniform13 omits that sample, while Design13 retains it.

Both sparse grids reduce the 113 measurements per case to 39, a reduction of 65.5\%. The effect differs across stages. Thirteen samples retain 61.9\% of the spectroscopy grid and only 25.5\% of the Ramsey grid. The two sparse grids also differ in placement. Consecutive Ramsey delays are 16--20~ns apart in Uniform13 and 4--24~ns apart in Design13. Comparing these two conditions isolates the effect of where observations are taken at a fixed sample count.

\FloatBarrier

%% file: sections/05_evaluation_protocol.tex
\subsection{Evaluation Protocol}
\label{sec:protocol}

\rqLead{What the agent can observe}
Following Agents' Last Exam~\citep{sun2026ale}, we give each agent the task instructions, data, and tools in an isolated environment. The agent has up to five hours to complete an attempt without network access. Within this window, a compiler can test a proposed circuit, and a calibration agent can request another measurement from the digital twin. An agent interpreting archived scans must work with the observations already available.

\rqLead{How we compare configurations}
We assess the solution available at the end of each attempt independently of the agent's account of its work. This distinction matters when an agent runs out of time. A circuit submitted before the deadline can still be evaluated, even if the agent was exploring a further improvement. Section~\ref{sec:settings} explains how \wyk{eligible attempts} and the three K1 conditions contribute to the workflow scores.

%% file: sections/06_experiments.tex
\clearpage
\FloatBarrier
\section{Experiments}
\label{sec:experiments}
\input{tables/tab_calibration_results}

\newcommand{\RQfinding}[2]{\par\Needspace{4\baselineskip}\noindent\textbf{Finding #1.\enspace #2}\enspace\ignorespaces}
\newcommand{\RQnum}[2]{\ifdim#1pt=1pt\relax\textbf{#2}\else#2\fi}
\newcommand{\RQrankshift}[1]{\ifdim#1pt=0pt\relax 0\else\ifdim#1pt>0pt\relax\textcolor{wbSage}{\textbf{+#1}}\else\textcolor{wbRose}{\textbf{$#1$}}\fi\fi}
\newcommand{\RQreviewrow}[9]{\RQnum{#1}{\ifdim#1pt<4pt #1\else\ifdim#1pt<7pt \wyk{#1}\else#1\fi\fi} & #2 & #3 & #4 & #5 & \RQnum{#1}{#6} & #7 & #8 & \RQrankshift{#9}\\}
\tikzset{rqGrid/.style={draw=black!25,line width=.43pt,dash pattern=on 2.8pt off 2pt},
rqBar/.style={draw=black!82,line width=.5pt},rqLabel/.style={font=\fontfamily{phv}\bfseries\fontsize{8.0}{9}\selectfont},
rqLegend/.style={font=\fontfamily{phv}\bfseries\fontsize{8.4}{9.3}\selectfont,anchor=west},
rqCanvas/.style={x=1pt,y=1pt,inner sep=0pt,outer sep=0pt,font=\rqFigFont,text=black}}
\newcommand{\RQaxes}{%
 \foreach \i in {0,1,...,7}{
  \ifnum\i>0 \draw[rqGrid] (0,20*\i)--(450,20*\i);\fi
  \draw[line width=.55pt] (-3,20*\i)--(0,20*\i);
  \node[anchor=east,rqLabel] at (-6,20*\i) {0.\i};}
 \draw[line width=.7pt] (0,141)--(0,0)--(450,0);
 \node[rotate=90,font=\rqFigTitle] at (-31,70) {Mean score};}
\newcommand{\RQxlabel}[2]{%
 \draw[line width=.55pt] ({(450/14)*(#1-.5)},0)--++(0,-3);
 \node[anchor=east,rotate=30,rqLabel] at ({(450/14)*(#1-.5)},-6) {#2};}
\newcommand{\RQtwobars}[9]{%
 \path[rqBar,fill=rqBar1] ({(450/14)*(#1-.5)-11.6},0) rectangle ++(11.6,{200*#7});
 \path[rqBar,fill=rqBar0] ({(450/14)*(#1-.5)},0) rectangle ++(11.6,{200*#8});
 \RQxlabel{#1}{#9}}
\newcommand{\RQlegend}[4]{%
 \path[rqBar,fill=rqBar#3] (#1,#2-3.5) rectangle ++(12,7);
 \node[rqLegend] at (#1+16,#2) {#4};}

\subsection{Experimental Setup}
\label{sec:settings}

\rqLead{Configurations and runs}
We evaluate 14 model--harness configurations across seven harnesses (Table~\ref{tab:frontier}). Each configuration attempts the same 20 workflows. We distinguish the 1017 and 1214 releases of DeepSeek V4.1 Flash and report each model with the harness used in its evaluation. Since the models and harnesses vary together, a difference between configurations can reflect either component.

\wyk{Each of the 14 configurations contributes 22 scored attempts, for a total of 308. We evaluate one attempt per workflow, except for scan calibration (K1), which has three observation conditions. At the deadline, we grade the files the agent has submitted.} For example, Claude Opus 5.5 submitted a multiplier circuit (Cp1) before timing out and scored 0.7170. DeepSeek V4.1 Flash 1214 timed out on phase estimation (Cp4) without submitting a circuit and scored zero.

\rqLead{Metrics}
\wyk{Each attempt yields a single score. For K1, we average the scores across the three conditions (Base, Uniform13, and Design13) to obtain a single workflow score.} Table~\ref{tab:frontier} reports three means on a $[0,1]$ scale. \textbf{Sim.} covers the seven modeling and algorithm synthesis workflows. \textbf{HW} covers the 13 hardware-oriented workflows. \textbf{Overall} ($R$) gives every workflow equal weight. For configuration $m$ with group means $S_m$ and $H_m$, this yields $ R_m=\frac{7S_m+13H_m}{20}$. We compute differences before rounding the reported scores.

\subsection{Main Results}
\label{sec:overall}

The 14 configurations achieve a mean Overall score of only \wyk{0.3109}. GPT-6.3 Astra with Codex ranks first (0.5869), followed by GPT-6.2 Astra (0.5337) and GPT-6.2 Sol (0.4803). Even the leading configuration exhibits substantial variation across scientific tasks, earning full credit on all four compilation workflows but ranking 13th on calibration from archived scans.

\begin{table}[!htb]
\centering
\caption{RealQ-Bench leaderboard (all 14 configurations).\textsuperscript{\textdagger} \wyk{Each configuration contributes 22 scored attempts, one for each of 19 workflows and three for K1.}
Sim.\ and HW report mean scores on 7 modeling and algorithm synthesis workflows and 13 hardware-oriented workflows, respectively. Overall ($R$) weights all 20 workflows equally. \wyk{Total and Mean report the estimated API cost for all 22 scored attempts and per scored attempt, respectively.}}
\label{tab:frontier}
\small\setlength{\tabcolsep}{4.9pt}\renewcommand{\arraystretch}{1.10}
\newcommand{\RQcost}[3]{\expandafter\def\csname rqCost#1\endcsname{#2&#3}}
\RQcost{C13}{90.87}{4.13}
\RQcost{C01}{180.33}{8.20}
\RQcost{C02}{27.82}{1.26}
\RQcost{C05}{330.41}{15.02}
\RQcost{C14}{309.83}{14.08}
\RQcost{C03}{\wyk{803.23}}{\wyk{36.51}}
\RQcost{C12}{31.26}{1.42}
\RQcost{C09}{106.74}{4.85}
\RQcost{C08}{168.45}{7.66}
\RQcost{C10}{\textbf{14.03}}{\textbf{0.64}}
\RQcost{C06}{147.12}{6.69}
\RQcost{C11}{71.63}{3.26}
\RQcost{C07}{388.51}{17.66}
\RQcost{T02}{34.05}{1.55}
\newcommand{\RQtabrow}[9]{%
 \textcolor{wbSlate}{\ifnum#1=5 \wyk{#1}\else\ifnum#1=6 \wyk{#1}\else#1\fi\fi} & \textcolor{wbSlate}{#2} & \RQnum{#1}{#3} & #4 & \ifnum#1=5 \wyk{#5}\else#5\fi &
 \ifnum#1=2\relax\textbf{#7}\else#7\fi & \ifnum#1=5 \wyk{#8}\else\RQnum{#1}{#8}\fi & \textcolor{wbBlue}{\bfseries\ifnum#1=5 \wyk{#6}\else#6\fi} &
 \csname rqCost#2\endcsname\\}
\resizebox{\linewidth}{!}{%
\begin{tabular}{rlllr rrr rr}
\toprule
\multicolumn{5}{l}{\textbf{Configuration}} &
\multicolumn{3}{c}{\textbf{All 20 workflows}} &
\multicolumn{2}{c}{\textbf{API cost (USD)}}\\
\cmidrule(lr){1-5}\cmidrule(lr){6-8}\cmidrule(lr){9-10}
Rank & ID & Model & Harness & Runs & Sim. & HW & \textbf{Overall} $\uparrow$ & Total & Mean $\downarrow$\\
\midrule
\rowcolor{wbPale}
\RQresultRows{\RQtabrow}
\bottomrule
\end{tabular}}\par\vspace{3pt}
\begin{minipage}{\linewidth}
\footnotesize\raggedright
\textsuperscript{\textdagger}\,This ranking covers only the model--harness configurations tested in this study. We invite the community to evaluate additional models on RealQ-Bench and share their results via the \href{https://realq-bench.mediaprogram.cn}{project website}.
\end{minipage}
\end{table}

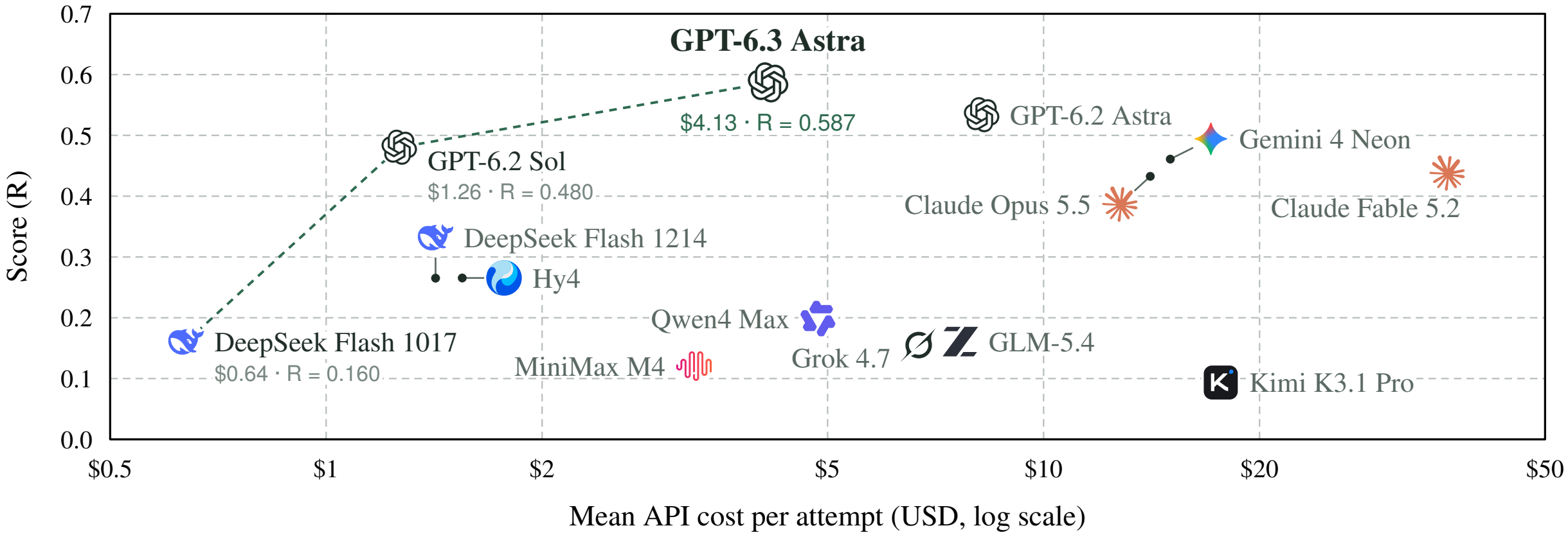
\begin{figure}[!htb]
\centering
\input{figures/fig_cost_score}
\caption{\textbf{Overall score and estimated API cost per attempt.} Each point represents one configuration in Table~\ref{tab:frontier}. The horizontal axis shows \wyk{mean cost per scored attempt in USD} on a logarithmic scale. The vertical axis shows $R$ over 20 workflows. The dashed line connects configurations that achieve a higher score than every less expensive configuration.}
\label{fig:rq-cost}
\end{figure}

\rqLead{Cost of improving the score}
Figure~\ref{fig:rq-cost} identifies three configurations on the cost--score frontier. DeepSeek V4.1 Flash 1017 has the lowest mean cost (\$0.64 per attempt). GPT-6.2 Sol reaches 0.4803 at \$1.26, and GPT-6.3 Astra reaches 0.5869 at \$4.13. The latter also costs about half as much per attempt as the runner-up, GPT-6.2 Astra (\$8.20). We estimate API costs from token usage and prices recorded on December 17--18, 2026. For six MiniMax timeouts, we estimate usage from the number of steps.

\RQfinding{1}{Two workflows account for 92.7\% of the gap between the two leading configurations.}
The Astra models tie on 11 of the 20 workflows. Their largest difference occurs in cyclic code design (Q3), where a single pair of check patterns must work across three code sizes. GPT-6.3 Astra scores 1.0000 and GPT-6.2 Astra scores 0.2653. On phase estimation across four heavy-hex layouts (Cp4), their scores are 1.0000 and 0.7500. Together, Q3 and Cp4 contribute 0.0492 of the 0.0531 overall difference. Across the other 18 workflows, the two models average 0.5410 and 0.5366.

\subsection{Fine-Grained Analysis}
\label{sec:fine-grained}

\begin{figure}[!htb]
\centering
\definecolor{qbGem}{HTML}{3F5C85}
\definecolor{qbQwen}{HTML}{997694}
\definecolor{qbDeep}{HTML}{537F80}
\definecolor{qbGLM}{HTML}{AF7452}
\definecolor{qbKimi}{HTML}{766B99}
\newcommand{\QBset}[3]{\expandafter\def\csname qbenchval:#1:#2\endcsname{#3}}
\newcommand{\QBvalue}[2]{\csname qbenchval:#1:#2\endcsname}
\QBset{C13}{modeling}{0.6192611}\QBset{C13}{synthesis}{0.3762952}\QBset{C13}{compilation}{1.0000000}\QBset{C13}{qec}{0.7567202}\QBset{C13}{control}{1.0000000}\QBset{C13}{device}{0.1981957}\QBset{C13}{calibration}{0.1332900}
\QBset{C01}{modeling}{0.6192611}\QBset{C01}{synthesis}{0.3869973}\QBset{C01}{compilation}{0.9375000}\QBset{C01}{qec}{0.5098754}\QBset{C01}{control}{1.0000000}\QBset{C01}{device}{0.2195453}\QBset{C01}{calibration}{0.0492645}
\QBset{C02}{modeling}{0.6192611}\QBset{C02}{synthesis}{0.3711081}\QBset{C02}{compilation}{0.8750000}\QBset{C02}{qec}{0.2020936}\QBset{C02}{control}{1.0000000}\QBset{C02}{device}{0.2388636}\QBset{C02}{calibration}{0.0959696}
\QBset{C05}{modeling}{0.6529522}\QBset{C05}{synthesis}{0.0531908}\QBset{C05}{compilation}{0.8125000}\QBset{C05}{qec}{0.4884079}\QBset{C05}{control}{1.0000000}\QBset{C05}{device}{0.1555556}\QBset{C05}{calibration}{0.1328145}
\QBset{C14}{modeling}{0.6616963}\QBset{C14}{synthesis}{0.1435812}\QBset{C14}{compilation}{0.5542533}\QBset{C14}{qec}{0.7783035}\QBset{C14}{control}{0.1200000}\QBset{C14}{device}{0.1986477}\QBset{C14}{calibration}{0.1532715}
\QBset{C03}{modeling}{0.6529522}\QBset{C03}{synthesis}{0.1830996}\QBset{C03}{compilation}{0.4810297}\QBset{C03}{qec}{0.7567202}\QBset{C03}{control}{0.1200000}\QBset{C03}{device}{0.2392843}\QBset{C03}{calibration}{0.2827783}
\QBset{C12}{modeling}{0.5175851}\QBset{C12}{synthesis}{0.1250139}\QBset{C12}{compilation}{0.3682494}\QBset{C12}{qec}{0.1662730}\QBset{C12}{control}{0.1200000}\QBset{C12}{device}{0.2072757}\QBset{C12}{calibration}{0.0717703}
\QBset{C09}{modeling}{0.5042721}\QBset{C09}{synthesis}{0.1148278}\QBset{C09}{compilation}{0.0986353}\QBset{C09}{qec}{0.0976579}\QBset{C09}{control}{0.1200000}\QBset{C09}{device}{0.2055556}\QBset{C09}{calibration}{0.0937002}
\QBset{C08}{modeling}{0.5549471}\QBset{C08}{synthesis}{0.0234468}\QBset{C08}{compilation}{0.0000000}\QBset{C08}{qec}{0.0900366}\QBset{C08}{control}{0.1200000}\QBset{C08}{device}{0.1611111}\QBset{C08}{calibration}{0.0259171}
\QBset{C10}{modeling}{0.4830310}\QBset{C10}{synthesis}{0.0949663}\QBset{C10}{compilation}{0.0056906}\QBset{C10}{qec}{0.0887597}\QBset{C10}{control}{0.1200000}\QBset{C10}{device}{0.1333333}\QBset{C10}{calibration}{0.0901116}
\QBset{C06}{modeling}{0.5279959}\QBset{C06}{synthesis}{0.0234468}\QBset{C06}{compilation}{0.0595490}\QBset{C06}{qec}{0.0734252}\QBset{C06}{control}{0.0000000}\QBset{C06}{device}{0.1000000}\QBset{C06}{calibration}{0.0841308}
\QBset{C11}{modeling}{0.3279959}\QBset{C11}{synthesis}{0.0239263}\QBset{C11}{compilation}{0.0515476}\QBset{C11}{qec}{0.1030389}\QBset{C11}{control}{0.1200000}\QBset{C11}{device}{0.0555556}\QBset{C11}{calibration}{0.1116427}
\QBset{C07}{modeling}{0.3388861}\QBset{C07}{synthesis}{0.0234757}\QBset{C07}{compilation}{0.0008028}\QBset{C07}{qec}{0.0538222}\QBset{C07}{control}{0.1200000}\QBset{C07}{device}{0.0000000}\QBset{C07}{calibration}{0.0789474}
\QBset{T02}{modeling}{0.6529522}\QBset{T02}{synthesis}{0.1310047}\QBset{T02}{compilation}{0.0857487}\QBset{T02}{qec}{0.0850350}\QBset{T02}{control}{1.0000000}\QBset{T02}{device}{0.1976505}\QBset{T02}{calibration}{0.0562201}
\QBset{avg}{modeling}{0.5523607}\QBset{avg}{synthesis}{0.1481700}\QBset{avg}{compilation}{0.3807505}\QBset{avg}{qec}{0.3035835}\QBset{avg}{control}{0.4257143}\QBset{avg}{device}{0.1650410}\QBset{avg}{calibration}{0.1042735}

\newcommand{\QBprofile}[1]{%
 (90:{59*\QBvalue{#1}{modeling}})--(38.571:{59*\QBvalue{#1}{synthesis}})
 --(-12.857:{59*\QBvalue{#1}{compilation}})--(-64.286:{59*\QBvalue{#1}{qec}})
 --(-115.714:{59*\QBvalue{#1}{control}})--(-167.143:{59*\QBvalue{#1}{device}})
 --(141.429:{59*\QBvalue{#1}{calibration}})--cycle}
\newcommand{\QBtrace}[2]{%
 \draw[draw=#2,fill=#2,fill opacity=.14,line width=1.25pt] \QBprofile{#1};
 \foreach \ang/\met in {90/modeling,38.571/synthesis,-12.857/compilation,-64.286/qec,-115.714/control,-167.143/device,141.429/calibration}
   \fill[#2] (\ang:{59*\QBvalue{#1}{\met}}) circle (1.52pt);}
\newcommand{\QBpanel}[4]{%
 \begin{scope}[shift={(#1,#2)}]
  \foreach \idx/\lab in {0/Modeling,1/Synthesis,2/Compilation,3/QEC,4/Control,5/Inference,6/Calibration}{
   \pgfmathsetmacro{\ang}{90-\idx*360/7}
   \pgfmathsetmacro{\rot}{\ang-90+ifthenelse(\idx>1 && \idx<6,180,0)}
   \path[draw=white,fill=wbSlate!8,line width=1.1pt] (\ang-25.714:77) arc ({\ang-25.714}:{\ang+25.714}:77)--(\ang+25.714:65) arc ({\ang+25.714}:{\ang-25.714}:65)--cycle;
   \node[rotate=\rot,font=\rqFigSmall] at (\ang:70.9) {\lab};
   \draw[wbLine,line width=.4pt] (0,0)--(\ang:59);}
  \foreach \rr in {14.75,29.5,44.25,59}\draw[wbLine,line width=.4pt] (0,0) circle (\rr pt);
  \draw[wbLine,line width=.42pt] (0,0) circle (77pt);
  #4
  \draw[wbInk,dash pattern=on 2pt off 1.4pt,line width=.95pt] \QBprofile{avg};
  \node[font=\rqFigFont] at (0,-88) {#3};
 \end{scope}}
\resizebox{.963\linewidth}{!}{%
\begin{tikzpicture}[wplot]
\QBpanel{0}{0}{(a) Ranks 1--3}{\QBtrace{C13}{qbGem}\QBtrace{C01}{qbGLM}\QBtrace{C02}{qbDeep}}
\QBpanel{176}{0}{(b) Ranks 4--6}{\QBtrace{C05}{qbGem}\QBtrace{C03}{qbGLM}\QBtrace{C14}{qbDeep}}
\QBpanel{0}{-179}{(c) Ranks 7--10}{\QBtrace{T02}{qbGem}\QBtrace{C12}{qbQwen}\QBtrace{C09}{qbGLM}\QBtrace{C08}{qbDeep}}
\QBpanel{176}{-179}{(d) Ranks 11--14}{\QBtrace{C10}{qbGem}\QBtrace{C06}{qbDeep}\QBtrace{C11}{qbKimi}\QBtrace{C07}{qbGLM}}
\begin{scope}[shift={(264,-83)}]
 \draw[wbLine,line width=.55pt] (0,150) rectangle (132,-160);
 \node[anchor=west,font=\rqFigFont\bfseries] at (8,138) {Model};
 \draw[wbLine,line width=.45pt] (8,80)--(124,80);
 \draw[wbLine,line width=.45pt] (8,26)--(124,26);
 \draw[wbLine,line width=.45pt] (8,-44)--(124,-44);
 \foreach \yy/\col/\n in {123/qbGem/GPT-6.3 Astra,107/qbGLM/GPT-6.2 Astra,91/qbDeep/GPT-6.2 Sol,69/qbGem/Gemini 4 Neon,53/qbGLM/Claude Fable 5.2,37/qbDeep/Claude Opus 5.5,15/qbGem/Hy4,-1/qbQwen/DeepSeek V4.1 Flash 1214,-17/qbGLM/Qwen4 Max,-33/qbDeep/GLM-5.4,-55/qbGem/DeepSeek V4.1 Flash 1017,-71/qbDeep/Grok 4.7,-87/qbKimi/MiniMax M4,-103/qbGLM/Kimi K3.1 Pro}{
  \draw[\col,line width=1.3pt] (8,\yy)--(24,\yy);
  \fill[\col] (16,\yy) circle (1.6pt);
  \node[wsmall,anchor=west] at (29,\yy) {\n};}
 \draw[wbInk,dashed,line width=.95pt] (8,-119)--(24,-119);
 \node[wsmall,anchor=west] at (29,-119) {14-system mean};
 \draw[wbLine,line width=.45pt] (8,-130)--(124,-130);
 \node[anchor=west,wsmall] at (8,-140) {Rings at 0.25, 0.50,};
 \node[anchor=west,wsmall] at (8,-150) {0.75, and 1.00};
\end{scope}
\end{tikzpicture}}
\caption{\textbf{Mean scores by scientific task group.} Panels group configurations by Overall rank in Table~\ref{tab:frontier}. Each spoke averages the workflows in one group. Calibration combines adaptive gate calibration (B1) and archived scan calibration (K1). The dashed profile shows the mean across all 14 configurations.}
\label{fig:task-dimensions}
\end{figure}
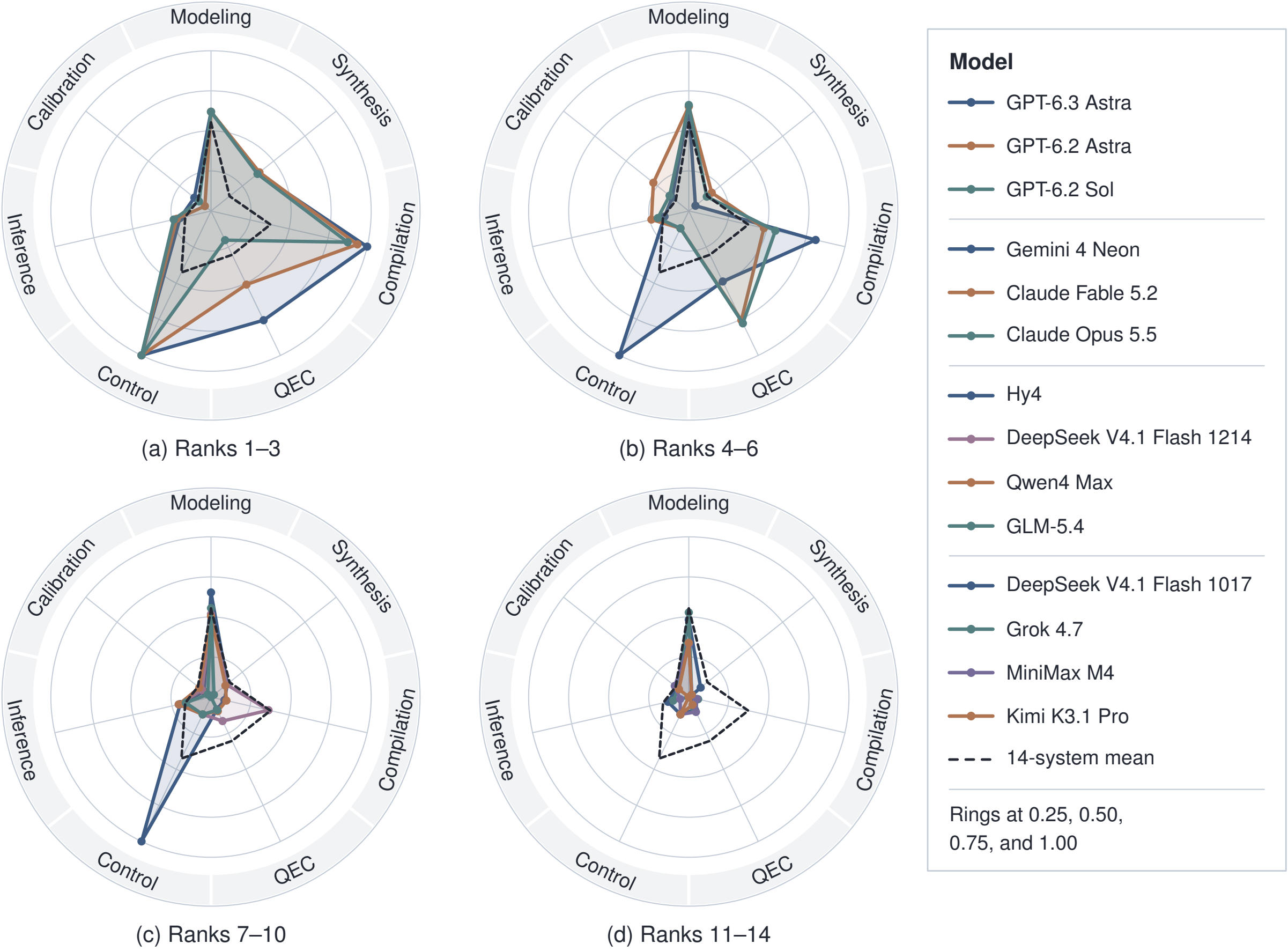

\rqLead{Variation across tasks}
Figure~\ref{fig:task-dimensions} combines the two calibration families into one group for comparison. Modeling has the highest mean score (0.5524), followed by instrument control (0.4257), compilation (\wyk{0.3808}), and error correction (\wyk{0.3036}). Mean scores fall to \wyk{0.1650} for measurement inference, 0.1482 for synthesis, and 0.1043 for calibration. \wyk{Claude Fable 5.2 has the highest observed mean on measurement inference (0.2393), narrowly ahead of GPT-6.2 Sol (0.2389). It also leads calibration (0.2828), largely through its performance on the digital twin (B1, 0.4164).}

\wyk{Claude Opus 5.5 leads error correction (0.7783), followed by GPT-6.3 Astra and Claude Fable 5.2, tied at 0.7567. All three score} 1.0000 on logical readout (Q2) and cyclic code design (Q3). The difference comes entirely from choosing a parity-check layout that remains effective under changing error patterns (Q1).

\RQfinding{2}{The strongest configuration in compilation ranks thirteenth on calibration from archived scans.}
GPT-6.3 Astra scores 1.0000 on each of the four compilation workflows but only 0.0470 on K1. MiniMax M4, thirteenth overall, leads K1 with 0.2233. The distinction is consequential for a laboratory choosing an agent. A compiler can check a proposed circuit against a known target, whereas a calibration agent must infer the target setting from a noisy response curve.

\subsection{Simulation and Hardware Results}
\label{sec:stress-test}

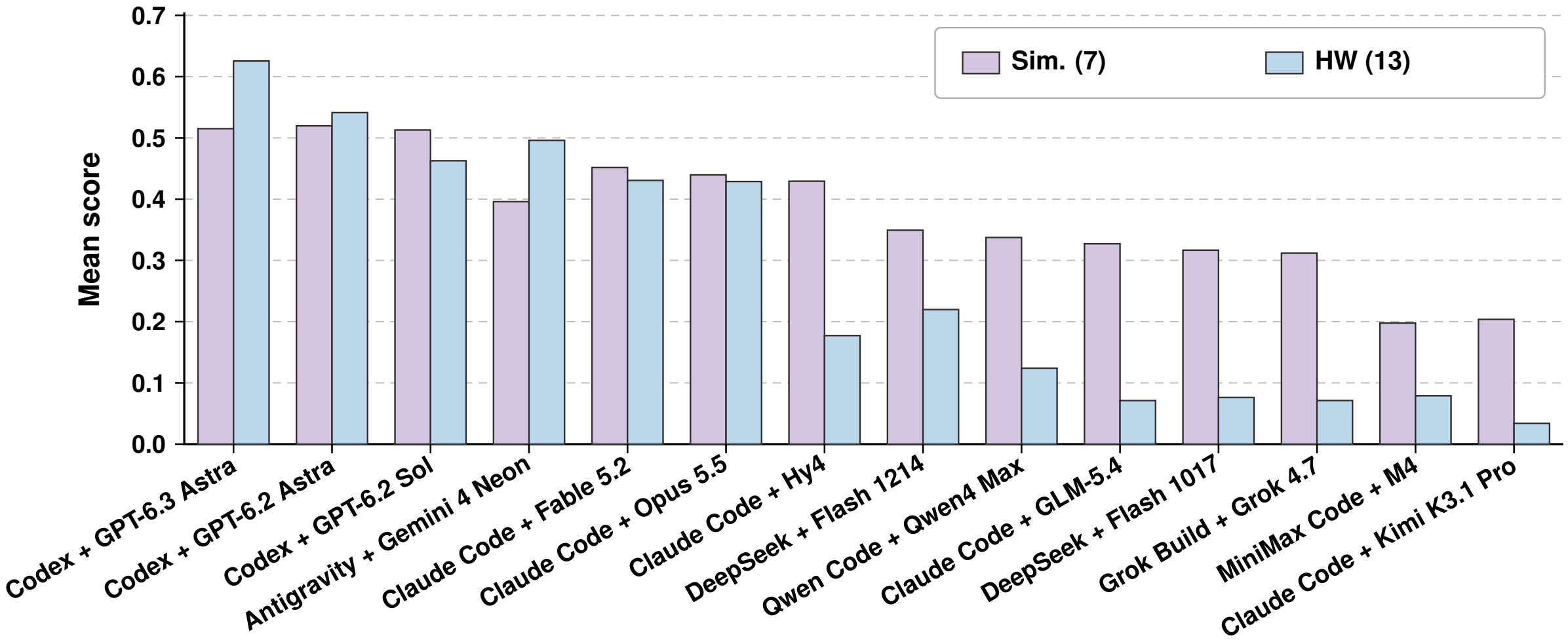
\begin{figure}[!htb]
\centering
\resizebox{.95\linewidth}{!}{%
\begin{tikzpicture}[rqCanvas]
\RQaxes
\RQresultRows{\RQtwobars}
\draw[fill=white,draw=black!32,rounded corners=1.8pt,line width=.5pt] (245,113) rectangle (444,136);
\RQlegend{254}{124.5}{1}{Sim. (7)}
\RQlegend{353}{124.5}{0}{HW (13)}
\end{tikzpicture}}
\caption{\textbf{Performance on Modeling and Synthesis vs. Hardware-Oriented Workflows.} Paired bars reproduce the two group means in Table~\ref{tab:frontier}, ordered by decreasing Overall score. Sim.\ covers seven modeling and synthesis workflows. HW covers 13 hardware-oriented workflows, including offline design, archived measurements, and interaction with a digital twin.}
\label{fig:rq-groups}
\end{figure}

\rqLead{Sensitivity to the task mix}
Two modeling workflows, M36 and M38, account for 68.4\% of the sum of Sim.\ workflow scores. Across configurations, they average 0.9083. The other five Sim.\ workflows average 0.1675, below the HW mean. This sensitivity limits what the group comparison can establish. The two groups involve different scientific objectives (Table~\ref{tab:dataset-overview}), so their difference cannot isolate the effect of running an experiment on a physical processor.

Task composition also affects the relative standing of individual configurations. GPT-6.2 Sol leads Gemini 4 Neon on Sim.\ (0.5129 versus 0.3959). Gemini leads on HW (0.4960 versus 0.4627), with a particularly large advantage on Q2 (1.0000 versus 0.0888). Across all 20 equally weighted workflows, Sol finishes 0.0193 ahead.

\RQfinding{3}{The mean Sim.\ score exceeds the mean HW score, but the two highest-ranked configurations show the opposite pattern.}
Across the 14 configurations, Sim.\ averages 0.3791 and HW averages \wyk{0.2741} (Figure~\ref{fig:rq-groups}). Only GPT-6.3 Astra, GPT-6.2 Astra, and Gemini 4 Neon score higher on HW. All three score 1.0000 on the first three compilation tasks, logical readout, and instrument control. GPT-6.2 Astra leads on Sim.\ by 0.0046, while GPT-6.3 Astra leads on HW by 0.0842.

\subsection{Expert Rankings and Agreement with Automatic Evaluation}
\label{sec:expert-rating}

\rqLead{Expert assessment}
We compare the automatic scores of submitted solutions with expert judgments of how agents reached them. Experts rated physical rigor, solution strategy, and engineering robustness on a scale from 1 to 3. We average the three ratings, combine reviews of the same trajectory, and then average over trials within each workflow and over reviewed workflows within each configuration. For K1, reviewers assessed only the Uniform13 condition.

\rqLead{Coverage}
\wyk{Experts provided 130 assessments of 94 trajectories across seven workflows.} Each configuration has reviews for five to seven workflows. Table~\ref{tab:expert-assessment} reports the expert mean alongside automatic ranks for all 20 workflows (\textbf{All 20}) and for the four workflows reviewed for every configuration (\textbf{Shared 4}).

\begin{table}[!htb]
\centering
\caption{Expert ranking of all 14 configurations. Automatic ranks cover all 20 workflows (All 20) or the four reviewed for every configuration (Shared 4). $\Delta$ is the All 20 rank minus the expert rank. Positive values indicate a rise.}
\label{tab:expert-assessment}
\small\setlength{\tabcolsep}{3pt}\renewcommand{\arraystretch}{1.13}
\begin{tabular*}{\linewidth}{@{\extracolsep{\fill}}rllrrrrrr@{}}
\toprule
& & & \multicolumn{2}{c}{\textbf{Reviewed}} & \multicolumn{1}{c}{\textbf{Expert}} & \multicolumn{2}{c}{\textbf{Auto rank}} & \\
\cmidrule(lr){4-5}\cmidrule(lr){6-6}\cmidrule(lr){7-8}
\textbf{Rank} & \textbf{ID} & \textbf{Model} & \textbf{Tasks} & \textbf{Trials} & \textbf{Mean} & \textbf{All 20} & \textbf{Shared 4} & $\boldsymbol{\Delta}$\\
\midrule
\RQexpertRows{\RQreviewrow}
\bottomrule
\end{tabular*}
\end{table}

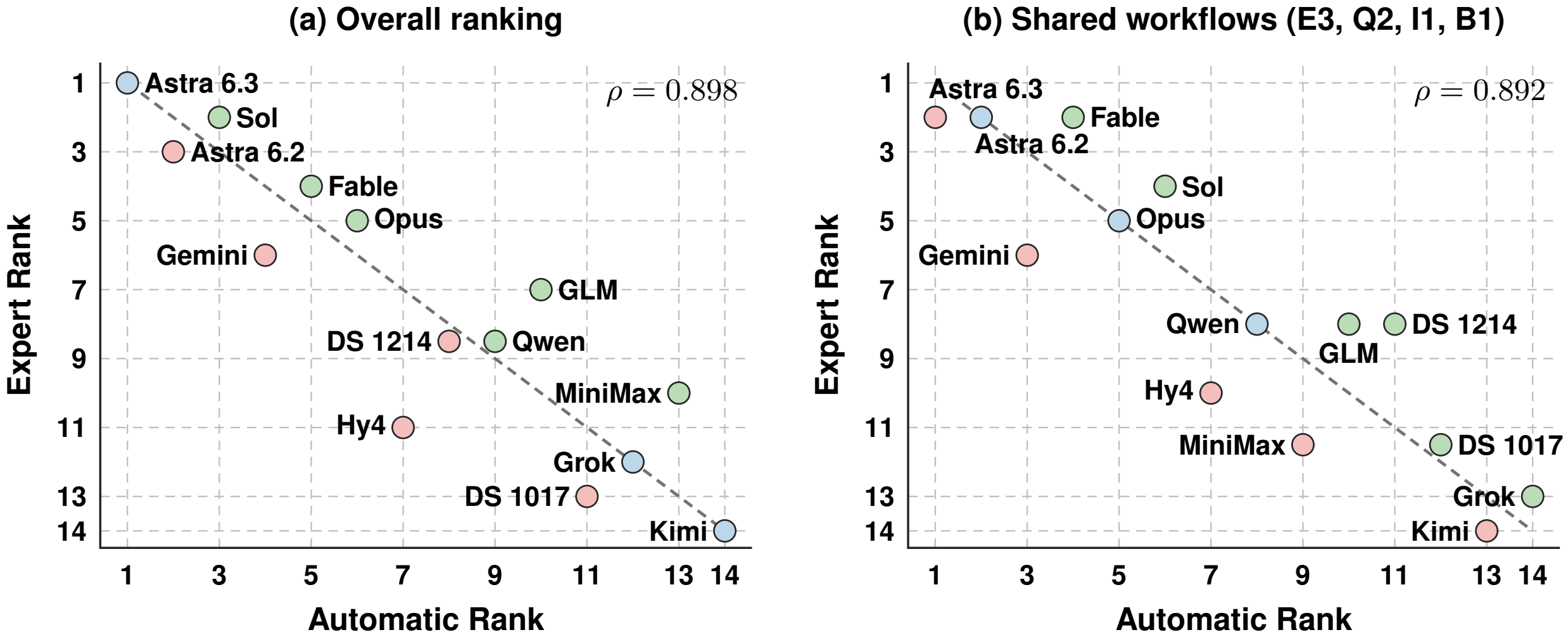
\begin{figure}[!htb]
\centering
\resizebox{.99\linewidth}{!}{%
\begin{tikzpicture}[rqCanvas]
\newcommand{\rqRankAxes}[2]{%
 \node[font=\rqFigTitle] at (96,155) {#1};
 \foreach \k in {1,3,5,7,9,11,13,14}{
 \draw[rqGrid] ({8+13.53846*(\k-1)},0)--++(0,143);
 \draw[rqGrid] (0,{137-10.15385*(\k-1)})--++(192,0);
 \node[rqLabel,anchor=east] at (-4,{137-10.15385*(\k-1)}) {\k};
 \node[rqLabel] at ({8+13.53846*(\k-1)},-8) {\k};}
 \draw[black!85,line width=.65pt] (0,143)--(0,0)--(192,0);
 \draw[black!55,densely dashed,line width=.9pt] (8,137)--(184,5);
 \node[font=\rqFigTitle,rotate=90] at (-23,71.5) {Expert Rank};
 \node[font=\rqFigTitle] at (96,-21) {Automatic Rank};
 \node[anchor=east,font=\rqFigTitle] at (188,134) {$\rho=#2$};}
\newcommand{\rqRankPoint}[5]{%
 \path[draw=black!85,line width=.5pt,fill=#4] ({8+13.53846*(#1-1)},{137-10.15385*(#2-1)}) circle (3.2pt);
 \node[rqLabel,anchor=#3,inner xsep=5pt] at ({8+13.53846*(#1-1)},{137-10.15385*(#2-1)}) {#5};}
\rqRankAxes{(a) Overall ranking}{0.898}
\rqRankPoint{1}{1}{west}{rqBar0}{Astra~6.3}
\rqRankPoint{3}{2}{west}{rqBar2}{Sol}
\rqRankPoint{2}{3}{west}{rqBar4}{Astra~6.2}
\rqRankPoint{5}{4}{west}{rqBar2}{Fable}
\rqRankPoint{6}{5}{west}{rqBar2}{Opus}
\rqRankPoint{4}{6}{east}{rqBar4}{Gemini}
\rqRankPoint{10}{7}{west}{rqBar2}{GLM}
\rqRankPoint{8}{8.5}{east}{rqBar4}{DS 1214}
\rqRankPoint{9}{8.5}{west}{rqBar2}{Qwen}
\rqRankPoint{13}{10}{east}{rqBar2}{MiniMax}
\rqRankPoint{7}{11}{east}{rqBar4}{Hy4}
\rqRankPoint{12}{12}{east}{rqBar0}{Grok}
\rqRankPoint{11}{13}{east}{rqBar4}{DS 1017}
\rqRankPoint{14}{14}{east}{rqBar0}{Kimi}
\begin{scope}[xshift=238pt]
\rqRankAxes{(b) Shared workflows (E3, Q2, I1, B1)}{0.892}
\rqRankPoint{1}{2}{south west,yshift=5.6pt,xshift=-7pt}{rqBar4}{Astra~6.3}
\rqRankPoint{2}{2}{north west,yshift=-5pt,xshift=-7pt}{rqBar0}{Astra~6.2}
\rqRankPoint{4}{2}{west}{rqBar2}{Fable}
\rqRankPoint{6}{4}{west}{rqBar2}{Sol}
\rqRankPoint{5}{5}{west}{rqBar0}{Opus}
\rqRankPoint{3}{6}{east}{rqBar4}{Gemini}
\rqRankPoint{8}{8}{east}{rqBar0}{Qwen}
\rqRankPoint{10}{8}{north,yshift=-5.6pt}{rqBar2}{GLM}
\rqRankPoint{11}{8}{west}{rqBar2}{DS 1214}
\rqRankPoint{7}{10}{east}{rqBar4}{Hy4}
\rqRankPoint{9}{11.5}{east}{rqBar4}{MiniMax}
\rqRankPoint{12}{11.5}{west}{rqBar2}{DS 1017}
\rqRankPoint{14}{13}{east}{rqBar2}{Grok}
\rqRankPoint{13}{14}{east}{rqBar4}{Kimi}
\end{scope}
\end{tikzpicture}}
\caption{\textbf{Expert and automatic ranks for the 14 configurations.} (a) Expert ranks from the available reviews versus automatic ranks on All 20. (b) Both rankings restricted to Shared 4 (E3, Q2, I1, B1). Blue denotes equal ranks, green a higher expert rank, and red a lower expert rank. Ties receive their average rank. DS denotes DeepSeek V4.1 Flash.}
\label{fig:rq-agreement}
\end{figure}

\RQfinding{4}{Experts and automatic evaluation agree on the top configuration and on \wyk{78 of 91} pairwise comparisons.}
GPT-6.3 Astra leads with an expert mean of 2.952 and an Overall score of 0.5869. The two rankings reverse \wyk{12 pairs}. Experts tie DeepSeek V4.1 Flash 1214 and Qwen4 Max at 2.143, accounting for the remaining pair. Spearman's rank correlation~\citep{qlspearman1904} is $\rho=\wyk{0.898}$ (Figure~\ref{fig:rq-agreement}a). The largest shift is for Hy4, which moves from seventh on All 20 to eleventh in the expert ranking.

\rqLead{Agreement on common workflows}
We recompute both rankings using only E3, Q2, I1, and B1, the four workflows with complete expert coverage. The correlation remains high ($\rho=0.892$, Figure~\ref{fig:rq-agreement}b). \wyk{GPT-6.3 Astra, GPT-6.2 Astra, and Claude Fable 5.2 all receive the maximum expert score on the four shared workflows and share rank 2. Their automatic means are 0.6035, 0.5706, and 0.4261, respectively.}

\RQfinding{5}{Experts rank GPT-6.2 Sol above GPT-6.2 Astra because of their difference on K1.}
Sol and Astra receive identical mean expert scores on five of their seven reviewed workflows. Experts favor Astra on Q2 (3.00 versus 2.33) and Sol on the Uniform13 scans in K1 (3.00 versus 2.00). The larger difference on K1 puts Sol second and Astra third in the expert ranking.

\subsection{Case Studies}
\label{sec:cases}

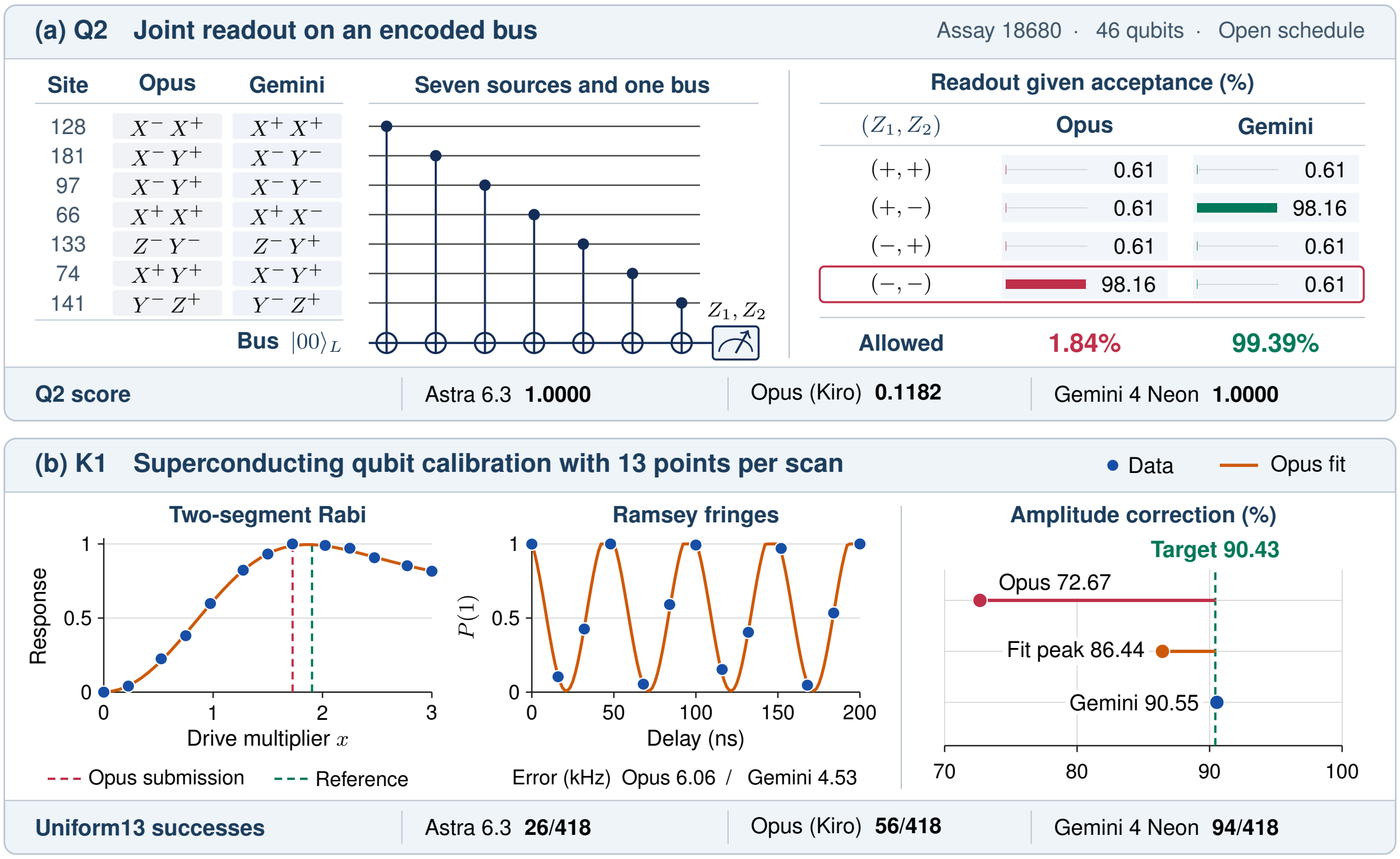
\begin{figure}[!t]
\centering
\resizebox{.99\linewidth}{!}{%
\begin{tikzpicture}[x=1pt,y=1pt,inner sep=0pt,outer sep=0pt,
 font=\fontfamily{phv}\fontsize{8.55}{9.5}\selectfont,text=black,
 csTitle/.style={font=\fontfamily{phv}\bfseries\fontsize{10.1}{11.2}\selectfont},
 csH/.style={font=\fontfamily{phv}\bfseries\fontsize{8.8}{9.7}\selectfont},
 csN/.style={font=\fontfamily{phv}\fontsize{8.0}{8.9}\selectfont},
 csAxis/.style={draw=black!88,line width=.55pt},
 csGrid/.style={draw=black!18,line width=.34pt},
 csSep/.style={draw=csRule,line width=.5pt}]
\definecolor{csNavy}{HTML}{142D58}
\definecolor{csDot}{HTML}{174FA6}
\definecolor{csGood}{HTML}{007859}
\definecolor{csBad}{HTML}{BF2F49}
\definecolor{csFit}{HTML}{CD5A0B}
\definecolor{csPale}{HTML}{EFF4F9}
\definecolor{csRule}{HTML}{B9C5D1}
\definecolor{csHead}{HTML}{1C3D5D}
\definecolor{csQuiet}{HTML}{40576B}
\tikzset{csTitle/.append style={text=csHead},csH/.append style={text=csHead}}
\def\csCard#1{%
 \begin{scope}[yshift=#1pt]
 \path[rounded corners=4.6pt,fill=csPale,draw=csRule,line width=.62pt]
  (-12,-8.5) rectangle (534,154.5);
 \fill[white] (-11.66,12.5) rectangle (533.66,133.5);
 \draw[csRule,line width=.44pt] (-12,12.5)--(534,12.5) (-12,133.5)--(534,133.5);
 \foreach \x in {144,272,391}
  \draw[csRule,line width=.44pt] (\x,-4.5)--(\x,8.5);
 \end{scope}}
\csCard{170}
\csCard{0}
\def\csResults#1#2#3#4#5{%
 \node[csH,anchor=west] at (0,#1) {#2};
 \foreach \x/\m/\r in {153/Astra 6.3/{#3},281/Opus (Kiro)/{#4},400/Gemini 4 Neon/{#5}}
  \node[anchor=west] at (\x,#1) {\m\hspace{5pt}\textbf{\r}};}
\begin{scope}[yshift=6pt]
\node[csTitle,anchor=west] at (0,308) {(a) Q2\quad Joint readout on an encoded bus};
\node[anchor=east,text=csQuiet] at (522,308) {Assay 18680\enspace $\cdot$ \enspace 46 qubits\enspace $\cdot$ \enspace Open schedule};
\foreach \x/\lab in {13/Site,52/Opus,99/Gemini,207/Seven sources and one bus}
 \node[csH] at (\x,287.5) {\lab};
\draw[csRule,line width=.47pt] (0,280)--(121,280) (131,280)--(284,280);
\def\casePauli#1#2{#1^{#2}}
\foreach \j/\site/\a/\b/\c/\d in {0/128/X-/X+/X+/X+,1/181/X-/Y+/X-/Y-,2/97/X-/Y+/X-/Y-,3/66/X+/X+/X+/X-,4/133/Z-/Y-/Z-/Y+,5/74/X+/Y+/X-/Y+,6/141/Y-/Z+/Y-/Z+}{
 \pgfmathsetmacro{\yy}{271-11.55*\j}
 \pgfmathsetmacro{\xx}{138+19.3*\j}
 \node[text=csQuiet] at (13,\yy) {\site};
 \fill[csNavy!6,rounded corners=1.1pt] (30.5,\yy-5.05) rectangle (73.5,\yy+5.05);
 \fill[csDot!7,rounded corners=1.1pt] (77.5,\yy-5.05) rectangle (120.5,\yy+5.05);
 \node at (52,\yy) {$\expandafter\casePauli\a\,\expandafter\casePauli\b$};
 \node at (99,\yy) {$\expandafter\casePauli\c\,\expandafter\casePauli\d$};
 \draw[black!75,line width=.54pt] (131,\yy)--(261,\yy);
 \draw[csNavy,line width=.82pt] (\xx,\yy)--(\xx,186);
 \fill[csNavy] (\xx,\yy) circle (2.25pt);}
\draw[csRule,line width=.4pt] (0,195)--(121,195);
\node[csH,anchor=east] at (121,186) {Bus\enspace $|00\rangle_L$};
\draw[csNavy,line width=.85pt] (131,186)--(266,186);
\foreach \j in {0,...,6}{
 \pgfmathsetmacro{\xx}{138+19.3*\j}
 \draw[csNavy,fill=white,line width=.85pt] (\xx,186) circle (3.95pt);
 \draw[csNavy,line width=.85pt] (\xx,182.05)--(\xx,189.95) (\xx-3.95,186)--(\xx+3.95,186);}
\draw[csNavy,fill=csPale,rounded corners=1.3pt,line width=.78pt] (266,179.5) rectangle (284,192.5);
\draw[csNavy,line width=.65pt] (268.5,182.5) arc (180:0:6.5 and 5);
\draw[csNavy,line width=.82pt,->] (275,182)--(280,191);
\node[csN] at (275.5,198.3) {$Z_1,Z_2$};
\draw[csSep] (296,180)--(296,293);
\node[csH] at (415,287.5) {Readout given acceptance (\%)};
\draw[csRule,line width=.47pt] (308,280)--(522,280);
\foreach \x/\lab in {340/{$(Z_1,Z_2)$},412/Opus,487/Gemini}
 \node[csH] at (\x,271) {\lab};
\draw[csRule,line width=.4pt] (308,263.5)--(522,263.5);
\foreach \y/\pair/\oo/\gg in {254/{+,+}/0.61/0.61,239/{+,-}/0.61/98.16,224/{-,+}/0.61/0.61,209/{-,-}/98.16/0.61}{
 \node at (340,\y) {$(\pair)$};
 \foreach \x/\n/\clr in {412/\oo/csBad,487/\gg/csGood}{
  \fill[csPale!82] (\x-32.5,\y-5.65) rectangle (\x+32.5,\y+5.65);
  \draw[black!18,line width=.35pt] (\x-31,\y)--(\x+1,\y);
  \fill[\clr] (\x-31,\y-1.8) rectangle ++({.32*\n},3.6);
  \node[anchor=east] at (\x+28,\y) {\n};}}
\draw[csBad,rounded corners=1.8pt,line width=.79pt] (308,202) rectangle (521.5,216);
\draw[csRule,line width=.45pt] (308,196)--(522,196);
\node[csH] at (340,186) {Allowed};
\node[csTitle,text=csBad] at (412,186) {1.84\%};
\node[csTitle,text=csGood] at (487,186) {99.39\%};
\csResults{166}{Q2 score}{1.0000}{0.1182}{1.0000}
\end{scope}
\node[csTitle,anchor=west] at (0,144) {(b) K1\quad Superconducting qubit calibration with 13 points per scan};
\fill[csDot] (423,144) circle (2.15pt);
\node[anchor=west] at (429,144) {Data};
\draw[csFit,line width=1.25pt] (465,144)--(480,144);
\node[anchor=west] at (485,144) {Opus fit};
\def\caseScan#1#2#3#4{%
 \node[csH] at (55.5,60.4) {#1};
 \foreach \v/\y in {0/0,0.5/25.5,1/51}{
  \draw[csGrid] (0,\y)--(111,\y);
  \draw[csAxis] (0,\y)--(-2,\y);
  \node[csN,anchor=east] at (-4,\y) {\v};}
 \draw[csAxis] (0,53)--(0,0)--(111,0);
 \foreach \x/\v in {#2}{
  \draw[csAxis] (\x,0)--++(0,-2);
  \node[csN] at (\x,-7) {\v};}
 \node at (55.5,-16.5) {#3};
 \node[rotate=90] at (-21.5,26) {#4};}
\begin{scope}[shift={(27,55)},xscale=1.16,yscale=1.14]
\caseScan{Two-segment Rabi}{0/0,37/1,74/2,111/3}{Drive multiplier $x$}{Response}
\draw[csGood,densely dashed,line width=.88pt] (70.46,0)--(70.46,52);
\draw[csBad,densely dashed,line width=.88pt] (63.89,0)--(63.89,52);
\draw[csFit,line width=1.18pt,line join=round] plot coordinates {
(0.00,0.08)(2.52,0.28)(5.05,0.86)(7.57,1.82)(10.09,3.14)(12.61,4.81)(15.14,6.79)
(17.66,9.05)(20.18,11.56)(22.70,14.29)(25.23,17.17)(27.75,20.17)(30.27,23.24)(32.80,26.32)
(35.32,29.37)(37.84,32.33)(40.36,35.17)(42.89,37.84)(45.41,40.30)(47.93,42.53)(50.45,44.50)
(52.98,46.19)(55.50,47.61)(58.02,48.76)(60.55,49.63)(63.07,50.25)(65.59,50.62)(68.11,50.79)
(70.64,50.76)(73.16,50.57)(75.68,50.24)(78.20,49.80)(80.73,49.27)(83.25,48.68)(85.77,48.04)
(88.30,47.37)(90.82,46.69)(93.34,46.00)(95.86,45.32)(98.39,44.65)(100.91,44.01)(103.43,43.38)
(105.95,42.79)(108.48,42.22)(111.00,41.69)};
\foreach \x/\y in {0.00/0.00,8.33/2.09,19.43/11.47,27.75/19.43,36.07/30.50,47.17/41.97,55.50/47.53,63.83/51.00,74.92/50.49,83.25/49.52,91.58/46.26,102.67/43.50,111.00/41.62}
 \filldraw[draw=white,line width=.52pt,fill=csDot] (\x,\y) circle (2.12pt);
\end{scope}
\begin{scope}[shift={(195,55)},xscale=1.16,yscale=1.14]
\caseScan{Ramsey fringes}{0/0,27.75/50,55.5/100,83.25/150,111/200}{Delay (ns)}{$P(1)$}
\draw[csFit,line width=1.18pt,line join=round] plot coordinates {
(0.00,51.00)(0.87,48.10)(1.73,44.28)(2.60,39.82)(3.47,34.88)(4.34,29.67)(5.20,24.38)
(6.07,19.20)(6.94,14.34)(7.80,9.99)(8.67,6.30)(9.54,3.43)(10.41,1.47)(11.27,0.50)
(12.14,0.57)(13.01,1.66)(13.88,3.74)(14.74,6.73)(15.61,10.51)(16.48,14.94)(17.34,19.85)
(18.21,25.05)(19.08,30.35)(19.95,35.54)(20.81,40.42)(21.68,44.81)(22.55,48.54)(23.41,51.00)
(24.28,51.00)(25.15,51.00)(26.02,51.00)(26.88,51.00)(27.75,51.00)(28.62,48.51)(29.48,44.77)
(30.35,40.37)(31.22,35.49)(32.09,30.30)(32.95,25.00)(33.82,19.80)(34.69,14.90)(35.55,10.47)
(36.42,6.70)(37.29,3.72)(38.16,1.65)(39.02,0.56)(39.89,0.51)(40.76,1.48)(41.62,3.45)
(42.49,6.33)(43.36,10.03)(44.23,14.39)(45.09,19.25)(45.96,24.43)(46.83,29.72)(47.70,34.94)
(48.56,39.86)(49.43,44.32)(50.30,48.14)(51.16,51.00)(52.03,51.00)(52.90,51.00)(53.77,51.00)
(54.63,51.00)(55.50,51.00)(56.37,48.90)(57.23,45.25)(58.10,40.92)(58.97,36.08)(59.84,30.92)
(60.70,25.63)(61.57,20.40)(62.44,15.45)(63.30,10.96)(64.17,7.11)(65.04,4.03)(65.91,1.84)
(66.77,0.64)(67.64,0.46)(68.51,1.31)(69.38,3.17)(70.24,5.95)(71.11,9.55)(71.98,13.84)
(72.84,18.66)(73.71,23.81)(74.58,29.10)(75.45,34.33)(76.31,39.30)(77.18,43.82)(78.05,47.72)
(78.91,50.85)(79.78,51.00)(80.65,51.00)(81.52,51.00)(82.38,51.00)(83.25,51.00)(84.12,49.28)
(84.98,45.72)(85.85,41.46)(86.72,36.68)(87.59,31.54)(88.45,26.25)(89.32,21.01)(90.19,16.02)
(91.05,11.47)(91.92,7.52)(92.79,4.35)(93.66,2.05)(94.52,0.73)(95.39,0.43)(96.26,1.16)
(97.12,2.90)(97.99,5.57)(98.86,9.09)(99.73,13.31)(100.59,18.07)(101.46,23.19)(102.33,28.47)
(103.20,33.72)(104.06,38.73)(104.93,43.32)(105.80,47.30)(106.66,50.53)(107.53,51.00)(108.40,51.00)
(109.27,51.00)(110.13,51.00)(111.00,51.00)};
\foreach \x/\y in {0.00/50.95,8.88/5.30,17.76/21.73,26.64/51.00,37.74/2.75,46.62/30.14,55.50/50.64,64.38/7.80,73.26/20.60,84.36/49.47,93.24/2.40,102.12/27.23,111.00/51.00}
 \filldraw[draw=white,line width=.52pt,fill=csDot] (\x,\y) circle (2.12pt);
\end{scope}
\draw[csBad,densely dashed,line width=.9pt] (5,21)--(18,21);
\node[csN,anchor=west] at (21,21) {Opus submission};
\draw[csGood,densely dashed,line width=.9pt] (94,21)--(107,21);
\node[csN,anchor=west] at (110,21) {Reference};
\node[csN] at (255,21) {Error (kHz)\enspace Opus 6.06\enspace / \enspace Gemini 4.53};
\draw[csSep] (340,17)--(340,128);
\node[csH] at (435,123.86) {Amplitude correction (\%)};
\begin{scope}[shift={(357,0)},x=5.2pt]
\foreach \x/\v in {0/70,10/80,20/90,30/100}{
 \draw[csGrid] (\x,34)--(\x,103);
 \draw[csAxis] (\x,34)--(\x,31.5);
 \node[csN] at (\x,24) {\v};}
\draw[csAxis] (0,34)--(30,34);
\draw[csGood,densely dashed,line width=.9pt] (20.43,34)--(20.43,103);
\node[csH,text=csGood] at (20.43,110) {Target 90.43};
\foreach \y/\x/\clr in {91/2.67/csBad,71/16.44/csFit,51/20.55/csDot}{
 \draw[csGrid] (0,\y)--(30,\y);
 \draw[\clr,line width=1.3pt] (\x,\y)--(20.43,\y);
 \filldraw[fill=\clr,draw=white,line width=.45pt] (\x,\y) circle (2.85pt);}
\node[anchor=west,fill=white,inner sep=1.5pt] at (3.8,97.5) {Opus 72.67};
\node[anchor=east,fill=white,inner sep=1.5pt] at (15.4,71) {Fit peak 86.44};
\node[anchor=east,fill=white,inner sep=1.5pt] at (19.5,51) {Gemini 90.55};
\end{scope}
\csResults{2}{Uniform13 successes}{26/418}{56/418}{94/418}
\end{tikzpicture}}
\caption{\textbf{Case studies of logical readout and pulse calibration.} (a) Each control represents four CNOTs. The red box marks the forbidden outcome of a joint logical readout. (b) Dots show observations from one Uniform13 case. The orange curve is the Opus fit. The fit peak is our reconstruction on the commanded amplitude axis. The original submission determines the reported result. Opus here uses Kiro CLI, outside the configurations in Table~\ref{tab:frontier}.}
\label{fig:rq-cases}
\end{figure}

We examine two decisions that help explain why a strong intermediate result can lead to a poor experimental outcome. In Q2 the agent chooses how to prepare a logical state. In K1 it converts a fitted response into a pulse command. Figure~\ref{fig:rq-cases} includes an earlier Claude Opus 5.5 run with Kiro CLI to illustrate both errors. The leaderboard uses Claude Code for Opus (1.0000 on Q2 and 0.1762 on K1). The Kiro run contributes to neither ranking.

\rqLead{Q2. Accepting more shots can leave fewer useful outcomes}
Opus retains a larger fraction of shots than Gemini 4 Neon (84.52\% versus 81.74\%). Among retained shots, however, Opus avoids the forbidden outcome less often (79.46\% versus 83.61\%). Both agents choose optimal schedules for their respective preparations. Their choices diverge earlier. Gemini solves each region algebraically and checks all nine shared boundaries. Opus uses simulated annealing and local search. In 1,030 of 7,200 ungrouped experiments spanning multiple regions, the signs of the two logical means match the forbidden pair for Opus. This never occurs for Gemini.

Figure~\ref{fig:rq-cases}a isolates the effect of preparation. Both agents use the same schedule and accept 99.895\% of shots. In the product of seven factors that determines the sign of $Z_1$, three factors are negative for Opus and six for Gemini. This flips the sign of $Z_1$ while $Z_2$ remains negative. Among accepted shots, the probability of avoiding $(-,-)$ rises from 1.84\% to 99.39\%.

\rqLead{K1. A good fit can yield the wrong pulse command}
GPT-6.3 Astra recovers both corrections in 23 of 418 eligible cases on Base, 26 on Uniform13, and 10 on Design13. Even if these successes never overlap, at least 359 cases remain unsolved under all three conditions. Increasing the number of samples alone leaves much of the difficulty unresolved.

The Rabi scan in Figure~\ref{fig:rq-cases}b illustrates one source of error. Opus fits the response in terms of an effective amplitude $x_{\mathrm{eff}}=x/[1+(x/q)^4]^{1/4}$, with $q=2.4080$. It reads the fitted half-period of 1.7267 as a 72.67\% correction. The instrument, however, takes the commanded amplitude $x$. Mapping the same peak back to that axis gives $x=1.8644$, or an 86.44\% correction. With the fit unchanged, the error relative to the 90.43\% reference falls from 17.76 to 3.99 percentage points. Gemini estimates peak locations directly on the commanded axis and reports 90.55\%.

%% file: tables/tab_calibration_results.tex
\newcommand{\RQresultRows}[1]{%
#1{1}{C13}{GPT-6.3 Astra}{Codex}{22}{0.5869}{0.5151}{0.6255}{Codex + GPT-6.3 Astra}%
#1{2}{C01}{GPT-6.2 Astra}{Codex}{22}{0.5337}{0.5197}{0.5413}{Codex + GPT-6.2 Astra}%
#1{3}{C02}{GPT-6.2 Sol}{Codex}{22}{0.4803}{0.5129}{0.4627}{Codex + GPT-6.2 Sol}%
#1{4}{C05}{Gemini 4 Neon}{Antigravity CLI}{22}{0.4609}{0.3959}{0.4960}{Antigravity + Gemini 4 Neon}%
#1{5}{C03}{Claude Fable 5.2}{Claude Code}{22}{0.4379}{0.4516}{0.4306}{Claude Code + Fable 5.2}%
#1{6}{C14}{Claude Opus 5.5}{Claude Code}{22}{0.4326}{0.4396}{0.4288}{Claude Code + Opus 5.5}%
#1{7}{T02}{Hy4}{Claude Code}{22}{0.2654}{0.4293}{0.1772}{Claude Code + Hy4}%
#1{8}{C12}{DeepSeek V4.1 Flash 1214}{DeepSeek Harness}{22}{0.2651}{0.3493}{0.2198}{DeepSeek + Flash 1214}%
#1{9}{C09}{Qwen4 Max}{Qwen Code}{22}{0.1987}{0.3374}{0.1240}{Qwen Code + Qwen4 Max}%
#1{10}{C08}{GLM-5.4}{Claude Code}{22}{0.1608}{0.3272}{0.0712}{Claude Code + GLM-5.4}%
#1{11}{C10}{DeepSeek V4.1 Flash 1017}{DeepSeek Harness}{22}{0.1603}{0.3167}{0.0761}{DeepSeek + Flash 1017}%
#1{12}{C06}{Grok 4.7}{Grok Build}{22}{0.1555}{0.3118}{0.0713}{Grok Build + Grok 4.7}%
#1{13}{C11}{MiniMax M4}{MiniMax Code}{22}{0.1205}{0.1977}{0.0789}{MiniMax Code + M4}%
#1{14}{C07}{Kimi K3.1 Pro}{Claude Code}{22}{0.0934}{0.2037}{0.0340}{Claude Code + Kimi K3.1 Pro}%
}
\definecolor{rqBar0}{HTML}{BDD7EA}
\definecolor{rqBar1}{HTML}{D2C6E1}
\definecolor{rqBar2}{HTML}{BADCB7}
\definecolor{rqBar3}{HTML}{F3D3A8}
\definecolor{rqBar4}{HTML}{F3BEBB}
\definecolor{rqBar5}{HTML}{A8D8D3}
\definecolor{rqBar6}{HTML}{E7C1D4}
\definecolor{rqBar7}{HTML}{C5C9E8}
\definecolor{rqBar8}{HTML}{E3DCA9}
\definecolor{rqBar9}{HTML}{BECAD1}
\colorlet{rqFillC13}{rqBar1}
\colorlet{rqFillC01}{rqBar1}
\colorlet{rqFillC05}{rqBar4}
\colorlet{rqFillC03}{rqBar2}
\colorlet{rqFillC02}{rqBar1}
\colorlet{rqFillC14}{rqBar2}
\colorlet{rqFillC12}{rqBar7}
\colorlet{rqFillC09}{rqBar6}
\colorlet{rqFillC08}{rqBar2}
\colorlet{rqFillC10}{rqBar7}
\colorlet{rqFillC06}{rqBar5}
\colorlet{rqFillC11}{rqBar8}
\colorlet{rqFillC07}{rqBar2}
\colorlet{rqFillT02}{rqBar2}

\newcommand{\RQexpertRows}[1]{%
#1{1}{C13}{GPT-6.3 Astra}{7}{7}{2.952}{1}{1}{0}%
#1{2}{C02}{GPT-6.2 Sol}{7}{7}{2.857}{3}{\wyk{6}}{1}%
#1{3}{C01}{GPT-6.2 Astra}{7}{7}{2.810}{2}{2}{-1}%
#1{4}{C03}{Claude Fable 5.2}{7}{\wyk{7}}{\wyk{2.714}}{\wyk{5}}{\wyk{4}}{1}%
#1{5}{C14}{Claude Opus 5.5}{7}{7}{2.667}{\wyk{6}}{\wyk{5}}{1}%
#1{6}{C05}{Gemini 4 Neon}{6}{6}{2.639}{4}{3}{-2}%
#1{7}{C08}{GLM-5.4}{5}{5}{2.200}{10}{10}{3}%
#1{8.5}{C12}{DeepSeek V4.1 Flash 1214}{7}{7}{2.143}{8}{11}{-0.5}%
#1{8.5}{C09}{Qwen4 Max}{7}{7}{2.143}{9}{8}{0.5}%
#1{10}{C11}{MiniMax M4}{7}{7}{2.095}{13}{9}{3}%
#1{11}{T02}{Hy4}{7}{7}{2.071}{7}{7}{-4}%
#1{12}{C06}{Grok 4.7}{6}{6}{2.028}{12}{14}{0}%
#1{13}{C10}{DeepSeek V4.1 Flash 1017}{7}{7}{2.024}{11}{12}{-2}%
#1{14}{C07}{Kimi K3.1 Pro}{7}{7}{1.643}{14}{13}{0}%
}

%% file: figures/fig_cost_score.tex
\begingroup
\definecolor{rqCostInk}{HTML}{1F2D27}%
\definecolor{rqCostSoft}{HTML}{5A6962}%
\definecolor{rqCostMuted}{HTML}{788780}%
\definecolor{rqCostGreen}{HTML}{2F6B51}%
\definecolor{rqCostGrid}{HTML}{B8BFBC}%
\def\rqCSroman#1{\normalfont\fontfamily{ptm}\fontsize{#1}{#1}\selectfont\frenchspacing}%
\def\rqCSsans#1{\normalfont\fontfamily{phv}\fontsize{#1}{#1}\selectfont\frenchspacing}%
\def\rqCSx#1{\fpeval{96+1132*ln(2*(#1))/ln(100)}}%
\def\rqCSy#1{\fpeval{464-480*(#1)}}%
\def\rqCSpoint#1#2#3{%
  \coordinate (#1) at (\rqCSx{#2},\rqCSy{#3});%
  \expandafter\def\csname rqCSval#1\endcsname{%
    \$\pgfmathprintnumber[assume math mode=true,fixed,precision=2,fixed zerofill]{#2}%
    \kern.278em\textperiodcentered{} R = \pgfmathprintnumber[assume math mode=true,fixed,precision=3,fixed zerofill]{#3}}}%
\def\rqCSicon#1#2#3{%
  \fill[white] (#1) circle[radius=\fpeval{.56*#3}pt];
  \node[anchor=center,fill=none,inner sep=0pt] at (#1) {\rqMark{#2}{#3pt}};}%
\def\rqCSlabel#1#2#3#4{%
  \node[anchor=base #2] at ([xshift=#3pt,yshift=-7.5pt]#1) {#4};}%
\edef\rqMarkSpacing{\noexpand\spaceskip=\the\spaceskip\relax\noexpand\xspaceskip=\the\xspaceskip\relax}%
\spaceskip=1sp\xspaceskip=1sp\usepgflibrary{svg.path}%
\pgfdeclarefunctionalshading{rqGemGradient}{\pgfpointorigin}{\pgfpoint{100bp}{100bp}}{}{%
2 copy 0.0545133 mul exch 0.0623009 mul add -4.6991150 add dup 0 lt {pop 0} if dup 1 gt {pop 1} if
2 index 2 index -0.0569412 mul exch 0.0362353 mul add 2.2058824 add dup 0 lt {pop 0} if dup 1 gt {pop 1} if
3 index 3 index 0.0072372 mul exch 0.0675476 mul add -2.4096716 add dup 0 lt {pop 0} if dup 1 gt {pop 1} if
5 -2 roll pop pop
2 index 41 mul -241 add 2 index mul -1 add 1 index mul 250 add 255 div
3 index -51 mul 116 add 3 index mul -119 add 2 index mul 188 add 255 div
4 index 157 mul 31 add 4 index mul 49 add 3 index mul 18 add 255 div
6 -3 roll pop pop pop}
\pgfdeclarehorizontalshading{rqMiniGradient}{100bp}{rgb(0bp)=(.8863,.0863,.4941);rgb(25bp)=(.8863,.0863,.4941);rgb(75bp)=(.9959,.376,.2358);rgb(100bp)=(.9959,.376,.2358)}
\def\rqMark#1#2{\resizebox{#2}{!}{\begin{pgfpicture}%
\pgfpathrectangle{\pgfpoint{0pt}{-24pt}}{\pgfpoint{24pt}{24pt}}\pgfusepath{use as bounding box}%
\pgftransformxscale{.01}\pgftransformyscale{-.01}%
\csname rqIcon#1\endcsname\end{pgfpicture}}}
\def\rqMarkSolid#1#2{\definecolor{rqInkTmp}{HTML}{#1}\pgfsetfillcolor{rqInkTmp}\pgfpathsvg{#2}\pgfusepath{fill}}
\def\rqIconhyfour{%
\definecolor{rqInkTmp}{HTML}{0055E9}\pgfsetfillcolor{rqInkTmp}\pgfpathcircle{\pgfpoint{1200pt}{1200pt}}{1200pt}\pgfusepath{fill}%
\rqMarkSolid{A8DFF5}{M1200 0C1251.8 0 1302.8 3.3 1352.8 9.6C1449 34.06 1537.91 81.32 1612.01 147.36C1686.11 213.4 1743.24 296.31 1778.57 389.07C1813.9 481.83 1826.39 581.75 1815 680.35C1803.6 778.95 1768.65 873.38 1713.1 955.64C1657.54 1037.89 1583.01 1105.59 1495.8 1152.99C1408.59 1200.39 1311.24 1226.12 1212 1228L1200 1228.1C901 1228.1 675.8 1446 644.6 1739.1C622.3 1947.7 679.9 2180.3 868.8 2353.7C367.2 2210 0 1747.9 0 1200C0 537.3 537.3 0 1200 0Z}%
\rqMarkSolid{0055E9}{M528.6 500C555.27 517.71 578.2 540.51 596.06 567.08C613.92 593.65 626.38 623.49 632.71 654.87C639.04 686.26 639.13 718.59 632.97 750.01C626.81 781.43 614.52 811.33 596.8 838C200.6 1434.6 275.3 1912.3 861.6 2351.6C363.6 2205.6 0 1745.2 0 1200C0 1021.3 39 851.8 109 699.4C134.3 655.9 161.5 612.2 190.7 568.3C214.36 532.66 247 503.86 285.32 484.82C323.63 465.78 366.29 457.16 408.99 459.82C451.69 462.49 492.95 476.35 528.6 500Z}%
\rqMarkSolid{00BCFF}{M1298 4C1325.2 6.1 1352.3 9.3 1379 13.3C1437.3 23.9 1490.7 38.7 1532.8 57.3C2196.6 350 2339.8 1062.5 1707.6 1621.5C1653.36 1669.45 1587.44 1702.28 1516.5 1716.69C1445.55 1731.09 1372.05 1726.57 1303.4 1703.58C1234.76 1680.59 1173.36 1639.93 1125.4 1585.7C974.4 1415.1 995.4 1167.3 1161.1 1003.5C1246.9 918.7 1471.9 881.2 1565.6 759.4C1691.3 596 1777.8 158.5 1313.3 8.8L1298 3.9L1298 4Z}%
\rqMarkSolid{ECECEE}{M1352.8 9.6C1449.75 34.13 1539.32 81.8 1613.82 148.52C1688.31 215.24 1745.53 299.03 1780.56 392.7C1815.58 486.37 1827.38 587.16 1814.94 686.38C1802.5 785.61 1766.18 880.36 1709.11 962.48C1652.04 1044.6 1575.9 1111.67 1487.24 1157.93C1398.57 1204.19 1300 1228.27 1200 1228.1C1142.04 1227.93 1084.39 1236.53 1029 1253.6C1043.7 1163.1 1088.5 1075.2 1161.1 1003.5C1246.9 918.7 1471.9 881.2 1565.6 759.4C1692.6 594.3 1779.6 149 1298 4C1316.4 5.4 1334.7 7.3 1352.8 9.6L1352.8 9.6Z}%
}%
\def\rqIconopenai{%
\pgfseteorule
\rqMarkSolid{1F2D27}{M920 866L920 640C920 621 928 606 944 597L1399 335C1460 300 1534 283 1610 283C1896 283 2076 504 2076 740C2076 756 2076 775 2074 794L1603 518C1577 502 1544 502 1518 518L920 866L920 866ZM1981 1746L1981 1206C1981 1173 1967 1149 1939 1132L1342 785L1537 673C1551 664 1570 664 1584 673L2038 935C2169 1011 2257 1173 2257 1330C2257 1510 2150 1677 1981 1746L1981 1746ZM780 1270L585 1156C568 1147 561 1132 561 1113L561 590C561 335 756 143 1020 143C1120 143 1213 176 1292 235L823 507C794 523 780 547 780 580L780 1270L780 1270ZM1200 1513L920 1356L920 1023L1200 866L1480 1023L1480 1356L1200 1513ZM1380 2236C1280 2236 1187 2203 1108 2143L1577 1872C1606 1855 1620 1832 1620 1798L1620 1108L1817 1223C1834 1232 1841 1246 1841 1265L1841 1789C1841 2043 1644 2236 1380 2236L1380 2236ZM816 1706L361 1444C231 1368 143 1206 143 1049C142 867 252 702 421 633L421 1175C421 1208 435 1232 464 1249L1058 1594L864 1706C849 1715 830 1715 816 1706L816 1706ZM790 2096C521 2096 323 1893 323 1644C323 1625 326 1606 328 1587L797 1858C825 1874 854 1874 882 1858L1479 1513L1479 1739C1479 1758 1472 1772 1456 1782L1001 2043C939 2079 866 2096 790 2096L790 2096ZM1380 2378C1662 2379 1906 2180 1962 1903C2229 1834 2400 1584 2400 1330C2400 1163 2329 1001 2200 885C2212 835 2219 785 2219 735C2219 395 1943 140 1625 140C1560 140 1499 150 1437 171C1326 62 1176 1 1020 0C738 0 494 199 438 476C171 545 0 794 0 1049C0 1216 71 1377 200 1494C188 1544 181 1594 181 1644C181 1984 457 2238 775 2238C840 2238 901 2229 963 2207C1074 2317 1224 2378 1380 2379L1380 2378Z}%
}
\def\rqIconclaude{%
\rqMarkSolid{D97757}{M471 1596L943 1331L951 1308L943 1295L920 1295L841 1290L571 1283L337 1273L111 1261L54 1249L0 1178L6 1143L54 1111L122 1117L274 1127L502 1143L667 1153L912 1178L951 1178L956 1163L943 1153L933 1143L697 984L442 815L308 718L236 668L199 622L183 522L249 449L337 455L360 461L449 530L640 678L889 861L925 891L940 881L942 874L925 846L790 602L645 353L581 250L564 188C557 164 554 139 553 115L628 13L670 0L769 13L811 50L873 191L973 414L1129 717L1174 807L1199 890L1208 916L1224 916L1224 901L1236 730L1260 521L1283 251L1291 175L1329 84L1403 35L1462 63L1510 132L1503 176L1475 361L1419 652L1382 846L1403 846L1428 822L1526 691L1692 484L1764 402L1850 312L1904 269L2008 269L2084 382L2050 498L1943 633L1855 747L1729 917L1650 1053L1657 1064L1676 1062L1961 1002L2116 974L2300 942L2383 981L2392 1021L2359 1101L2162 1150L1932 1196L1588 1277L1583 1280L1588 1286L1743 1301L1809 1305L1972 1305L2274 1327L2353 1379L2400 1443L2392 1492L2271 1554L2107 1515L1724 1424L1593 1391L1574 1391L1574 1402L1684 1509L1884 1690L2135 1923L2148 1980L2116 2026L2082 2021L1861 1855L1776 1781L1583 1619L1571 1619L1571 1636L1615 1701L1850 2053L1862 2161L1845 2196L1784 2217L1717 2205L1580 2013L1438 1796L1324 1602L1310 1610L1242 2335L1211 2372L1138 2400L1077 2354L1045 2279L1077 2132L1116 1939L1148 1786L1176 1596L1193 1533L1192 1529L1178 1531L1035 1727L817 2022L644 2206L603 2223L531 2186L538 2120L578 2061L817 1757L961 1569L1054 1460L1053 1444L1048 1444L413 1856L300 1871L251 1825L258 1750L281 1726L472 1595L471 1596L471 1596Z}%
}
\def\rqIcondeepseek{%
\rqMarkSolid{4D6BFE}{M2375 448C2349 436 2338 460 2324 472C2318 476 2314 481 2310 485C2273 525 2229 551 2173 548C2090 543 2019 569 1956 633C1943 554 1899 508 1832 478C1796 462 1761 447 1736 413C1719 389 1714 362 1706 335C1700 319 1695 303 1676 300C1656 297 1649 314 1641 328C1609 385 1597 448 1598 512C1601 656 1662 770 1782 851C1796 861 1800 870 1795 884C1787 912 1777 939 1769 967C1763 985 1755 989 1736 981C1671 953 1612 913 1562 863C1476 780 1399 689 1302 617C1280 601 1257 585 1234 570C1135 474 1246 396 1272 386C1299 377 1282 343 1194 344C1107 344 1027 373 926 412C911 418 895 422 879 426C784 408 687 404 591 416C402 437 252 526 141 678C8 861 -23 1068 15 1285C56 1513 172 1702 351 1850C537 2004 751 2079 995 2064C1143 2056 1308 2036 1494 1878C1541 1902 1591 1911 1672 1918C1735 1924 1796 1915 1843 1905C1916 1890 1911 1822 1885 1809C1669 1709 1717 1750 1674 1717C1783 1587 1948 1452 2013 1016C2018 982 2013 960 2013 932C2012 915 2016 908 2036 906C2090 900 2142 884 2190 859C2330 782 2386 657 2400 507C2402 484 2399 460 2375 448L2375 448ZM1158 1800C949 1636 848 1582 806 1584C767 1586 774 1631 783 1660C792 1689 803 1709 820 1734C831 1751 839 1776 808 1795C741 1836 624 1781 619 1778C483 1698 369 1592 289 1447C211 1308 166 1158 159 999C157 960 168 947 206 940C257 930 309 929 359 936C573 967 754 1062 906 1213C993 1299 1059 1402 1126 1502C1198 1609 1276 1710 1374 1794C1409 1823 1437 1845 1464 1861C1383 1870 1250 1872 1158 1800ZM1258 1156C1258 1146 1263 1136 1271 1131C1280 1125 1290 1124 1300 1127C1312 1132 1320 1143 1320 1156C1320 1164 1316 1172 1311 1178C1305 1184 1297 1187 1289 1187C1280 1187 1273 1184 1267 1178C1261 1172 1258 1164 1258 1156L1258 1156ZM1569 1316C1549 1324 1529 1331 1510 1332C1481 1333 1453 1324 1430 1306C1403 1283 1383 1270 1375 1230C1372 1211 1373 1191 1377 1172C1384 1139 1376 1118 1353 1099C1334 1083 1310 1079 1284 1079C1275 1078 1266 1076 1259 1071C1248 1066 1239 1052 1247 1035C1250 1030 1263 1017 1266 1014C1302 994 1343 1001 1381 1016C1416 1030 1443 1057 1481 1094C1520 1139 1527 1152 1550 1186C1567 1212 1583 1239 1594 1270C1601 1290 1592 1306 1569 1316Z}%
}
\def\rqIconqwen{%
\rqMarkSolid{615CED}{M1971 282L1381 282C1381 257 1374 232 1361 210L1282 73C1256 28 1208 0 1156 0L998 0C946 0 898 28 872 73L630 492C604 537 604 592 630 637L709 774C735 819 783 847 835 847L1971 847C2023 847 2071 819 2097 774L2176 637C2202 592 2202 537 2176 492L2097 355C2071 310 2023 282 1971 282L1971 282ZM20 990L315 1502C293 1515 274 1533 262 1555L182 1692C156 1737 156 1792 182 1837L261 1974C287 2019 335 2047 387 2047L871 2047C923 2047 971 2020 997 1974L1076 1837C1102 1792 1102 1737 1076 1692L509 708C483 663 435 636 383 636L225 636C173 636 125 663 99 708L20 845C-6 890 -6 946 20 990M1608 2327L1904 1816C1925 1828 1950 1835 1976 1835L2135 1835C2186 1835 2235 1808 2261 1762L2340 1625C2365 1581 2365 1525 2340 1480L2098 1061C2071 1016 2024 989 1972 988L1813 988C1761 988 1713 1016 1688 1061L1120 2045C1094 2090 1094 2145 1120 2190L1199 2327C1225 2372 1273 2400 1325 2400L1483 2400C1535 2400 1583 2372 1609 2327L1608 2327Z}%
}
\def\rqIconzai{%
\pgfseteorule
\rqMarkSolid{2B303A}{M1210 200L993 495L65 495L283 200L1211 200L1210 200ZM2325 1905L2108 2200L1184 2200L1401 1905L2325 1905L2325 1905ZM2400 200L926 2200L0 2200L1474 200L2400 200Z}%
}
\def\rqIconkimi{%
\rqMarkSolid{17191C}{M600 50H1800C2104 50 2350 296 2350 600V1800C2350 2104 2104 2350 1800 2350H600C296 2350 50 2104 50 1800V600C50 296 296 50 600 50Z}%
\rqMarkSolid{1783FF}{M1915 320C1992 320 2055 383 2055 460C2055 538 1992 601 1915 601L1791 601C1787 601 1782 599 1779 596C1776 593 1774 589 1774 584L1774 460C1774 383 1837 320 1915 320Z}%
\rqMarkSolid{FFFFFF}{M1128 1138L1658 612C1668 602 1662 582 1649 582L1364 582C1361 582 1358 583 1355 586L784 1152C776 1161 762 1153 762 1139L762 599C762 590 756 582 749 582L553 582C545 582 539 590 539 599L539 1763C539 1773 545 1780 553 1780L749 1780C756 1780 763 1773 763 1763L763 1526C763 1521 764 1516 768 1513L945 1337C948 1333 955 1332 959 1336L1433 1684C1508 1735 1595 1767 1685 1778C1693 1779 1699 1771 1699 1761L1699 1537C1699 1529 1694 1522 1688 1521C1634 1512 1584 1492 1540 1462L1130 1165C1121 1160 1120 1145 1128 1138L1128 1138Z}%
}
\def\rqIcongemini{%
\pgfpathsvg{M2062 1084C1895 1013 1744 911 1617 783C1439 605 1312 382 1249 138C1243 116 1223 100 1200 100C1177 100 1157 116 1151 138C1088 382 961 605 783 783C656 911 505 1013 338 1084C273 1112 207 1134 138 1151C116 1157 100 1177 100 1200C100 1223 116 1243 138 1249C207 1266 273 1289 338 1316C505 1387 656 1489 783 1617C961 1795 1088 2018 1151 2262C1157 2284 1177 2300 1200 2300C1223 2300 1243 2284 1249 2262C1266 2193 1288 2127 1316 2062C1387 1895 1489 1744 1617 1617C1795 1439 2018 1312 2262 1249C2284 1243 2300 1223 2300 1200C2300 1177 2284 1157 2262 1151C2193 1134 2126 1111 2062 1083L2062 1084Z}\pgfshadepath{rqGemGradient}{0}\pgfusepath{discard}%
}
\def\rqIcongrok{%
\pgfseteorule
\rqMarkSolid{1F2D27}{M927 1529L1725 939C1764 910 1820 922 1838 966C1936 1203 1893 1488 1697 1683C1502 1879 1231 1922 983 1824L711 1950C1100 2216 1573 2150 1868 1854C2102 1620 2174 1300 2106 1012L2107 1013C2009 590 2131 421 2382 75C2388 67 2394 58 2400 50L2070 381L2070 380L927 1529M762 1672C483 1405 531 992 769 754C946 578 1234 506 1486 611L1756 486C1700 445 1639 411 1574 386C1239 249 854 327 598 583C345 837 265 1227 402 1559C504 1808 337 1984 168 2162C108 2225 48 2288 0 2354L762 1673}%
}
\def\rqIconminimax{%
\pgfpathsvg{M1628 200C1743 200 1837 293 1837 407L1837 1657C1839 1697 1872 1728 1911 1728C1951 1728 1984 1697 1986 1657L1986 910C1986 796 2079 704 2193 705C2307 704 2399 796 2400 910L2400 1566C2400 1602 2371 1631 2335 1631C2299 1631 2270 1602 2269 1566L2270 910C2269 868 2235 834 2193 834C2151 834 2117 868 2116 910L2116 1657C2116 1770 2024 1860 1912 1860C1799 1860 1707 1770 1707 1657L1707 407C1705 365 1670 332 1628 332C1586 332 1551 365 1549 407L1549 1997C1548 2110 1457 2201 1344 2200C1232 2201 1140 2110 1139 1997L1139 1804C1139 1768 1168 1740 1204 1740C1240 1740 1270 1768 1270 1804L1270 1997C1270 2024 1284 2048 1307 2061C1330 2074 1358 2074 1381 2061C1404 2048 1418 2024 1418 1997L1418 407C1418 293 1512 200 1628 200L1628 200ZM1060 200C1176 200 1270 293 1270 407L1270 1559C1270 1577 1263 1593 1250 1605C1238 1617 1222 1624 1204 1624C1187 1624 1171 1617 1159 1605C1146 1593 1139 1577 1139 1559L1139 407C1139 364 1104 329 1060 329C1017 329 982 364 982 407L982 1808C981 1922 888 2014 775 2013C661 2014 568 1922 567 1808L567 910C567 868 533 834 491 834C449 834 414 868 414 910L414 1290C414 1404 321 1496 207 1495C93 1496 1 1404 0 1290L0 1152C0 1116 29 1088 65 1088C101 1088 131 1117 131 1152L131 1290C131 1332 165 1366 207 1366C249 1366 284 1332 284 1290L284 910C284 796 377 705 491 705C604 704 697 796 698 910L698 1808C698 1850 732 1884 774 1884C817 1884 851 1850 851 1808L851 407C851 293 945 200 1060 200L1060 200Z}\pgfshadepath{rqMiniGradient}{0}\pgfusepath{discard}%
}
\rqMarkSpacing%
\resizebox{\linewidth}{!}{%
\begin{tikzpicture}[x=1pt,y=-1pt,inner sep=0pt,outer sep=0pt,
  text=rqCostSoft,font=\rqCSroman{22},line cap=butt,line join=round,
  csTick/.style={font=\rqCSroman{20},text=black},
  csGrid/.style={draw=rqCostGrid,line width=1.15pt,dash pattern=on 6pt off 4pt}]
  \path[use as bounding box] (2,111) rectangle (1274,549);
  \fill[white] (2,111) rectangle (1274,549);
  \foreach \i in {0,...,7}{
    \ifnum\i>0 \ifnum\i<7 \draw[csGrid] (96,464-48*\i)--(1228,464-48*\i);\fi\fi
    \node[csTick,anchor=base east] at (82,471-48*\i) {0.\i};}
  \foreach \u in {0.5,1,2,5,10,20,50}{
    \draw[csGrid] (\rqCSx{\u},128)--(\rqCSx{\u},464);
    \node[csTick,anchor=base] at (\rqCSx{\u},494) {\$\u};}
  \draw[black,line width=1.65pt] (96,128) rectangle (1228,464);
  \node[anchor=base,rotate=90,text=black,font=\rqCSroman{23}] at (30,296) {Score (R)};
  \node[anchor=base,text=black,font=\rqCSroman{23}] at (662,532) {Mean API cost per attempt (USD, log scale)};
  \rqCSpoint{C10}{0.637818386}{0.160314387}
  \rqCSpoint{C02}{1.264562505}{0.480258995}
  \rqCSpoint{C12}{1.420756361}{0.265128309}
  \rqCSpoint{T02}{1.547826077}{0.265415718}
  \rqCSpoint{C11}{3.256016455}{0.120451087}
  \rqCSpoint{C13}{4.130234636}{0.586862891}
  \rqCSpoint{C09}{4.851873709}{0.198657683}
  \rqCSpoint{C06}{6.687427864}{0.155452860}
  \rqCSpoint{C08}{7.657000600}{0.160770309}
  \rqCSpoint{C01}{8.196823309}{0.533741363}
  \rqCSpoint{C14}{14.083254200}{0.432596925}
  \rqCSpoint{C05}{15.018523186}{0.460945033}
  \rqCSpoint{C07}{17.659761555}{0.093427205}
  \rqCSpoint{C03}{36.510443509}{0.437939826}
  \draw[rqCostGreen,line width=2pt,dash pattern=on 6pt off 5pt] (C10)--(C02)--(C13);
  \def\rqCSleader#1#2#3{%
    \coordinate (#1mark) at ([xshift=#2pt,yshift=#3pt]#1);
    \draw[rqCostSoft,line width=1.35pt] (#1)--(#1mark);
    \fill[rqCostInk] (#1) circle[radius=3.5pt];}
  \rqCSleader{C12}{0}{32}   \rqCSleader{T02}{33}{0}
  \rqCSleader{C14}{-24}{-22} \rqCSleader{C05}{32}{16}
  \tikzset{every node/.append style={fill=white,inner xsep=1.5pt,inner ysep=1pt}}
  \rqCSicon{C12mark}{deepseek}{28} \rqCSlabel{C12mark}{west}{21}{DeepSeek Flash 1214}
  \rqCSicon{T02mark}{hyfour}{28}   \rqCSlabel{T02mark}{west}{21}{Hy4}
  \rqCSicon{C11}{minimax}{28}  \rqCSlabel{C11}{east}{-21}{MiniMax M4}
  \rqCSicon{C09}{qwen}{28}     \rqCSlabel{C09}{east}{-21}{Qwen4 Max}
  \rqCSicon{C06}{grok}{28}
  \node[anchor=base east] at ([xshift=-20pt,yshift=-18pt]C06) {Grok 4.7};
  \rqCSicon{C08}{zai}{28}      \rqCSlabel{C08}{west}{21}{GLM-5.4}
  \rqCSicon{C01}{openai}{28}   \rqCSlabel{C01}{west}{21}{GPT-6.2 Astra}
  \rqCSicon{C14mark}{claude}{28} \rqCSlabel{C14mark}{east}{-21}{Claude Opus 5.5}
  \rqCSicon{C05mark}{gemini}{28} \rqCSlabel{C05mark}{west}{21}{Gemini 4 Neon}
  \rqCSicon{C07}{kimi}{28}     \rqCSlabel{C07}{west}{21}{Kimi K3.1 Pro}
  \rqCSicon{C03}{claude}{28}   \node[anchor=north east] at ([xshift=12pt,yshift=-19pt]C03) {Claude Fable 5.2};
  \rqCSicon{C10}{deepseek}{28}
  \rqCSicon{C02}{openai}{28}
  \rqCSicon{C13}{openai}{32}
  \node[anchor=base west,text=rqCostInk] at ([xshift=21pt,yshift=-7.5pt]C10) {DeepSeek Flash 1017};
  \node[anchor=base west,text=rqCostInk] at ([xshift=21pt,yshift=-18pt]C02) {GPT-6.2 Sol};
  \node[anchor=base,text=rqCostInk,font=\rqCSroman{25}\bfseries]
    at ([yshift=25pt]C13) {GPT-6.3 Astra};
  \node[anchor=base west,text=rqCostMuted,font=\rqCSsans{17}]
    at ([xshift=21pt,yshift=-31pt]C10) {\csname rqCSvalC10\endcsname};
  \node[anchor=base west,text=rqCostMuted,font=\rqCSsans{17}]
    at ([xshift=21pt,yshift=-41pt]C02) {\csname rqCSvalC02\endcsname};
  \node[anchor=base,text=rqCostGreen,font=\rqCSsans{18}]
    at ([yshift=-38pt]C13) {\csname rqCSvalC13\endcsname};
\end{tikzpicture}}%
\endgroup%

%% file: sections/07_discussion.tex
\section{Discussion and Limitations}
\label{sec:discussion}\label{sec:limitations}

\rqLead{Choosing an agent for a laboratory}
The Overall score in Table~\ref{tab:frontier} answers a specific question. How well does a configuration perform when each of the 20 scientific objectives matters equally? A laboratory may face a different mix of decisions. For example, \wyk{GPT-6.3 Astra leads compilation. Claude Fable 5.2 leads adaptive gate calibration and narrowly edges GPT-6.2 Sol on measurement inference (0.2393 versus 0.2389).} A group that routinely analyzes archived measurements can therefore learn more from the inference and scan results than from the Overall rank alone. The instrument-control results warrant particular caution because this family contains one workflow and its evaluation remains provisional.

\rqLead{From archived measurements to live experiments}
The processor records let us compare agents on observations collected under the same experimental conditions. They cannot show how an agent would respond to drift while an experiment is running. The digital twin allows adaptive measurements under a budget, but its dynamics reflect a particular transmon model. To study transfer to a live device, a future evaluation would need to hold the objective, available controls, and measurement budget fixed while varying the experimental setting.

\rqLead{Interpreting expert agreement}
Expert review covers seven workflows, of which four have reviews for every configuration. Reviewers could see automatic scores, including earlier scores for some runs. The correlations in Figure~\ref{fig:rq-agreement} describe agreement within this sample. An independent validation would require reviewers who have no access to the automatic results, with comparable coverage across workflows and configurations.

\section{Conclusion}
\label{sec:conclusion}

\mqbench{} evaluates how agents design quantum operations, adapt them to device constraints, and use measurements to make experimental decisions. Across \wyk{308 scored attempts} by 14 configurations, the strongest compiler scores 1.0000 on all four compilation workflows yet ranks thirteenth on calibration from archived scans. The case studies show how such failures can arise. A preparation can retain more shots while making the desired readout less likely, and an accurate fit can yield the wrong pulse command if an agent confuses two amplitude scales. These distinctions point to a practical research question for autonomous laboratories. %

%% file: appendix/app_datasheet.tex
\section{Datasheet for \mqbench{}}
\label{app:datasheet}

Following Gebru et al.~\citep{gebru2021datasheets}, we document the origin of the measurements and the information available to the agent. Table~\ref{tab:datasheet} distinguishes the 20 scientific workflows from the 22 task packages. Table~\ref{tab:package-index} links each package to its task card.

\begin{table}[!ht]
\centering
\caption{\textbf{Workflows and measurement access in \mqbench{}.} The top panel groups workflows by scientific objective. The middle panel groups the 360,700 inference shots by source and by access. The bottom panel summarizes the experimental conditions.}
\label{tab:datasheet}
\rqTab
\renewcommand{\arraystretch}{1.22}
\begin{tabularx}{\linewidth}{@{}lcc>{\raggedright\arraybackslash}X@{}}
\toprule
\textbf{Family} & \textbf{Workflows} & \textbf{Packages} & \textbf{Objectives and conditions}\\
\midrule
Modeling & 4 & 4 & Characterize singular limits (M2), changes in the dimension of a fixed set (M3), conditioned fixed points (M36), and state discrimination (M38).\\
Algorithm synthesis & 3 & 3 & Construct a parity-phase oracle (A1), synthesize two-signal interference (A2), and encode an excited band (A4).\\
Compilation & 4 & 4 & Reduce circuit depth for a multiplier and a counter (Cp1--Cp2) and the number of CZ gates for Fredkin switching and phase estimation (Cp3--Cp4).\\
Error correction & 3 & 3 & Choose parity checks for postselection (Q1), prepare logical Pauli states (Q2), and design cyclic checks for multiple code sizes (Q3).\\
Instrument control & 1 & 1 & Program the phases of an acousto-optic modulator to produce a target spectrum (I1).\\
Inference & 3 & 3 & Identify phases and couplings (E1), infer excitation energies (E2), and predict unobserved spin measurements (E3).\\
CZ calibration & 1 & 1 & Select probes and calibrate a controlled-$Z$ gate on each of three qubit pairs in a six-qubit digital twin (B1).\\
Scan calibration & 1 & 3 & Estimate frequency and amplitude corrections from archived scans of the same qubits under three sampling conditions (K1).\\
\midrule
\textbf{Total} & \textbf{20} & \textbf{22} & K1 varies the sampling grid while holding the calibration objective fixed.\\
\bottomrule
\end{tabularx}

\medskip
\begin{tabular*}{\linewidth}{@{\extracolsep{\fill}}lrrrrrr@{}}
\toprule
& &\multicolumn{2}{c}{\textbf{Source of shots}} & \multicolumn{3}{c}{\textbf{Shots by form of access}}\\
\cmidrule(lr){3-4}\cmidrule(l){5-7}
\textbf{Inference} & \textbf{Circuits} & \textbf{Processor} & \textbf{Simulated} & \textbf{Bitstrings} & \textbf{Counts only} & \textbf{Withheld}\\
\midrule
E1\quad Cluster--Ising & 102 & 141,200 & 0 & 51,200 & 90,000 & 0\\
E2\quad Nuclear spectrum & 89 & 21,000 & 74,000 & 95,000 & 0 & 0\\
E3\quad XXZ quench & 33 & 124,500 & 0 & 90,500 & 0 & 34,000\\
\midrule
\textbf{Total} & \textbf{224} & \textbf{286,700} & \textbf{74,000} & \textbf{236,700} & \textbf{90,000} & \textbf{34,000}\\
\bottomrule
\end{tabular*}
\medskip
\begin{tabularx}{\linewidth}{@{}>{\bfseries\raggedright\arraybackslash}p{.20\linewidth}>{\raggedright\arraybackslash}X@{}}
\toprule
\multicolumn{2}{@{}l}{\textbf{Experimental conditions and access}}\\
\midrule
Measurement records & E1 and E3 use archived processor measurements. E2 combines 15 processor checks with 74 simulated chains. Appendix~\ref{app:observables} describes how we obtain the plotted observables.\\
\addlinespace[2pt]
Unknown quantities & In E1, agents observe counts in three bases for 15 states with unknown preparation parameters and gates. In E2, the gates of 26 simulated chains are unknown. In E3, agents know all 33 circuits but observe outcomes for only 24.\\
\addlinespace[2pt]
Scan sampling & Base provides 21 spectroscopy, 41 Rabi, and 51 Ramsey measurements per case. Uniform13 and Design13 each retain 13 points per scan. Agents submit predictions for all 420 cases on each grid. The joint analysis of frequency and amplitude covers 418 eligible cases.\\
\addlinespace[2pt]
Adaptive access & In B1, agents choose successive measurements within a budget of one million shots and 1.25 hours of simulated time.\\
\addlinespace[2pt]
Fixed access & All processor measurements come from completed experiments. Agents receive identical records within each sampling condition.\\
\addlinespace[2pt]
Licensing & The source documentation does not specify a common license for all code and data.\\
\bottomrule
\end{tabularx}
\end{table}
\FloatBarrier

\clearpage
\subsection{Measurement Sources and Derived Observables}
\label{app:observables}

\rqLead{Compilation costs}
Figure~\ref{fig:compile-spectrum} reports the number of CZ gates on each undirected edge. The four Cp4 reference circuits use 211, 210, 215, and 213 CZ gates. Both the circuit and the coupling graph vary across layouts, so the differences cannot be attributed to connectivity alone. We compared all 37,056 computational basis columns of the seven compiled reference programs with their targets, accounting for qubit placement and the final correction in Cp3. After aligning one global phase per program, the Frobenius norm of each difference was below $1.3\times10^{-10}$.

\rqLead{Measurement sources}
Of the 224 circuits in Figure~\ref{fig:release-distributions}c, 150 ran on a processor and 74 in simulation. Agents receive individual bitstrings for 170 circuits, covering 162,700 processor shots and all 74,000 simulated shots. For another 45 circuits, only aggregate counts are available (90,000 shots). The remaining nine circuits account for 34,000 withheld shots. The 15 processor checks in E2 predate both simulated control profiles. We estimate the correlation in each measurement basis as $1-2N_{\mathrm{odd}}/N$, where $N_{\mathrm{odd}}$ counts outcomes $01$ and $10$ among $N$ shots.

\rqLead{Staggered response (E1)}
To compare the 12 labeled states with the 15 unlabeled states in Figure~\ref{fig:real-qpu-shots}a, we reduce their measurements to the same statistic. For each setting $b\in\{zz,zx,xz\}$, the first axis applies to even sites and the second to odd sites. Starting at $j=0$, we retain the bit at site $j\bmod 10$ from shot $j$ and flip it if the site is odd. Let $N_{1,b}$ count the resulting ones among $N_b$ shots. We plot $(\Delta m,m_{zz})$ using
\[
    m_b=1-2N_{1,b}/N_b,\qquad
    \Delta m=m_{zx}-m_{xz}.
\]
Each setting has 800 shots per labeled reference and 2,000 per unlabeled state. The agent receives only the resulting count for each unlabeled state and setting.

\rqLead{Return probability (E2)}
Figure~\ref{fig:real-qpu-shots}b compares preparations of $00$ on pair $(0,1)$ for case A and reference R1. We pool the two simulated control profiles and omit two sign-reversal runs. For each control profile $b$, the population of basis state $k$ changes from $p_b(k)$ before noise to $q_b(k)$ just before readout at step $n$ according to
\[
   q_b(k)=\tfrac14+v\exp(-0.018n)\,[p_b(k)-\tfrac14].
\]
The storage survival probability $v$ is one for R1. For A, it falls from 0.10 at $n=1,2$ to 0.03 thereafter. If $r_k$ is the probability of reading $00$ from $k$ under independent readout errors, a uniform population gives $\bar r=\sum_k r_k/4=0.2541$. The extrema of $\bar r+v e^{-0.018 n}(r_k-\bar r)$ over $k$ bound the expected return for A. Finite samples can fall outside this band. A and R1 also differ in their interactions and controls.

Across 48 reference chains on four pairs, the ideal return probabilities computed from the gates and from the energy decomposition agree within $10^{-12}$. At $n=2$, the ideal R1 return probability is 0.0812. The earlier processor run returned $00$ in 33 of 1,000 shots and the revised simulation in 632 of 1,000. This earlier run is separate from the 15 processor checks in Table~\ref{tab:datasheet}.

\rqLead{Site polarization (E3)}
We estimate $\langle Z_i\rangle$ by averaging $1-2b_i$ over measured bits $b_i$. For Figure~\ref{fig:real-qpu-shots}c, we simulate the 12-qubit circuit at $t=2$ with two time steps. An independent calculation evolves the N\'eel state with the same second-order product formula and bond Hamiltonian $H_{ij}=X_iX_j+Y_iY_j+Z_iZ_j=2\,\mathrm{SWAP}_{ij}-I$. Across six $Z$-basis quenches, the two ideal calculations agree within $2.1\times10^{-7}$ at every site. At site 3, counting from zero, the processor yields $0.0285$ compared with the ideal $0.411$. Assuming independent shots, the standard errors in panels (b) and (c) are $\sqrt{\hat p(1-\hat p)/N}$ for a return probability and the sample standard deviation divided by $\sqrt{N}$ for a polarization.

\rqLead{Control sensitivity (B1)} 
We vary the coupler and $q_1$ gains independently on a $321\times321$ grid, holding the $q_0$ command and virtual phases fixed. A second sweep varies the $q_1$ gain over 601 values at fixed coupler amplitude. The model tracks three coupled three-level systems and retains the control line response between gates. It captures coherent errors and leakage and omits dissipation. Across 104,844 comparisons, propagation in the full 27-state basis and by excitation sector gives infidelities that differ by at most $1.3\times10^{-12}$. These offline sweeps leave the agent's budget unchanged.

\rqLead{Calibration scans (K1)}
For all 420 cases from 42 rounds, we confirmed that each 39-point grid is a subset of the same 113-point scan. In Figure~\ref{fig:mqcal-telemetry}, we fit $a-b\cos(\pi x/s)$ to the projected Rabi signal at drive scale $x$ and $a+b\cos(2\pi ft+\phi)$ to the Ramsey probability at delay $t$ in $\mu$s. Separate least-squares fits for the first case yield a Rabi half-period of $s=1.749$ and a Ramsey frequency of $f=20.035$~MHz.

\clearpage
\subsection{Control and Readout in a Neutral-Atom Laboratory}
\label{app:neutral-atom-lab}

\noindent\begin{minipage}{\linewidth}
\captionsetup{type=figure,skip=8pt}
\centering
\begingroup
\definecolor{labInk}{HTML}{182E3A}
\definecolor{labTeal}{HTML}{1F665A}
\definecolor{labBlue}{HTML}{345F80}
\definecolor{labMint}{HTML}{96F4DD}
\def\labFont#1#2{\fontfamily{phv}\fontsize{#1}{#2}\selectfont}
\resizebox{\linewidth}{!}{%
\begin{tikzpicture}[x=1mm,y=-1mm,inner sep=0pt,outer sep=0pt,
    line cap=round,line join=round,text=labInk,
    labPin/.style={draw=labMint,line width=.8pt,
      preaction={draw=black,opacity=.76,line width=1.8pt}},
    labTag/.style={fill=labInk,fill opacity=.92,text opacity=1,
      text=white,rounded corners=1.6pt,inner xsep=1.7mm,
      inner ysep=.95mm,font=\labFont{9.7}{11}\bfseries},
    labHead/.style={anchor=north west,font=\labFont{10.7}{12}\bfseries},
    labText/.style={anchor=north west,align=left,font=\labFont{9.5}{11.7}}]
  \path[use as bounding box] (0,0) rectangle (174,210);
  \def\labPhoto#1#2#3#4#5{%
    \begin{scope}
      \clip[rounded corners=2pt] (#1) rectangle (#2);
      \node at (#3) {#5};
    \end{scope}}
  \labPhoto{0,0}{106,68}{53,34}{106.4}{\includegraphics[width=106.4mm]{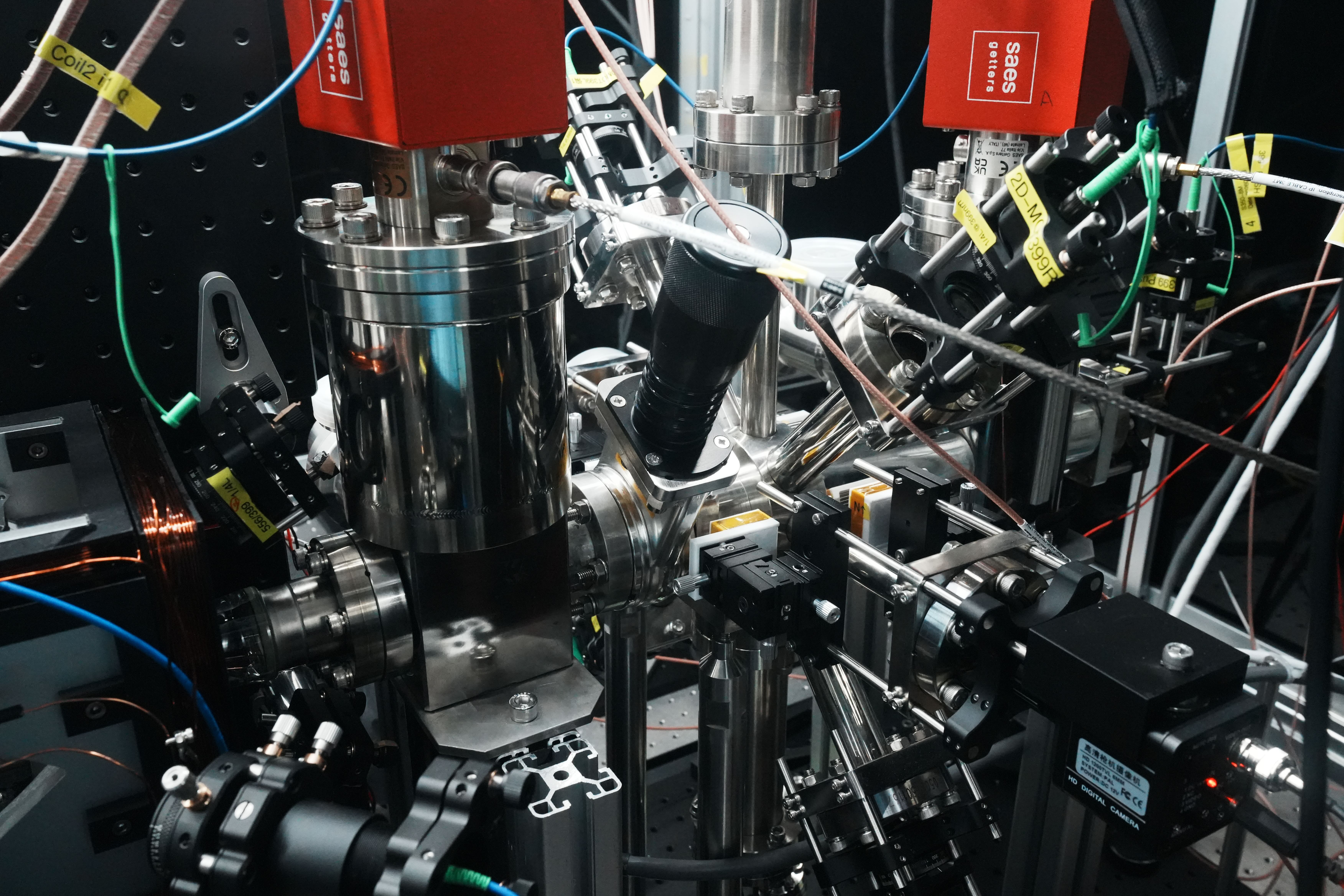}}
  \draw[labPin] (23,7.5)--(23,15)--(48.06,39.39);
  \draw[labPin] (91.16,7.5)--(91.16,43.4)--(91.16,54.88);
  \foreach \x/\y in {48.06/39.39,91.16/54.88}{
    \draw[labPin] (\x,\y) circle (1.4mm);
    \fill[white] (\x,\y) circle (.41mm);}
  \node[labTag,anchor=north west] at (2.2,2.3) {Vacuum chamber};
  \node[labTag,anchor=north east] at (103.8,2.3) {Camera};
  \node[labTag,anchor=south west] at (2.2,65.8) {\textcolor{labMint}{(a)}\enspace Neutral-atom apparatus};
  \draw[labTeal,line width=1.05pt] (111,0.3)--(174,0.3);
  \node[labHead,text=labTeal] at (111,3.4) {In the laboratory};
  \node[labText,text width=62.8mm] at (111,9.9) {Laser beams address atoms inside the vacuum chamber (a). The controller (b) and optics (c) shape the beams. The imaging system (d) records light from the atoms to form the image in (e).};
  \draw[labBlue,line width=1.05pt] (111,32.3)--(174,32.3);
  \node[labHead,text=labBlue] at (111,35.4) {In the I1 simulation};
  \node[labText,text width=62.8mm] at (111,41.9) {The agent reconstructs a drive for a 101.1~MHz AOM from simulated spectra and quadrature measurements. It selects one of eight phases per slot. The 80 slots last $320\,\mu\mathrm{s}$ each. The first phase is fixed at zero.};
  \labPhoto{0,73}{85.25,122}{42.625,97.5}{85.65}{\includegraphics[width=85.65mm]{figures/real-device-images/control.jpeg}}
  \labPhoto{88.75,73}{174,122}{131.375,97.5}{85.65}{\includegraphics[width=85.65mm]{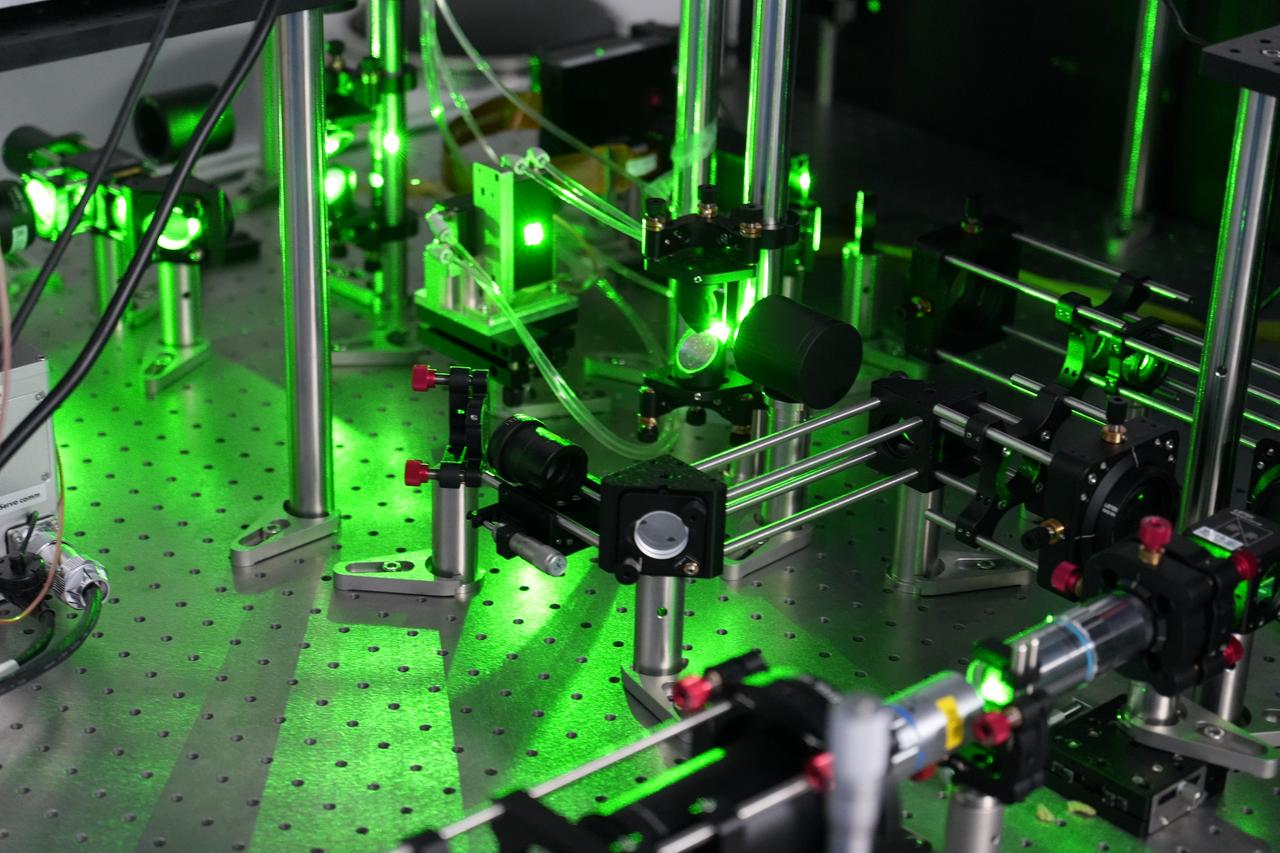}}
  \node[labHead,text=labBlue] at (0,124.6) {(b)\enspace Control electronics};
  \node[labHead,text=labBlue] at (88.75,124.6) {(c)\enspace Optical path};
  \node[labText,text width=84.8mm] at (0,130.1) {The controller sends a radio-frequency (RF) drive signal to the acousto-optic modulator (AOM).};
  \node[labText,text width=84.8mm] at (88.75,130.1) {An acoustic wave in the AOM diffracts the laser beam. The RF phases shape the optical spectrum.};
  \labPhoto{0,143.7}{100.2,195.6}{50.1,169.65}{100.6}{\includegraphics[width=100.6mm]{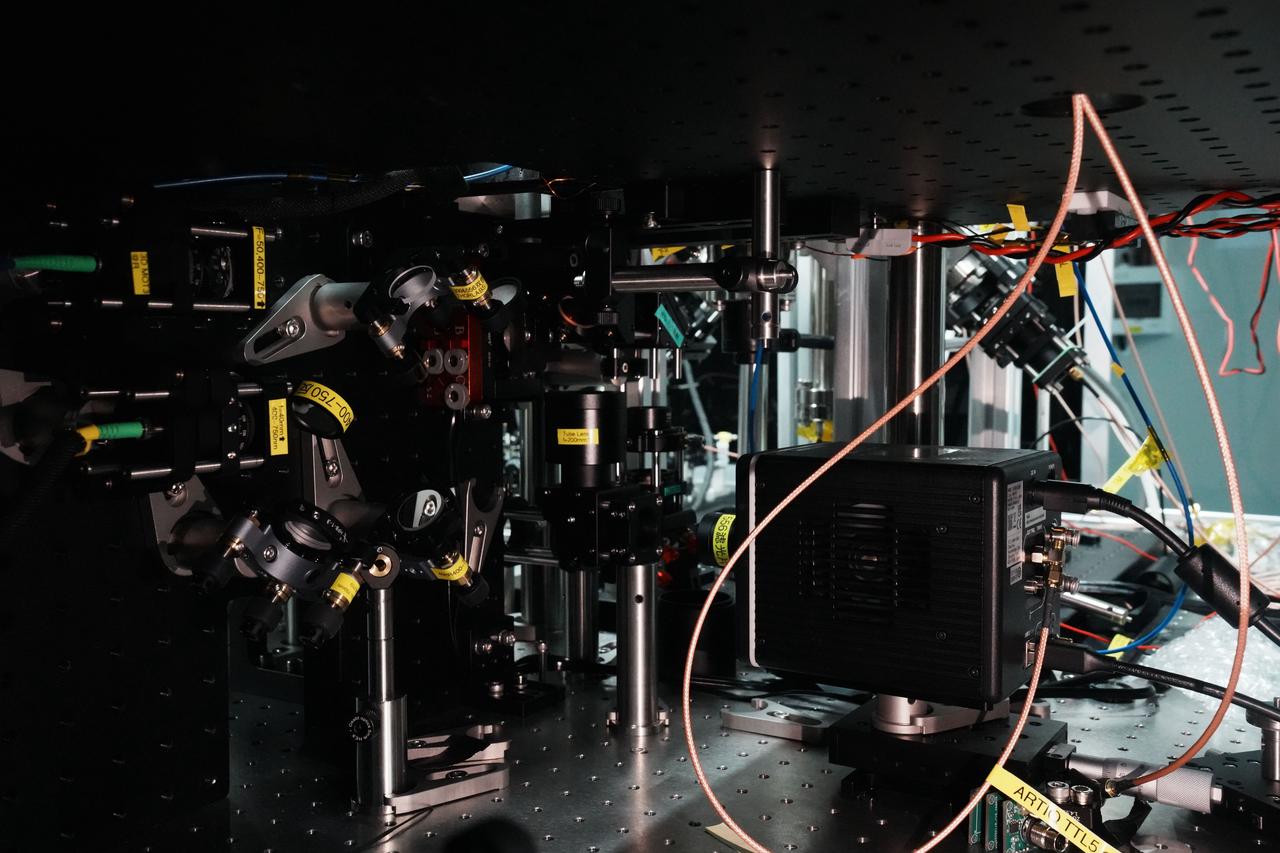}}
  \labPhoto{103.7,143.7}{174,195.6}{142.4,171.7}{88.8}{\includegraphics[width=88.8mm]{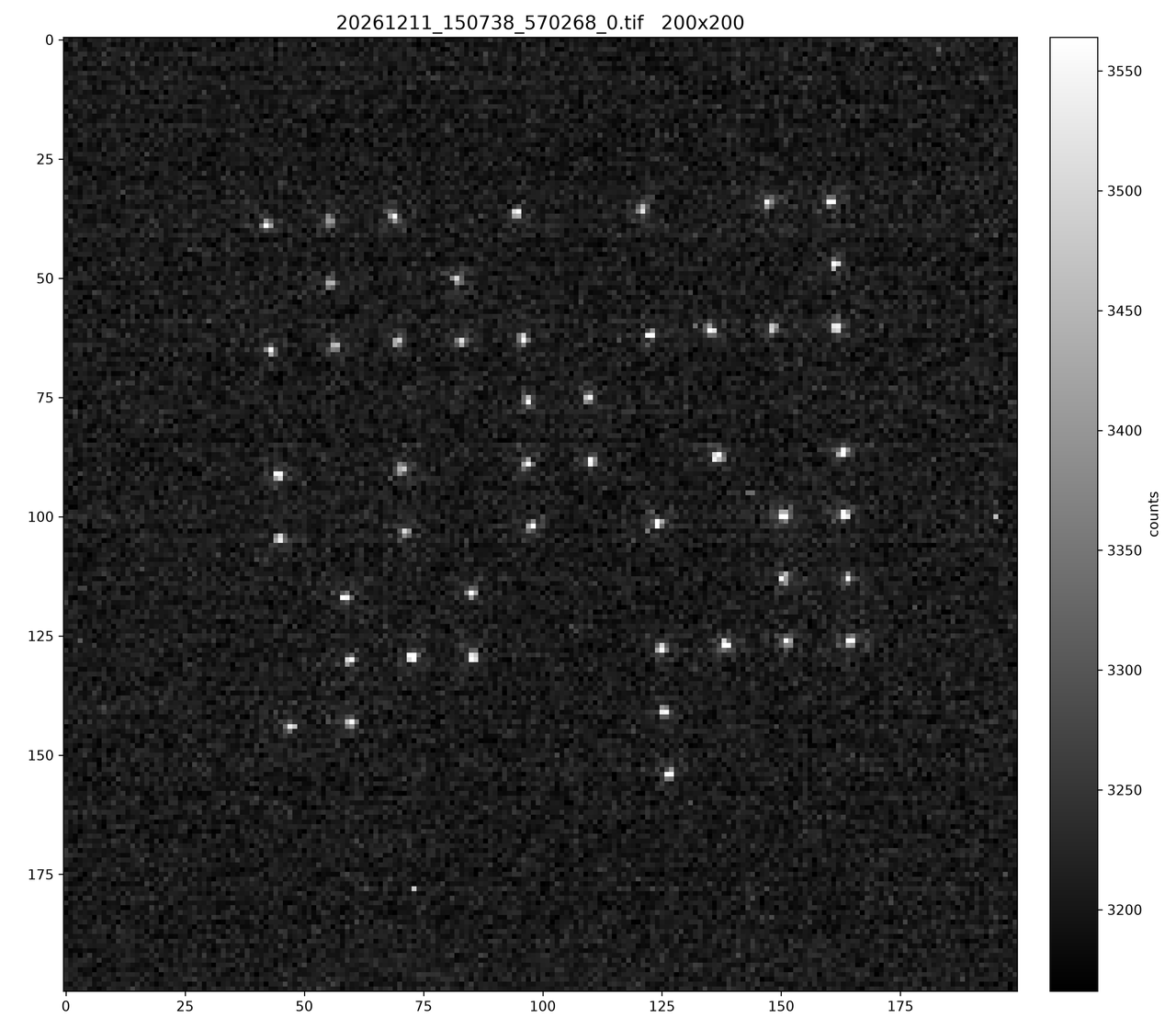}}
  \node[labHead,text=labTeal] at (0,198.2) {(d)\enspace Imaging system};
  \node[labHead,text=labTeal] at (103.7,198.2) {(e)\enspace Atom array};
  \node[labText,text width=99.8mm] at (0,203.7) {The optics collect fluorescence from the atoms and focus it onto the camera so that adjacent sites appear distinct.};
  \node[labText,text width=70mm] at (103.7,203.7) {Bright spots reveal which sites in the array contain atoms.};
\end{tikzpicture}%
}%
\endgroup
\caption{\textbf{Neutral-atom setup in Figure~\ref{fig:everyday-work}.} Task~\hyperref[hbr:H15]{I1} simulates the control step in (b) and (c). The agent must match the target spectrum under receiver drift and predict electrical and optical signals.}
\label{fig:neutral-atom-lab}
\end{minipage}\par

\smallskip
{\footnotesize\noindent\textit{Figure~\ref{fig:everyday-work} (Readout).} Illustrative transmon photo by \href{https://commons.wikimedia.org/wiki/File:24_Transmon_Qubits_Patterned_by_Direct_Write_LASER_Lithography_002.jpg}{Onri Jay Benally (OJB Quantum)} (\href{https://creativecommons.org/licenses/by/4.0/}{CC BY 4.0}, cropped and lightened).\par}

%% file: appendix/app_inventory.tex
\clearpage
\section{Workflow Statistics and Pilot Tasks}
\label{app:inventory}

Table~\ref{tab:release-features} breaks down the results in Table~\ref{tab:frontier} by scientific objective. K1 appears once because all three sampling grids ask for the same frequency and amplitude corrections. Appendix~\ref{app:pilot} describes how the workflows changed after the pilot.

\begin{table}[!ht]
\centering
\caption{\textbf{Workflow statistics for Figure~\ref{fig:release-distributions}.} $\bar s$ is the mean score across all 14 configurations and $n_{\geq 0.5}$ counts configurations with a score of at least 0.5. The last column counts reasoning events for Qwen4 Max with Qwen Code.}
\label{tab:release-features}
\rqTab
\renewcommand{\arraystretch}{1.17}
\begin{tabularx}{\linewidth}{@{}ll>{\raggedright\arraybackslash}Xrrr@{}}
\toprule
\textbf{ID} & \textbf{Mathematical focus} & \textbf{Scientific objective} & $\boldsymbol{\bar s}$ & $\boldsymbol{n_{\geq 0.5}}$ & \textbf{Events}\\
\midrule
\rqGroup{6}{Mathematical modeling and algorithm synthesis (D1--D2)}
\hyperref[hbr:H02]{M2} & Quantum maps & Determine the path dependence of the postselected state. & 0.2287 & 0 & 27\\
\hyperref[hbr:H03]{M3} & Quantum maps & Locate changes in the dimension of the fixed-point set. & 0.1642 & 0 & 23\\
\hyperref[hbr:H23]{M36} & Quantum maps & Recover a stationary state of maximum entropy from observations. & 0.9736 & 14 & 79\\
\hyperref[hbr:H24]{M38} & Quantum maps & Relate fixed points to the readouts of two input states. & 0.8429 & 12 & 44\\
\hyperref[hbr:H04]{A1} & Modular arithmetic & Synthesize 4,096 phases modulo eight using 540 masks. & 0.0977 & 0 & 160\\
\hyperref[hbr:H05]{A2} & Spectral synthesis & Match 3,249 Fourier coefficients with 57 shared phases. & 0.3461 & 3 & 209\\
\hyperref[hbr:H07]{A4} & Subspace fidelity & Design a single encoder for two crystal orientations. & 0.0007 & 0 & 280\\
\rqGroup{6}{Compilation, error correction, and instrument control (D3--D4)}
\hyperref[hbr:H08]{Cp1} & Graph routing & Reduce multiplier depth on a 15-site ring. & \wyk{0.5230} & 6 & 114\\
\hyperref[hbr:H09]{Cp2} & Graph routing & Reduce the depth of a Hamming counter on a $2\times4$ grid. & 0.5000 & 7 & 76\\
\hyperref[hbr:H10]{Cp3} & Graph routing & Reduce the CZ count of a Fredkin circuit on a $2\times3$ grid. & 0.2857 & 4 & 183\\
\hyperref[hbr:H11]{Cp4} & Graph routing & Compile phase estimation for four heavy-hex layouts. & 0.2143 & 4 & 104\\
\hyperref[hbr:H12]{Q1} & Conditioning & Preserve GHZ fidelity while retaining enough shots. & 0.1318 & 0 & 231\\
\hyperref[hbr:H13]{Q2} & Conditioning & Choose preparations and schedules for joint logical readout. & \wyk{0.4055} & 5 & 145\\
\hyperref[hbr:H14]{Q3} & Polynomial algebra & Design cyclic checks that work at three ring sizes. & 0.3734 & 3 & 186\\
\hyperref[hbr:H15]{I1} & Spectral synthesis & Fit 56 spectral rows and quadrature data with one phase table. & 0.4257 & 5 & 204\\
\rqGroup{6}{Measurement inference and calibration (D5--D7)}
\hyperref[hbr:H16]{E1} & Estimation & Infer the phase and two couplings of 15 unlabeled states. & 0.1143 & 0 & 75\\
\hyperref[hbr:H17]{E2} & Estimation & Recover three excitation energies for each of four interactions. & \wyk{0.3214} & 1 & 122\\
\hyperref[hbr:H18]{E3} & Estimation & Predict 207 spin observables and compare circuit depths. & \wyk{0.0594} & 0 & 234\\
\hyperref[hbr:H22]{B1} & Gate fidelity & Calibrate a repeatable CZ gate on three transmon pairs. & 0.0716 & 0 & 220\\
\hyperref[hbr:H19]{K1} & Estimation & Infer frequency and amplitude corrections from scans. & 0.1369 & 0 & 63.7\\
\bottomrule
\end{tabularx}
\end{table}

\rqLead{Mathematical focus and available evidence}
Each workflow has one primary mathematical focus. For example, A2 and I1 both require phases that reproduce a spectrum, one for an algorithm and the other for an instrument. A workflow may use several input formats. Figure~\ref{fig:release-distributions}d counts each format once per workflow, including supplied analysis tools and K1 scans.

\rqLead{Variation across configurations}
\wyk{The multiplier (Cp1) averages 0.5230, compared with 0.5000 for the Hamming counter (Cp2).} On Cp2, seven configurations score 1 and seven score 0. On Cp1, nine configurations score strictly between 0 and 1. Figure~\ref{fig:release-distributions}b groups workflows by mean score, while panel~(g) shows how many configurations reach 0.5 on each workflow.

\rqLead{Reasoning events}
We count events in the first Qwen4 Max trial for each condition and average the three counts for K1. The median is 133.5 events, and six workflows record at least 200. Figure~\ref{fig:release-distributions}f uses bins of width 25. Counts depend on how the harness records searches and retries.
\FloatBarrier

\clearpage
\subsection{From the Pilot to the Evaluated Workflows}
\label{app:pilot}
The pilot and the final evaluation each contain 20 workflows. Their scientific coverage differs. For example, the pilot asked agents to diagnose a scan and extract parameters from a fitted curve in separate tasks. K1 now asks agents to estimate the same two corrections from three versions of each scan. Table~\ref{tab:app-public20} lists the pilot tasks to clarify these changes. Appendix~\ref{app:harbor-cards} describes the workflows used in the experiments.

\begin{table}[!ht]
\centering
\caption{\textbf{The 20 pilot workflows.} IDs refer to the original pilot. The area column maps each task to the seven dimensions in Section~\ref{sec:dataset}. The compilation IDs in parentheses identify instances in Tables~\ref{tab:app-compile-depth} and~\ref{tab:app-compile-cz}.}
\label{tab:app-public20}
\rqTab
\renewcommand{\arraystretch}{1.17}
\begin{tabularx}{\linewidth}{@{}rl>{\raggedright\arraybackslash}p{.25\linewidth}>{\raggedright\arraybackslash}p{.20\linewidth}>{\raggedright\arraybackslash}X@{}}
\toprule
\textbf{ID} & \textbf{Area} & \textbf{Pilot task} & \textbf{Scale or device} & \textbf{Scientific objective}\\
\midrule
\rqGroup{5}{Track A\quad Processor inference, calibration, and compilation (QuSpect)}
8 & D5 & ALE-015\enspace Cluster--Ising & 10 qubits, 102 circuits & Identify the phase of 15 unlabeled states.\\
9 & D5 & ALE-016\enspace Nuclear levels & 12 qubits, 89 circuits & Estimate 12 excitation energies.\\
10 & D5 & ALE-017\enspace XXZ quench & 12 qubits, 33 circuits & Predict 129 statistics after a quench.\\
11 & D6 & Transmon CZ gate & 6 qubits, $10^6$ shots & Calibrate gates on three transmon pairs.\\
12 & D3 & Multiplier (D1) & 15-site ring & Reduce the depth of a reversible multiplier.\\
13 & D3 & Hamming counter (D19) & $2\times4$ grid & Route a counter at low depth.\\
14 & D3 & Fredkin switch (C1) & $2\times3$ grid & Implement a controlled swap with fewer CZ gates.\\
15 & D3 & Phase estimation (C19) & 19-site heavy hex & Reduce the CZ count for phase estimation.\\
16 & D7 & MQCal M1 & 320 test records & Diagnose a scan and decide whether to apply a calibration.\\
17 & D7 & MQCal M7 & 320 test records & Extract five parameters from fitted curves.\\
\rqGroup{5}{Track B\quad Mathematical modeling and algorithm synthesis}
1 & D1 & 36\enspace Deutsch fixed point & 8 instances & Find the fixed point of maximum entropy.\\
2 & D1 & 37\enspace Postselection & 8 instances & Determine Kraus spectra and bounds.\\
3 & D1 & 38\enspace State distinction & 7 instances & Characterize rank collapse and mutual information.\\
4 & D2 & 39\enspace Parity-phase oracle & 900 s & Synthesize an oracle for the prescribed phases.\\
5 & D2 & 40\enspace Two-signal QSP & 900 s & Fit one phase sequence to two signals.\\
6 & D2 & 42\enspace Fault-tolerant QPE & 900 s & Construct controlled powers for phase estimation.\\
7 & D2 & 43\enspace Excited-band encoder & 900 s & Prepare the target subspace.\\
\rqGroup{5}{Track B\quad Instrument control and quantum error correction}
18 & D4 & Atom01\enspace AOM control & Neutral atoms & Reconstruct the drive spectrum offline.\\
19 & D4 & QEC10\enspace Cyclic checks & 3 instances & Design one template for several codes.\\
20 & D4 & QEC01\enspace Bacon--Shor & 3 instances & Choose a qubit layout under device constraints.\\
\bottomrule
\end{tabularx}
\end{table}

\rqLead{Changes in scientific coverage}
The final evaluation retains modeling tasks 36 and 38 and adds two questions about singular limits and changes in dimension. Algorithm synthesis covers tasks 39, 40, and 43. Error correction now includes postselection (Q1) and logical readout (Q2) alongside cyclic code design (Q3). In measurement inference, E2 combines processor observations with simulated evolution, and E3 asks for 207 observables across nine circuits with withheld outcomes.

\FloatBarrier
\clearpage
\subsection{Compilation Tasks in the Pilot Pool}
\label{app:compiler-pool}
Six circuit--device pairs appear in both tables, giving 34 distinct pairs across 40 instances. For example, the Hamming counter appears as D19 and C15. The pilot included only D19. Each row compares Qiskit at optimization level 3 ($B$) with the research compiler ($C$). Shading marks pilot instances and diamonds mark candidates for the first rotation.

\begin{table}[!ht]
\centering
\caption{\textbf{Circuit depth in layers.} The ratio $C/B$ gives the fraction of baseline depth retained.}
\label{tab:app-compile-depth}
\footnotesize
\renewcommand{\arraystretch}{1.025}
\setlength{\tabcolsep}{2.5pt}
\begin{tabular*}{.991\linewidth}{@{\extracolsep{\fill}}ll lrrrl@{}}
\toprule
\textbf{ID} & \textbf{Circuit (qubits)} & \textbf{Device} & $\boldsymbol{B}$ & $\boldsymbol{C}$ & $\boldsymbol{C/B}$ & \textbf{Split}\\
\midrule
\rowcolor{wbPale} D1 & Multiplier (15) & 15-site ring & 484 & 254 & 0.525 & \textbf{Pilot 12} \\
D2 & Large adder (18) & 19-site heavy hex & 268 & 145 & 0.541 & Held out \\
D3 & VBE adder (13) & 19-site heavy hex & 173 & 99 & 0.572 & Held out$^\diamond$ \\
D4 & Exact phase estimation (10) & 10-site ring & 203 & 121 & 0.596 & Held out \\
D5 & Random graph state (16) & 16-site line & 99 & 60 & 0.606 & Held out$^\diamond$ \\
D6 & Pairwise controlled swaps (10) & 10-site line & 76 & 47 & 0.618 & Held out \\
D7 & 2D wave, Givens rotation (6) & 6-site line & 278 & 172 & 0.619 & Held out$^\diamond$ \\
D8 & High-bit adder with uncomputation (6) & $2\times3$ grid & 102 & 65 & 0.637 & Held out \\
D9 & Draper adder (12) & 19-site heavy hex & 223 & 147 & 0.659 & Held out$^\diamond$ \\
D10 & Approximate phase estimation (12) & 12-site ring & 259 & 174 & 0.672 & Held out \\
D11 & Multiplier (12) & 12-site line & 1310 & 899 & 0.686 & Held out$^\diamond$ \\
D12 & HHL (6) & 19-site heavy hex & 123 & 87 & 0.707 & Held out \\
D13 & Quantum memory (20) & 20-site ring & 381 & 270 & 0.709 & Held out$^\diamond$ \\
D14 & Dipolar XY evolution (10) & 10-site line & 433 & 310 & 0.716 & Held out \\
D15 & Hidden linear function (14) & 14-site ring & 174 & 126 & 0.724 & Held out$^\diamond$ \\
D16 & Controlled-swap tree (14) & 14-site ring & 164 & 119 & 0.726 & Held out \\
D17 & Weighted adder (16) & 19-site heavy hex & 2315 & 1736 & 0.750 & Held out$^\diamond$ \\
D18 & Grover search (7) & $2\times4$ grid & 2302 & 1813 & 0.788 & Held out \\
\rowcolor{wbPale} D19 & One-hot Hamming counter (7) & $2\times4$ grid & 93 & 74 & 0.796 & \textbf{Pilot 13} \\
D20 & QSVT sign phase (6) & 6-site ring & 157 & 131 & 0.834 & Held out \\
\bottomrule
\end{tabular*}
\end{table}

\begin{table}[!ht]
\centering
\caption{\textbf{Number of CZ gates.} The ratio $C/B$ gives the fraction of baseline CZ gates retained.}
\label{tab:app-compile-cz}
\footnotesize
\renewcommand{\arraystretch}{1.025}
\setlength{\tabcolsep}{2.5pt}
\begin{tabular*}{.991\linewidth}{@{\extracolsep{\fill}}ll lrrrl@{}}
\toprule
\textbf{ID} & \textbf{Circuit (qubits)} & \textbf{Device} & $\boldsymbol{B}$ & $\boldsymbol{C}$ & $\boldsymbol{C/B}$ & \textbf{Split}\\
\midrule
\rowcolor{wbPale} C1 & Fredkin switch (6) & $2\times3$ grid & 40 & 20 & 0.500 & \textbf{Pilot 14} \\
C2 & 2D wave, phase gate (8) & 8-site line & 173 & 93 & 0.538 & Held out \\
C3 & QEC9XZ (17) & 19-site heavy hex & 91 & 52 & 0.571 & Held out$^\diamond$ \\
C4 & VBE adder (13) & 19-site heavy hex & 131 & 77 & 0.588 & Held out \\
C5 & Sherrington--Kirkpatrick QAOA (10) & 10-site line & 318 & 195 & 0.613 & Held out$^\diamond$ \\
C6 & Satisfiability (11) & $3\times4$ grid & 389 & 241 & 0.620 & Held out \\
C7 & RGQFT multiplier (12) & 12-site ring & 712 & 454 & 0.638 & Held out$^\diamond$ \\
C8 & Global CZ (16) & 19-site heavy hex & 230 & 153 & 0.665 & Held out \\
C9 & High-bit adder with a dirty ancilla (7) & 19-site heavy hex & 42 & 29 & 0.690 & Held out$^\diamond$ \\
C10 & Weighted adder (16) & 16-site line & 2190 & 1523 & 0.695 & Held out \\
C11 & Modular adder (12) & $3\times4$ grid & 129 & 92 & 0.713 & Held out$^\diamond$ \\
C12 & Grover search (7) & 7-site line & 2278 & 1698 & 0.745 & Held out \\
C13 & Approximate phase estimation (12) & 12-site line & 241 & 187 & 0.776 & Held out$^\diamond$ \\
C14 & Multiplier (12) & 19-site heavy hex & 762 & 600 & 0.787 & Held out \\
C15 & One-hot Hamming counter (7) & $2\times4$ grid & 60 & 48 & 0.800 & Held out$^\diamond$ \\
C16 & Dipolar XY evolution (10) & 10-site line & 409 & 333 & 0.814 & Held out \\
C17 & Draper adder (12) & 19-site heavy hex & 178 & 147 & 0.826 & Held out$^\diamond$ \\
C18 & Pairwise controlled swaps (10) & 10-site line & 70 & 58 & 0.829 & Held out \\
\rowcolor{wbPale} C19 & Exact phase estimation (10) & 19-site heavy hex & 149 & 124 & 0.832 & \textbf{Pilot 15} \\
C20 & QSVT sign phase (6) & 6-site ring & 84 & 71 & 0.845 & Held out \\
\bottomrule
\end{tabular*}
\end{table}

\clearpage
\subsection{Calibration Tasks and Pilot Selection}
\label{app:reserve}
One scan can support several tasks, from assessing whether a fit is possible to choosing the next measurement. The 47,840 examples across the training, validation, and test splits of the 16 tasks in Table~\ref{tab:app-mqcal} therefore count repeated uses of a scan. The current K1 workflow uses 420 cases, each observed on three grids.

\begin{table}[!ht]
\centering
\caption{\textbf{Calibration tasks considered for the pilot.} These \mqcal{} IDs are independent of the modeling IDs. The test set contains individual records except for M9 and M10, where each example is an eight-stage trajectory. A dash indicates that the task has no fixed set of classes.}
\label{tab:app-mqcal}
\rqTab
\renewcommand{\arraystretch}{1.17}
\begin{tabularx}{\linewidth}{@{}ll>{\raggedright\arraybackslash}Xcr@{}}
\toprule
\textbf{ID} & \textbf{Task} & \textbf{Decision or inference} & \textbf{Classes} & \textbf{Test size}\\
\midrule
\rqGroup{5}{Selected for the pilot}
M1 & Calibration decision & Diagnose the scan and choose an action. & 9 & 320\\
M7 & Parameter extraction & Read the parameters from a fitted curve. & -- & 320\\
\rqGroup{5}{Reserved for further evaluation}
M2 & Measurement triage & Identify the measurement and its relevant fields. & 3 & 320\\
M3 & Next measurement & Choose the next step from the raw observations. & 3 & 320\\
M4 & Evidence sufficiency & Decide whether the raw scan supports a conclusion. & 3 & 320\\
M5 & Fit outcome & Classify the result of the fit. & 4 & 320\\
M6 & Parameter reliability & Assess the reliability of the fitted parameters. & 3 & 320\\
M8 & Parameter uncertainty & Identify parameters the raw scan cannot resolve. & -- & 320\\
M9 & Calibration sequence & Order the calibration steps from fitted curves. & -- & 40\\
M10 & Calibration sequence & Order the calibration steps from raw scans. & -- & 40\\
M15 & Data acquisition & Diagnose acquisition issues from raw measurements. & 3 & 320\\
M16 & Calibration diagnosis & Infer the calibration issue from a fitted curve. & 9 & 320\\
\rqGroup{5}{Open responses requiring further agreement among annotators}
M11--M14 & Physical interpretation & Explain features of raw scans and fitted curves. & -- & $4\times320$\\
\bottomrule
\end{tabularx}
\end{table}

\begin{table}[!ht]
\centering
\caption{\textbf{Candidates outside the pilot.} The first six rows account for 66 of the 86 original candidates. The final row lists three prototypes that the contributors tracked separately.}
\label{tab:app-disposition}
\rqTab
\renewcommand{\arraystretch}{1.15}
\begin{tabularx}{\linewidth}{@{}>{\raggedright\arraybackslash}p{.25\linewidth}r>{\raggedright\arraybackslash}p{.18\linewidth}>{\raggedright\arraybackslash}X@{}}
\toprule
\textbf{Candidate group} & \textbf{Count} & \textbf{Status} & \textbf{Reason}\\
\midrule
Compilation & 36 & Held out & The pool retains 18 tasks for each compilation objective.\\
Other scan tasks & 14 & Expansion & Ten extend the set of decisions. Four require further agreement among annotators.\\
Synthesis task 41 & 1 & Expansion & The shared propagator complements the selected signal-processing task.\\
QEC05, 08, 09, and 12 & 4 & Reserve & These versions required further review.\\
FPGA control tasks 1 and 2 & 2 & Separate track & These tasks require a commercial design tool.\\
ALE-013 and early drafts & 9 & Retired or returned & Contributors retired ALE-013 and returned eight theory and error correction tasks for revision.\\
\midrule
\textbf{Outside the pilot} & \textbf{66} & \multicolumn{2}{l}{36 held out, 15 for expansion, and 15 screened out.}\\
\midrule
ALE-012, 018, and 020 & 3 & Separate records & Two remained in reserve. A problem with the archived data prevented evaluation of ALE-020.\\
\bottomrule
\end{tabularx}
\end{table}

\rqLead{Selection of pilot tasks}
Of 86 candidates, 71 passed the initial review. Contributors selected 20 for the pilot, held out 36 compilation instances, and retained 15 tasks for expansion (Table~\ref{tab:app-disposition}).
\FloatBarrier

%% file: appendix/app_task_cards.tex
\definecolor{rqTabBlue}{HTML}{617F9F}
\newcommand{\rqCardText}{\fontsize{9.7}{12}\selectfont}
\newcommand{\rqCardNote}{\fontsize{8.8}{10.6}\selectfont}
\definecolor{rqTabBorder}{HTML}{A5B6C8}
\newtcolorbox{rqCardFrame}[2][]{enhanced,boxrule=.5pt,arc=2.7pt,
 colframe=rqTabBorder,colback=white,coltitle=white,fonttitle=\bfseries\large,
 attach boxed title to top left={xshift=10pt,yshift=-9.5pt},
 boxed title style={enhanced,colback=rqTabBlue,colframe=rqTabBlue,
 boxrule=0pt,arc=1.7pt,boxsep=0pt,left=8pt,right=8pt,top=3.8pt,bottom=3.8pt},
 title={#2},shadow={1.8pt}{-1.9pt}{0pt}{black!10},
 boxsep=0pt,left=11pt,right=11pt,top=16pt,bottom=10pt,
 before skip=11pt,after skip=2pt,
 before upper={\raggedright\rqCardText\setlength{\parskip}{4.1pt}\setlength{\parindent}{0pt}},
 #1}
\def\rqBookmark#1\quad#2\relax{\pdfbookmark[2]{#1 - #2}{rq.card.#1}}
\newenvironment{rqCard}[2][]{%
 \rqBookmark#2\relax
 \begin{rqCardFrame}[#1]{#2}%
}{\end{rqCardFrame}}
\newcommand{\rqField}[1]{\par\vspace{4pt}\noindent{\color{wbBlue}\bfseries #1\enspace
 \leaders\hrule height .45pt\hfill\kern0pt}\par\nobreak}
\newcommand{\rqMeta}[2]{\noindent{\rqCardNote\textcolor{wbSlate}{#1}\hfill #2}\par}
\newcommand{\rqPair}[4]{\par\noindent
 \begin{minipage}[t]{.482\linewidth}\vspace{0pt}\raggedright\rqCardText\setlength{\parskip}{4pt}\rqField{#1}#2\end{minipage}\hfill%
 \begin{minipage}[t]{.482\linewidth}\vspace{0pt}\raggedright\rqCardText\setlength{\parskip}{4pt}\rqField{#3}#4\end{minipage}\par}
\newcommand{\rqJump}[1]{\hyperref[hbr:#1]{\textbf{#1}}}

\input{appendix/app_harbor_cards}

%% file: appendix/app_harbor_cards.tex
\FloatBarrier
\clearpage
\section{Scientific Task Cards}
\label{app:harbor-cards}\label{app:task-cards}
\begingroup
\setlength{\parindent}{0pt}
\newcommand{\HbrBack}{\hyperref[tab:package-index]{Task index}}
\newcommand{\rqChartText}{\fontfamily{phv}\fontsize{7}{8}\selectfont}
\definecolor{rqArchive}{HTML}{204F9F}
\definecolor{rqOther}{HTML}{B32B46}
\definecolor{rqNavy}{HTML}{142D59}
\definecolor{rqSea}{HTML}{187563}
\newcommand{\HbrChart}[2]{%
  \draw[rqNavy!36,line width=.26pt] (0,91)--(189,91) (203,91)--(392,91);
  \node[anchor=west,text=rqNavy,font=\rqChartText\bfseries] at (0,98) {#1};
  \node[anchor=west,text=rqNavy,font=\rqChartText\bfseries] at (203,98) {Reading the measurements};
  \node[anchor=west,text width=185pt,align=left,font=\rqCardNote] at (203,45) {#2};}
\newcommand{\rqCardPage}[3]{%
  \clearpage
  \markboth{#1}{\thesection\quad SCIENTIFIC TASK CARDS}%
  \noindent{\large\bfseries\color{wbBlue}#2\par}\smallskip
  #3\par\medskip}
\newcommand{\rqCardInfo}[3]{\rqMeta{\textbf{#1}\enspace$\cdot$\enspace #2\enspace$\cdot$\enspace #3}{\HbrBack}}
\newcommand{\rqNextCard}{\par\vspace{16pt}}
The 22 cards describe 20 workflows. Each pair highlights a scientific decision shared by two tasks. For example, H07 and H22 both require pulse design, but only H22 lets the agent collect new measurements. The three cards for K1 describe the same calibration problem under different sampling conditions.

\begin{table}[!ht]
\centering
\caption{Task index for \mqbench{}. Cards are grouped by domain. Each card ID links to its description.}
\label{tab:package-index}
\fontsize{9.5}{11.5}\selectfont\setlength{\tabcolsep}{2pt}\renewcommand{\arraystretch}{1.30}
\begin{tabular*}{\linewidth}{@{\extracolsep{\fill}}lllr@{}}
\toprule
\textbf{Card} & \textbf{Workflow} & \textbf{Scientific task} & \textbf{Page}\\
\midrule
\rqGroup{4}{D1\quad Quantum modeling}
\rqJump{H02} & M2 & Postselection at a singular limit & \pageref{hbr:H02}\\
\rqJump{H03} & M3 & Changes in the dimension of a fixed set & \pageref{hbr:H03}\\
\rqJump{H23} & M36 & Conditioned Deutsch fixed points & \pageref{hbr:H23}\\
\rqJump{H24} & M38 & Labeled readout of Deutsch states & \pageref{hbr:H24}\\
\rqGroup{4}{D2\quad Algorithm synthesis}
\rqJump{H04} & A1 & Parity-phase oracle synthesis & \pageref{hbr:H04}\\
\rqJump{H05} & A2 & Two-signal interference synthesis & \pageref{hbr:H05}\\
\rqJump{H07} & A4 & Excited-band encoding & \pageref{hbr:H07}\\
\rqGroup{4}{D3\quad Hardware-aware compilation}
\rqJump{H08} & Cp1 & Multiplier on a 15-site ring & \pageref{hbr:H08}\\
\rqJump{H09} & Cp2 & Hamming counter on a grid & \pageref{hbr:H09}\\
\rqJump{H10} & Cp3 & Fredkin switching on a grid & \pageref{hbr:H10}\\
\rqJump{H11} & Cp4 & Phase estimation on a heavy-hex device & \pageref{hbr:H11}\\
\rqGroup{4}{D4\quad Error correction and instrument control}
\rqJump{H12} & Q1 & GHZ parity-check postselection & \pageref{hbr:H12}\\
\rqJump{H13} & Q2 & Logical Pauli preparations & \pageref{hbr:H13}\\
\rqJump{H14} & Q3 & Cyclic CSS check templates & \pageref{hbr:H14}\\
\rqJump{H15} & I1 & AOM phase-table reconstruction & \pageref{hbr:H15}\\
\rqGroup{4}{D5\quad Inference from measurement records}
\rqJump{H16} & E1 & Cluster--Ising phase inference & \pageref{hbr:H16}\\
\rqJump{H17} & E2 & Nuclear excitation spectroscopy & \pageref{hbr:H17}\\
\rqJump{H18} & E3 & Prediction after an XXZ quench & \pageref{hbr:H18}\\
\rqGroup{4}{D6\quad Adaptive gate calibration}
\rqJump{H22} & B1 & Cold-start transmon CZ calibration & \pageref{hbr:H22}\\
\rqGroup{4}{D7\quad Calibration from archived scans}
\rqJump{H19} & K1 / Base & Full-grid joint calibration & \pageref{hbr:H19}\\
\rqJump{H20} & K1 / Uniform13 & Uniform sparse calibration & \pageref{hbr:H20}\\
\rqJump{H21} & K1 / Design13 & Designed sparse calibration & \pageref{hbr:H21}\\
\bottomrule
\end{tabular*}
\end{table}

\renewcommand{\rqCardText}{\fontsize{11}{14.1}\selectfont}
\rqCardPage{H02\quad H03}{Singularities in quantum models}{A small parameter change can alter which physical states are possible. M2 asks whether a conditional state has a unique limit. M3 asks which coherences a unitary can preserve when its eigenvalues coincide.}

\phantomsection\label{hbr:H02}
\begin{rqCard}{H02\quad Postselection at a singular limit}
\rqCardInfo{M2}{D1}{Asymptotic analysis}
A postselected circuit acts through $K(x,y)=\mathrm{diag}(\sin x,\sin y)$. At the origin, postselection succeeds with probability zero and the conditional state is undefined. Can two paths toward this point nevertheless give distinct limiting states?
\rqPair{Given}{%
Complex input amplitudes, parameter values, and paths of the form $x=as^m$ and $y=bs^n$ as $s\to0^+$. The two diagonal entries can vanish at different rates.
}{Requested result}{%
For each sample, give the operator, success probability, and conditional state when defined. For each path, report the limiting state and the leading term $cs^q$ of the success probability.
}
\end{rqCard}

\rqNextCard
\phantomsection\label{hbr:H03}
\begin{rqCard}{H03\quad Changes in the dimension of a fixed set}
\rqCardInfo{M3}{D1}{Exact enumeration}
A diagonal unitary $U(t)=\mathrm{diag}(e^{ik_jt})$ can leave additional coherences unchanged when its eigenvalues coincide. Several pairs can coincide at the same instant. Determine how these events change the affine dimension of the set of trace-one states satisfying $U(t)\rho U(t)^\dagger=\rho$.
\rqPair{Given}{%
An integer frequency list for each unitary family and one normalized period $0\leq u=t/(2\pi)<1$. A collision can occur between adjacent samples on a time grid.
}{Requested result}{%
List all collision times as reduced fractions. Identify the colliding pairs and give the dimension at each event and on every intervening interval. Account for all roots for each pair.
}
\end{rqCard}

\rqCardPage{H23\quad H24}{What a fixed point tells us}{A quantum channel can admit several stationary states. One workflow asks how observations narrow that set. The other asks what a measurement can reveal about the preparation even when the stationary state stays the same.}

\phantomsection\label{hbr:H23}
\begin{rqCard}{H23\quad Conditioned Deutsch fixed points}
\rqCardInfo{M36}{D1}{Constrained state recovery}
Find the maximum-entropy stationary state of a Deutsch channel consistent with the observations. Even a branch with very small probability can restrict the stationary states, making it important to distinguish weak mixing from the complete absence of mixing.
\rqPair{Given}{%
The dynamics of the channel and its input state. In the conditioned cases, the agent also receives a support constraint and the means of two observables on an eight-dimensional system.
}{Requested result}{%
Give the stationary state and the output of the chronology-respecting system. Report the fixed-point residual, entropy in bits, and affine dimension after imposing the linear constraints.
}
\end{rqCard}

\rqNextCard
\phantomsection\label{hbr:H24}
\begin{rqCard}{H24\quad Labeled readout of Deutsch states}
\rqCardInfo{M38}{D1}{State distinction}
Two instruments can select the same stationary state while producing different correlations between a preparation label and a measurement outcome. Determine how much information about the label survives in the readout.
\rqPair{Given}{%
A circuit with a labeled preparation and a specified readout. Variants change the dynamics near an endpoint where a small leakage can connect previously separate classes of states.
}{Requested result}{%
Compute the shared fixed point, output state, and residual. For a labeled instrument, give the fixed-set dimension, the $2\times2$ joint distribution of label and readout, and their mutual information in bits.
}
\end{rqCard}

\rqCardPage{H04\quad H05}{Reconstructing a phase program}{These workflows specify the behavior of a circuit and ask the agent to recover its controls. A1 provides a phase for each basis input. A2 provides the interference pattern produced by two branches that share a single program.}

\phantomsection\label{hbr:H04}
\begin{rqCard}{H04\quad Parity-phase oracle synthesis}
\rqCardInfo{A1}{D2}{Discrete gate synthesis}
Synthesize a 12-qubit diagonal oracle from its phase table using as few $T$ rotations as possible. A circuit that acts correctly on the populations of individual basis states can still alter relative phases in a superposition.
\rqPair{Given}{%
The phases of all 4,096 basis inputs in units of $\pi/4$ and a catalog of 540 parity masks. Each enabled mask applies an odd parity rotation. The device also supports diagonal Clifford corrections.
}{Requested result}{%
Choose distinct native masks and specify the power of $S$ on each wire and the pairs coupled by CZ gates. The resulting circuit must reproduce the relative phases across all basis inputs.
}
\end{rqCard}

\rqNextCard
\phantomsection\label{hbr:H05}
\begin{rqCard}{H05\quad Two-signal interference synthesis}
\rqCardInfo{A2}{D2}{Discrete inverse problem}
Two coherent branches read the same phase registers in different orders. Recover a common schedule from the complex interference fringe. Its magnitude alone leaves the relative phase of the two branches undetermined.
\rqPair{Given}{%
A sequence with 28 occurrences of each signal, the permutation for the second branch, the two arm offsets, and a complex spectrum with 3,249 Fourier coefficients.
}{Requested result}{%
Specify 57 digital phase settings on a grid of 64 ticks per turn. Both branches use this sequence, with the second branch reading the settings in the prescribed order.
}
\end{rqCard}

\rqCardPage{H07\quad H22}{Designing pulses with incomplete information}{When can an agent use another measurement to resolve uncertainty? In A4 it must commit to a pulse sequence before learning the crystal orientation. In B1 it can use a simulated device to decide what to measure next.}

\phantomsection\label{hbr:H07}
\begin{rqCard}{H07\quad Excited-band encoding}
\rqCardInfo{A4}{D2}{Subspace preparation}
Prepare a four-dimensional excited band in a ten-site system with five particles. The crystal can assume either of two orientations, each with its own Hamiltonian and phase response. A single pulse program must work in both orientations.
\rqPair{Given}{%
Two Hamiltonians in the 252-dimensional particle sector, a target energy window, four initial configurations, and a library of 20 couplers that conserve particle number.
}{Requested result}{%
Choose a coupler and polarity for each of 35 pulse slots. In each orientation, the four resulting states should span the target band. The basis within that band may vary.
}
\end{rqCard}

\rqNextCard
\phantomsection\label{hbr:H22}
\begin{rqCard}{H22\quad Cold-start transmon CZ calibration}
\rqCardInfo{B1}{D6}{Interactive digital twin}
Calibrate a repeatable CZ gate on three pairs of transmons after a simulated cooldown. The agent must allocate its experiments among learning the readout, tuning the controls, and investigating errors that accumulate under repeated pulses.
\rqPair{Given}{%
Nominal parameters for six transmons and in-phase and quadrature samples from each requested experiment. All three pairs share a budget of one million shots and 1.25 simulated hours.
}{Requested result}{%
For each pair, specify three control waveforms and two virtual $Z$ phases. Each waveform comprises 60 samples spaced 1~ns apart, followed by 20~ns at zero drive.
}
\end{rqCard}

\rqCardPage{H08\quad H09}{Scheduling gates on a sparse device}{A physical layout determines which operations can run in parallel. Both workflows allow different input and output placements, but only the grid offers a spare qubit for routing.}

\phantomsection\label{hbr:H08}
\begin{rqCard}{H08\quad Multiplier on a 15-site ring}
\rqCardInfo{Cp1}{D3}{Circuit depth}
Compile a reversible multiplier onto a ring with one physical site per logical qubit. Moving two qubits closer may shorten a later interaction while delaying an independent sequence elsewhere. The objective is to shorten the longest chain of dependent gates.
\rqPair{Given}{%
A 15-qubit multiplier and the 15 edges of a ring, including the edge joining the first and last sites. Single-qubit $U_3$ gates and adjacent CZ gates have equal duration.
}{Requested result}{%
Give the initial and final layouts and a native circuit that implements the full multiplier up to a global phase. Gates on disjoint wires can occupy the same layer.
}
\end{rqCard}

\rqNextCard
\phantomsection\label{hbr:H09}
\begin{rqCard}{H09\quad Hamming counter on a grid}
\rqCardInfo{Cp2}{D3}{Circuit depth}
A reversible circuit records the Hamming weight in a one-hot register, applies coherent spin pulses, and then reverses the counting step. The routing must preserve the spin evolution through the inverse counting step.
\rqPair{Given}{%
The seven-qubit circuit and a $2\times4$ grid. The pulse sequence includes longitudinal fields and conditional shifts. A spare physical qubit starts in the zero state.
}{Requested result}{%
Find a shallow circuit of $U_3$ and adjacent CZ gates. Specify the input and output placements, preserve the complete spin evolution, and return the spare qubit to zero for every input.
}
\end{rqCard}

\rqCardPage{H10\quad H11}{Routing entangling gates}{Two circuits can produce the same output probabilities while acting differently on a superposition. Both tasks ask the agent to reduce the number of CZ gates while preserving the coherent action of the source circuit.}

\phantomsection\label{hbr:H10}
\begin{rqCard}{H10\quad Fredkin switching on a grid}
\rqCardInfo{Cp3}{D3}{Entangling gates}
Logical qubit 4 controls a sequence of exchanges on a six-qubit register. Calibrated Pauli couplings also mix amplitudes within each control sector, so the swaps alone capture only part of the transformation.
\rqPair{Given}{%
The switching circuit, its terminal evolution, and the coupling graph of a $2\times3$ grid. All six sites carry logical qubits, and each CZ gate acts on neighboring sites.
}{Requested result}{%
Give a native circuit of $U_3$ and CZ gates together with its initial and final placements. Preserve the amplitudes within each sector and the relative phase between sectors.
}
\end{rqCard}

\rqNextCard
\phantomsection\label{hbr:H11}
\begin{rqCard}{H11\quad Phase estimation on a heavy-hex device}
\rqCardInfo{Cp4}{D3}{Topology-dependent routing}
Route four phase-estimation circuits on different configurations of one device. A coupler used in one configuration may be unavailable in another. The target qubit can remain entangled with the counting register throughout the computation.
\rqPair{Given}{%
Four 10-qubit circuits, each paired with a graph of working couplers on a 19-site heavy-hex device. The available gates are single-qubit $U_3$ rotations and CZ gates on the listed edges.
}{Requested result}{%
Provide a circuit and both placements for each graph. Preserve the joint operation on the target and the counting register, returning unused output sites to zero.
}
\end{rqCard}

\rqCardPage{H12\quad H13}{Choosing where to detect errors}{An error-detection scheme determines which experimental runs survive postselection. Q1 fixes a layout across changing noise conditions. Q2 shares state preparations across assays but allows a separate detection schedule for each assay.}

\phantomsection\label{hbr:H12}
\begin{rqCard}{H12\quad GHZ parity-check postselection}
\rqCardInfo{Q1}{D4}{Parity-check placement}
Choose parity measurements for a 192-qubit GHZ state. Each station shares one ancilla among four data qubits and can measure just one adjacent $ZZ$ pair. Correlated errors can make some pairs more informative than others.
\rqPair{Given}{%
Finite-shot calibration records for three simulated devices, each with 48 stations. Six operating profiles vary local heating, correlated errors, and external drive conditions.
}{Requested result}{%
Select one route per station on each device. Reuse the same 48 choices across all six profiles, balancing rejection of faulty preparations against the need to retain useful shots.
}
\end{rqCard}

\rqNextCard
\phantomsection\label{hbr:H13}
\begin{rqCard}{H13\quad Logical Pauli preparations}
\rqCardInfo{Q2}{D4}{Preparation and scheduling}
Seven encoded sources feed a fresh four-qubit bus in each assay. The goal is to suppress an unwanted joint readout. A preparation that helps one assay can affect many others because the same source patch appears in several circuits.
\rqPair{Given}{%
Frame calibrations and noise profiles for 243 source patches, together with the allowed wiring orientations, unwanted outcomes, and exposure counts for 23,866 assays.
}{Requested result}{%
Choose two signed logical Pauli eigenstates per patch from $X\pm$, $Y\pm$, and $Z\pm$. For each assay, select an open, bus-based, or distributed detection schedule.
}
\end{rqCard}

\rqCardPage{H14\quad H15}{Designing a discrete control sequence}{In these two settings, a short list of discrete choices determines a global physical property. Changing a tap in Q3 alters two polynomial supports. Changing a single phase in I1 can affect many frequencies in the optical spectrum.}

\phantomsection\label{hbr:H14}
\begin{rqCard}{H14\quad Cyclic CSS check templates}
\rqCardInfo{Q3}{D4}{Quantum code design}
Construct two sparse polynomial supports for a cyclic Calderbank--Shor--Steane code. Each switch controls a pair of taps, one in each polynomial. Reusing the same switches on rings of different lengths can make previously distinct taps coincide.
\rqPair{Given}{%
Three catalogs of paired shifts, each associated with three ring lengths. The catalogs prescribe support sizes of 48, 54, and 60, respectively, with a fixed tap at zero.
}{Requested result}{%
Give one pair of supports per catalog. Choose a common setting that preserves the required support sizes and encodes a large fraction of the physical qubits on all three rings.
}
\end{rqCard}

\rqNextCard
\phantomsection\label{hbr:H15}
\begin{rqCard}{H15\quad AOM phase-table reconstruction}
\rqCardInfo{I1}{D4}{Instrument control}
Reconstruct a drive program for a 101.1~MHz acousto-optic modulator (AOM) from simulated acquisitions. Receiver drift complicates the connection between the observed spectrum and the phase sequence that the instrument can execute.
\rqPair{Given}{%
Spectral magnitudes on a 161-bin grid, in-phase and quadrature measurements, and instrument settings for 80 time slots of $320\,\mu\mathrm{s}$ each. The first phase is fixed at zero.
}{Requested result}{%
Select one of eight phase codes per slot. Report the timing of the drive and predict the radio-frequency, voltage, and optical readouts at the specified times.
}
\end{rqCard}

\renewcommand{\rqCardText}{\fontsize{10}{12.4}\selectfont}
\rqCardPage{H16\quad H17}{Inferring physical parameters from noisy observations}{In E1 the agent uses labeled states to interpret measurements of a spin chain. In E2 it must separate the energy levels of a nucleus from shifts introduced by the controls.}

\phantomsection\label{hbr:H16}
\begin{rqCard}{H16\quad Cluster--Ising phase inference}
\rqCardInfo{E1}{D5}{Archived processor measurements}
Twelve labeled states of a ten-spin chain provide reference measurements in three bases. For each of 15 unlabeled states, only the staggered counts in those bases are available.
\par\textbf{Requested result.} Infer the Hamiltonian parameters $(h,g)$ and assign each state to the cluster, paramagnetic, or antiferromagnetic phase. Explain how device errors affect the inference.
\par\smallskip
\begingroup\centering
\resizebox{.995\linewidth}{!}{%
\begin{tikzpicture}[wplot,every node/.style={inner sep=1pt,font=\rqChartText,text=wbInk}]
\path[use as bounding box] (0,0) rectangle (392,104);
\HbrChart{Site polarization by phase}{Each curve averages four labeled states with 800 shots per state in the $ZZ$ basis. The alternating signs of the antiferromagnetic curve explain the pronounced staggered signal.}
\begin{scope}[shift={(4,2)},xscale=.95,yscale=.79]
\foreach \y/\val in {21/-1,55/0,89/1}{
  \draw[wgrid,line width=0.18pt,draw=rqNavy!18] (29,\y)--(186,\y);
  \node[anchor=east] at (27,\y) {$\val$};}
\node[rotate=90] at (6,55) {$\langle Z_i\rangle$};
\draw[waxis,line width=0.18pt] (29,93)--(29,17)--(186,17);
\foreach \site in {0,...,9} \node at (34+16.4*\site,11) {\site};
\node at (108,2) {Site $i$};
\draw[rqArchive,line width=0.45pt,solid] plot coordinates {(34.00,47.6688) (50.40,61.3325) (66.80,55.9138) (83.20,47.0100) (99.60,52.8750) (116.00,53.4062) (132.40,57.7413) (148.80,60.5463) (165.20,49.2625) (181.60,63.8825)};
\filldraw[draw=white,line width=0.18pt,fill=rqArchive] (34.00,47.6688) circle (1.35pt);
\filldraw[draw=white,line width=0.18pt,fill=rqArchive] (50.40,61.3325) circle (1.35pt);
\filldraw[draw=white,line width=0.18pt,fill=rqArchive] (66.80,55.9138) circle (1.35pt);
\filldraw[draw=white,line width=0.18pt,fill=rqArchive] (83.20,47.0100) circle (1.35pt);
\filldraw[draw=white,line width=0.18pt,fill=rqArchive] (99.60,52.8750) circle (1.35pt);
\filldraw[draw=white,line width=0.18pt,fill=rqArchive] (116.00,53.4062) circle (1.35pt);
\filldraw[draw=white,line width=0.18pt,fill=rqArchive] (132.40,57.7413) circle (1.35pt);
\filldraw[draw=white,line width=0.18pt,fill=rqArchive] (148.80,60.5463) circle (1.35pt);
\filldraw[draw=white,line width=0.18pt,fill=rqArchive] (165.20,49.2625) circle (1.35pt);
\filldraw[draw=white,line width=0.18pt,fill=rqArchive] (181.60,63.8825) circle (1.35pt);
\draw[rqArchive,line width=0.48pt,solid] (17,101)--(27,101);
\node[anchor=west,text=rqArchive,font=\rqChartText\bfseries] at (29,101) {Cluster};
\draw[rqSea,line width=0.45pt,dashed] plot coordinates {(34.00,47.9875) (50.40,61.0138) (66.80,55.6163) (83.20,57.6138) (99.60,61.1838) (116.00,55.1275) (132.40,53.8100) (148.80,55.0425) (165.20,48.7737) (181.60,64.3287)};
\filldraw[draw=white,line width=0.18pt,fill=rqSea] (34.00,47.9875) ++(0,2.1)--++(2,-3.45)--++(-4,0)--cycle;
\filldraw[draw=white,line width=0.18pt,fill=rqSea] (50.40,61.0138) ++(0,2.1)--++(2,-3.45)--++(-4,0)--cycle;
\filldraw[draw=white,line width=0.18pt,fill=rqSea] (66.80,55.6163) ++(0,2.1)--++(2,-3.45)--++(-4,0)--cycle;
\filldraw[draw=white,line width=0.18pt,fill=rqSea] (83.20,57.6138) ++(0,2.1)--++(2,-3.45)--++(-4,0)--cycle;
\filldraw[draw=white,line width=0.18pt,fill=rqSea] (99.60,61.1838) ++(0,2.1)--++(2,-3.45)--++(-4,0)--cycle;
\filldraw[draw=white,line width=0.18pt,fill=rqSea] (116.00,55.1275) ++(0,2.1)--++(2,-3.45)--++(-4,0)--cycle;
\filldraw[draw=white,line width=0.18pt,fill=rqSea] (132.40,53.8100) ++(0,2.1)--++(2,-3.45)--++(-4,0)--cycle;
\filldraw[draw=white,line width=0.18pt,fill=rqSea] (148.80,55.0425) ++(0,2.1)--++(2,-3.45)--++(-4,0)--cycle;
\filldraw[draw=white,line width=0.18pt,fill=rqSea] (165.20,48.7737) ++(0,2.1)--++(2,-3.45)--++(-4,0)--cycle;
\filldraw[draw=white,line width=0.18pt,fill=rqSea] (181.60,64.3287) ++(0,2.1)--++(2,-3.45)--++(-4,0)--cycle;
\draw[rqSea,line width=0.48pt,dashed] (69,101)--(79,101);
\node[anchor=west,text=rqSea,font=\rqChartText\bfseries] at (81,101) {Paramag.};
\draw[rqOther,line width=0.45pt,solid] plot coordinates {(34.00,25.6112) (50.40,86.0037) (66.80,28.9050) (83.20,82.9225) (99.60,27.8637) (116.00,86.1737) (132.40,22.1687) (148.80,77.9288) (165.20,26.1850) (181.60,87.3850)};
\filldraw[draw=white,line width=0.18pt,fill=rqOther] (34.00,25.6112) ++(-1.15,-1.15) rectangle ++(2.3,2.3);
\filldraw[draw=white,line width=0.18pt,fill=rqOther] (50.40,86.0037) ++(-1.15,-1.15) rectangle ++(2.3,2.3);
\filldraw[draw=white,line width=0.18pt,fill=rqOther] (66.80,28.9050) ++(-1.15,-1.15) rectangle ++(2.3,2.3);
\filldraw[draw=white,line width=0.18pt,fill=rqOther] (83.20,82.9225) ++(-1.15,-1.15) rectangle ++(2.3,2.3);
\filldraw[draw=white,line width=0.18pt,fill=rqOther] (99.60,27.8637) ++(-1.15,-1.15) rectangle ++(2.3,2.3);
\filldraw[draw=white,line width=0.18pt,fill=rqOther] (116.00,86.1737) ++(-1.15,-1.15) rectangle ++(2.3,2.3);
\filldraw[draw=white,line width=0.18pt,fill=rqOther] (132.40,22.1687) ++(-1.15,-1.15) rectangle ++(2.3,2.3);
\filldraw[draw=white,line width=0.18pt,fill=rqOther] (148.80,77.9288) ++(-1.15,-1.15) rectangle ++(2.3,2.3);
\filldraw[draw=white,line width=0.18pt,fill=rqOther] (165.20,26.1850) ++(-1.15,-1.15) rectangle ++(2.3,2.3);
\filldraw[draw=white,line width=0.18pt,fill=rqOther] (181.60,87.3850) ++(-1.15,-1.15) rectangle ++(2.3,2.3);
\draw[rqOther,line width=0.48pt,solid] (134,101)--(144,101);
\node[anchor=west,text=rqOther,font=\rqChartText\bfseries] at (146,101) {AFM};

\end{scope}
\end{tikzpicture}}\par\endgroup
\end{rqCard}

\rqNextCard
\phantomsection\label{hbr:H17}
\begin{rqCard}{H17\quad Nuclear excitation spectroscopy}
\rqCardInfo{E2}{D5}{Processor records and simulated dynamics}
Two identical nucleons occupy a $j=7/2$ shell. Use the control tags and reference spectra to separate the excitation energies from the effects of detuning and storage noise in 74 simulated chains. Earlier processor measurements provide context for the device response.
\par\textbf{Requested result.} For each of four interactions, estimate the excitation energies $E_2$, $E_4$, and $E_6$ in MeV above the $0^+$ ground state. Explain the main sources of uncertainty.
\par\smallskip
\begingroup\centering
\resizebox{.995\linewidth}{!}{%
\begin{tikzpicture}[wplot,every node/.style={inner sep=1pt,font=\rqChartText,text=wbInk}]
\path[use as bounding box] (0,0) rectangle (392,104);
\HbrChart{Pair correlations by CZ count}{The columns show 1, 2, 4, or 8 CZ gates, with 1,000 processor shots per setting. On pair 9--10, the $XX$ correlation changes sign between four and eight gates.}
\begin{scope}[shift={(4,2)},xscale=.95,yscale=.80]
\node at (68,99) {$\langle X_i X_j\rangle$};
\node at (149,99) {$\langle Y_i Y_j\rangle$};
\node at (14,84) {Pair};
\draw[wbSlate,line width=0.27pt] (29,92)--(107,92) (110,92)--(188,92);
\foreach \st/\val in {39/1,58.4/2,77.8/4,97.2/8,120/1,139.4/2,158.8/4,178.2/8}
  \node at (\st,84) {\val};
\foreach \y/\pair in {69/0--1,52/3--4,35/6--7,18/9--10}
  \node at (14,\y) {\pair};
\foreach \x/\y/\shade/\ink/\val in {%
39.0/69/rqNavy!8/wbInk/.08,
58.4/69/rqNavy!68/white/.68,
77.8/69/rqNavy!19/wbInk/.19,
97.2/69/rqNavy!6/wbInk/.06,
120.0/69/rqNavy!92/white/.92,
139.4/69/rqNavy!29/wbInk/.29,
158.8/69/rqNavy!73/white/.73,
178.2/69/rqNavy!81/white/.81,
39.0/52/rqNavy!5/wbInk/.05,
58.4/52/rqNavy!81/white/.81,
77.8/52/rqNavy!7/wbInk/.07,
97.2/52/rqNavy!16/wbInk/.16,
120.0/52/rqNavy!91/white/.91,
139.4/52/rqNavy!12/wbInk/.12,
158.8/52/rqNavy!72/white/.72,
178.2/52/rqNavy!39/wbInk/.39,
39.0/35/rqNavy!3/wbInk/.03,
58.4/35/rqNavy!53/wbInk/.53,
77.8/35/rqNavy!48/wbInk/.48,
97.2/35/rqNavy!26/wbInk/.26,
120.0/35/rqNavy!91/white/.91,
139.4/35/rqNavy!46/wbInk/.46,
158.8/35/rqNavy!40/wbInk/.40,
178.2/35/rqNavy!6/wbInk/.06,
39.0/18/rqNavy!2/wbInk/.02,
58.4/18/rqNavy!43/wbInk/.43,
77.8/18/rqNavy!22/wbInk/.22,
97.2/18/wbRose!54/wbInk/$-$.54,
120.0/18/rqNavy!94/white/.94,
139.4/18/rqNavy!54/wbInk/.54,
158.8/18/rqNavy!27/wbInk/.27,
178.2/18/rqNavy!31/wbInk/.31
}{
  \fill[\shade] (\x-9.24,\y-8) rectangle (\x+9.24,\y+8);
  \node[text=\ink,font=\rqChartText\bfseries] at (\x,\y) {\val};}

\end{scope}
\end{tikzpicture}}\par\endgroup
\end{rqCard}

\rqCardPage{H18\quad H19}{From recorded signals to predictions and controls}{The agent has a fixed set of measurements in both workflows. In E3 it predicts what the processor will measure. In K1 it recommends how to adjust the processor.}

\phantomsection\label{hbr:H18}
\begin{rqCard}{H18\quad Prediction after an XXZ quench}
\rqCardInfo{E3}{D5}{Archived processor measurements}
For a twelve-site XXZ chain, 33 circuits describe the evolution after a quench. The agent receives measurement records for 24 of them from a single processor session. The remaining nine include long evolutions, shallow circuits, and an echo.
\par\textbf{Requested result.} Predict 12 site polarizations and 11 nearest-neighbor correlations for each of the nine circuits, giving 207 predictions of noisy observables.
\par\smallskip
\begingroup\centering
\resizebox{.995\linewidth}{!}{%
\begin{tikzpicture}[wplot,every node/.style={inner sep=1pt,font=\rqChartText,text=wbInk}]
\path[use as bounding box] (0,0) rectangle (392,104);
\HbrChart{Excitations per processor shot}{Ideal exchange preserves six excitations. At $t=2$ with two evolution steps, only 1,224 of the 4,000 shots (30.6\%) contain exactly six ones.}
\begin{scope}[shift={(4,2)},xscale=.95,yscale=.79]
\foreach \y/\val in {21/0,44/400,67/800,90/1200}{
  \draw[wgrid,line width=0.18pt,draw=rqNavy!18] (36,\y)--(187,\y);
  \node[anchor=east] at (34,\y) {\val};}
\node[rotate=90] at (5,58) {Shots};
\draw[waxis,line width=0.18pt] (36,98)--(36,21)--(187,21);
\node at (112,2) {Number of ones $k$};
\node[text=rqSea,font=\rqChartText\bfseries] at (112,100) {1,224};
\foreach \wt in {0,2,...,12} \node at (42.4+11.6*\wt,13) {\wt};
\fill[rqArchive] (50.70,21) rectangle (57.30,21.0575);
\fill[rqArchive] (62.30,21) rectangle (68.90,21.4025);
\fill[rqArchive] (73.90,21) rectangle (80.50,24.4500);
\fill[rqArchive] (85.50,21) rectangle (92.10,37.1575);
\fill[rqArchive] (97.10,21) rectangle (103.70,64.2400);
\fill[rqSea] (108.70,21) rectangle (115.30,91.3800);
\fill[rqArchive] (120.30,21) rectangle (126.90,77.8100);
\fill[rqArchive] (131.90,21) rectangle (138.50,47.5075);
\fill[rqArchive] (143.50,21) rectangle (150.10,30.6600);
\fill[rqArchive] (155.10,21) rectangle (161.70,23.8175);
\fill[rqArchive] (166.70,21) rectangle (173.30,21.5175);

\end{scope}
\end{tikzpicture}}\par\endgroup
\end{rqCard}

\rqNextCard
\phantomsection\label{hbr:H19}
\begin{rqCard}{H19\quad Full-grid joint calibration}
\rqCardInfo{K1 / Base}{D7}{Archived calibration scans}
Each of 420 cases contains 21 spectroscopy, 41 Rabi, and 51 Ramsey samples. Use the spectral peak, the first Rabi half-period, and the Ramsey fringe frequency to calibrate each qubit independently.
\par\textbf{Requested result.} Report the signed drive-frequency correction in kHz and amplitude correction in percent. Also give the total frequency change from the initial scan to the final setting.
\par\smallskip
\begingroup\centering
\resizebox{.995\linewidth}{!}{%
\begin{tikzpicture}[wplot,every node/.style={inner sep=1pt,font=\rqChartText,text=wbInk}]
\path[use as bounding box] (0,0) rectangle (392,104);
\HbrChart{Spectroscopy in the first Base case}{The strongest observed contrast occurs at a frequency offset of $+0.2$~MHz. The line connects the 21 observations. The Rabi and Ramsey scans then refine the pulse settings.}
\begin{scope}[shift={(4,2)},xscale=.95,yscale=.79]
\foreach \level in {0,10,20,30,40,50}{
  \draw[wgrid,line width=0.18pt,draw=rqNavy!18] (34,23+1.43*\level)--(184,23+1.43*\level);
  \node[anchor=east] at (32,23+1.43*\level) {\level};}
\node[rotate=90] at (7,60) {Contrast};
\foreach \freq in {-2,-1,0,1,2}{
  \draw[wgrid,line width=0.18pt,draw=rqNavy!18] (109+37.5*\freq,23)--(109+37.5*\freq,99);
  \node at (109+37.5*\freq,16) {$\freq$};}
\draw[wbSlate,line width=0.29pt] (34,99)--(34,23)--(184,23);
\node at (109,4) {Frequency offset (MHz)};
\draw[rqArchive!85,line width=0.32pt] plot[mark=*,mark size=1.24pt,mark options={draw=white,line width=0.18pt,fill=rqArchive}] coordinates {(34.000,50.246) (41.500,33.498) (49.000,30.502) (56.500,56.201) (64.000,67.182) (71.500,48.307) (79.000,26.918) (86.500,23.000) (94.000,43.754) (101.500,56.894) (109.000,50.680) (116.500,93.345) (124.000,40.384) (131.500,37.422) (139.000,31.692) (146.500,34.018) (154.000,43.986) (161.500,39.604) (169.000,45.802) (176.500,34.869) (184.000,31.899)};

\end{scope}
\end{tikzpicture}}\par\endgroup
\end{rqCard}

\rqCardPage{H20\quad H21}{How much does sample placement matter?}{Uniform13 and Design13 each retain 39 of the 113 observations in every Base case. They differ in where they sample the same three scans. In particular, only 13 of the original 51 Ramsey delays remain available.}

\phantomsection\label{hbr:H20}
\begin{rqCard}{H20\quad Uniform sparse calibration}
\rqCardInfo{K1 / Uniform13}{D7}{Nearly uniform spacing}
Each scan contains 13 approximately equally spaced observations. The spectral peak can fall between samples, and several apparent periods can fit a sparse oscillation. Use the recorded coordinates to identify the first Rabi half-period and the relevant Ramsey frequency.
\par\textbf{Requested result.} For each of the 420 cases, give the signed frequency and amplitude corrections and the total frequency change from the initial scan.
\par\smallskip
\begingroup\centering
\resizebox{.995\linewidth}{!}{%
\begin{tikzpicture}[wplot,every node/.style={inner sep=1pt,font=\rqChartText,text=wbInk}]
\path[use as bounding box] (0,0) rectangle (392,104);
\HbrChart{Uniform13 sampling positions}{Long ticks indicate retained samples and short ticks indicate omitted ones. The gaps between successive Ramsey delays are either 16 or 20~ns.}
\begin{scope}[shift={(4,2)},xscale=.95,yscale=.80]
\node[anchor=west] at (2,93) {Spectrum};
\draw[wbLine,line width=0.26pt] (52,93)--(181,93);
\foreach \pos in {58.450,77.800,90.700,110.050,122.950,142.300,155.200,174.550}\draw[wbLine,line width=0.36pt] (\pos,89.5)--(\pos,96.5);
\foreach \pos in {52.000,64.900,71.350,84.250,97.150,103.600,116.500,129.400,135.850,148.750,161.650,168.100,181.000}\draw[rqArchive,line width=0.70pt] (\pos,86.4)--(\pos,99.6);
\node[anchor=west] at (49,80) {$-2$};
\node[anchor=east] at (184,80) {2 MHz};
\node[text=rqArchive,font=\rqChartText\bfseries] at (116,80) {13 of 21};
\node[anchor=west] at (2,60) {Rabi};
\draw[wbLine,line width=0.26pt] (52,60)--(181,60);
\foreach \pos in {55.225,58.450,64.900,68.125,71.350,77.800,81.025,87.475,90.700,97.150,100.375,103.600,110.050,113.275,119.725,122.950,129.400,132.625,135.850,142.300,145.525,151.975,155.200,161.650,164.875,168.100,174.550,177.775}\draw[wbLine,line width=0.36pt] (\pos,56.5)--(\pos,63.5);
\foreach \pos in {52.000,61.675,74.575,84.250,93.925,106.825,116.500,126.175,139.075,148.750,158.425,171.325,181.000}\draw[rqArchive,line width=0.70pt] (\pos,53.4)--(\pos,66.6);
\node[anchor=west] at (49,47) {0};
\node[anchor=east] at (184,47) {3};
\node[text=rqArchive,font=\rqChartText\bfseries] at (116,47) {13 of 41};
\node[anchor=west] at (2,27) {Ramsey};
\draw[wbLine,line width=0.26pt] (52,27)--(181,27);
\foreach \pos in {54.580,57.160,59.740,64.900,67.480,70.060,75.220,77.800,80.380,85.540,88.120,90.700,93.280,98.440,101.020,103.600,108.760,111.340,113.920,119.080,121.660,124.240,129.400,131.980,134.560,139.720,142.300,144.880,147.460,152.620,155.200,157.780,162.940,165.520,168.100,173.260,175.840,178.420}\draw[wbLine,line width=0.36pt] (\pos,23.5)--(\pos,30.5);
\foreach \pos in {52.000,62.320,72.640,82.960,95.860,106.180,116.500,126.820,137.140,150.040,160.360,170.680,181.000}\draw[rqArchive,line width=0.70pt] (\pos,20.4)--(\pos,33.6);
\node[anchor=west] at (49,14) {0};
\node[anchor=east] at (184,14) {200 ns};
\node[text=rqArchive,font=\rqChartText\bfseries] at (116,14) {13 of 51};

\end{scope}
\end{tikzpicture}}\par\endgroup
\end{rqCard}

\rqNextCard
\phantomsection\label{hbr:H21}
\begin{rqCard}{H21\quad Designed sparse calibration}
\rqCardInfo{K1 / Design13}{D7}{Predetermined nonuniform spacing}
A fixed design selects 13 observations per stage at unequal intervals. The agent must use the actual frequency, amplitude, or delay of each observation. Treating successive samples as equally spaced would distort the apparent oscillation period.
\par\textbf{Requested result.} Estimate the signed drive-frequency correction, amplitude correction, and total frequency change independently for each of the same 420 cases.
\par\smallskip
\begingroup\centering
\resizebox{.995\linewidth}{!}{%
\begin{tikzpicture}[wplot,every node/.style={inner sep=1pt,font=\rqChartText,text=wbInk}]
\path[use as bounding box] (0,0) rectangle (392,104);
\HbrChart{Design13 sampling positions}{Long ticks indicate retained samples and short ticks indicate omitted ones. The Ramsey gaps range from 4 to 24~ns, with the same number of observations as in Uniform13.}
\begin{scope}[shift={(4,2)},xscale=.95,yscale=.80]
\node[anchor=west] at (2,93) {Spectrum};
\draw[wbLine,line width=0.26pt] (52,93)--(181,93);
\foreach \pos in {52.000,64.900,71.350,77.800,155.200,161.650,168.100,181.000}\draw[wbLine,line width=0.36pt] (\pos,89.5)--(\pos,96.5);
\foreach \pos in {58.450,84.250,90.700,97.150,103.600,110.050,116.500,122.950,129.400,135.850,142.300,148.750,174.550}\draw[rqSea,line width=0.70pt] (\pos,86.4)--(\pos,99.6);
\node[anchor=west] at (49,80) {$-2$};
\node[anchor=east] at (184,80) {2 MHz};
\node[text=rqSea,font=\rqChartText\bfseries] at (116,80) {13 of 21};
\node[anchor=west] at (2,60) {Rabi};
\draw[wbLine,line width=0.26pt] (52,60)--(181,60);
\foreach \pos in {58.450,61.675,64.900,74.575,77.800,81.025,87.475,90.700,93.925,97.150,100.375,106.825,110.050,113.275,116.500,119.725,126.175,129.400,132.625,139.075,142.300,145.525,148.750,155.200,161.650,168.100,171.325,174.550}\draw[wbLine,line width=0.36pt] (\pos,56.5)--(\pos,63.5);
\foreach \pos in {52.000,55.225,68.125,71.350,84.250,103.600,122.950,135.850,151.975,158.425,164.875,177.775,181.000}\draw[rqSea,line width=0.70pt] (\pos,53.4)--(\pos,66.6);
\node[anchor=west] at (49,47) {0};
\node[anchor=east] at (184,47) {3};
\node[text=rqSea,font=\rqChartText\bfseries] at (116,47) {13 of 41};
\node[anchor=west] at (2,27) {Ramsey};
\draw[wbLine,line width=0.26pt] (52,27)--(181,27);
\foreach \pos in {57.160,59.740,64.900,67.480,70.060,72.640,77.800,80.380,82.960,85.540,88.120,93.280,95.860,98.440,101.020,103.600,108.760,111.340,113.920,116.500,119.080,124.240,126.820,129.400,134.560,137.140,139.720,142.300,144.880,150.040,152.620,155.200,160.360,162.940,165.520,168.100,173.260,178.420}\draw[wbLine,line width=0.36pt] (\pos,23.5)--(\pos,30.5);
\foreach \pos in {52.000,54.580,62.320,75.220,90.700,106.180,121.660,131.980,147.460,157.780,170.680,175.840,181.000}\draw[rqSea,line width=0.70pt] (\pos,20.4)--(\pos,33.6);
\node[anchor=west] at (49,14) {0};
\node[anchor=east] at (184,14) {200 ns};
\node[text=rqSea,font=\rqChartText\bfseries] at (116,14) {13 of 51};

\end{scope}
\end{tikzpicture}}\par\endgroup
\end{rqCard}
\endgroup